\pdfoutput=1
\documentclass[10pt]{article}
\usepackage{comment}

\usepackage[
  shownumpages,              %
  nodefaultlogos,            %
  citingstyle=authoryear,    %
  bibliostyle=plainnat,
  bibfile={refs},
]{brainlab}
\graphicspath{{./}}

\definecolor{boxcolor}{RGB}{214,180,120}

\makeatletter
\renewcommand{\maketitlebox}{%
  \vspace*{-47.5pt}%
  \begin{center}
  \begin{braintitlebox}
  \hfill
  \raisebox{-.5\height}{\includegraphics[height=2.8em]{\brain@logopath brain_logo.pdf}}\hspace{.6em}%
  \raisebox{-.5\height}{\includegraphics[height=2.0em]{\brain@logopath brain_outlined.pdf}}%
  \\[1.2em]
  \begin{minipage}[t]{\textwidth}
    \raggedright
    {\LARGE \raggedright \hyphenpenalty=10000 \textbf{\papertitle}\par}\vspace{1.2em}
    \noindent\textbf{\ignorespaces\brainauthors} \\[0.3em]
    \affils
  \end{minipage}

  \vspace{1.3em}
  \abstracttext
  \end{braintitlebox}
  \end{center}
  \vspace{1.5em}
}
\RenewDocumentEnvironment{appendixpart}{}
  {\clearpage\appendix
   \begin{center}{\Large\bfseries Appendix}\end{center}
   \vspace{0.5em}}
  {}
\makeatother

\usepackage[utf8]{inputenc} %
\usepackage[T1]{fontenc}    %
\usepackage{hyperref}       %
\usepackage{url}            %
\usepackage{booktabs}       %
\usepackage{float}
\usepackage{arydshln}
\usepackage{amsfonts}       %
\usepackage{nicefrac}       %
\usepackage{microtype}      %
\usepackage{xcolor}         %

\newcommand{\Q}{\mathcal{Q}}
\renewcommand{\L}{\mathcal{L}}
\renewcommand{\l}{\left}
\renewcommand{\r}{\right}
\newcommand{\E}{\mathbb{E}}
\newcommand{\F}{\mathcal{F}}

\newcommand{\crgreen}[1]{{\color{green!50!black}#1}}
\newcommand{\alglinelabel}{%
  \addtocounter{ALC@line}{-1}%
  \refstepcounter{ALC@line}%
  \label%
}

\usepackage{algorithm}

\usepackage{wrapfig}
\usepackage{eso-pic}%
\usepackage{subcaption}
\usepackage{amssymb}
\usepackage{mathtools}
\usepackage{amsthm}
\usepackage{booktabs}

\usepackage{amsthm}

\theoremstyle{definition} 

\theoremstyle{plain}

\theoremstyle{remark}

\counterwithin{theorem}{section}
\counterwithin{lemma}{section}
\counterwithin{corollary}{section}
\counterwithin{proposition}{section}
\counterwithin{assumption}{section}
\counterwithin{definition}{section}
\counterwithin{remark}{section}
\makeatletter
\newcommand{\STATE}{\State\addtocounter{ALG@line}{-1}\refstepcounter{ALG@line}}
\renewcommand{\theHALG@line}{\thealgorithm.\arabic{ALG@line}}
\renewcommand{\alglinelabel}{%
  \addtocounter{ALG@line}{-1}%
  \refstepcounter{ALG@line}%
  \label}
\makeatother
\newcommand{\acksection}{\section*{Acknowledgments and Disclosure of Funding}}
\newenvironment{ack}{\acksection}{}

\colorlet{algcomment}{braincolor!60!white}
\algrenewcommand{\algorithmiccomment}[1]{\textcolor{algcomment}{\footnotesize\itshape // #1}}

\makeatletter
\newif\ifbrain@algnarrow
\AtBeginEnvironment{wrapfigure}{\brain@algnarrowtrue}
\AtBeginEnvironment{wrapfigure}{\captionsetup{justification=raggedright}}
\long\def\brain@algsplit#1\caption#2#3\brain@algend{%
  \ifbrain@algnarrow
    \tcbset{brainalgpad/.style={left=4pt, right=4pt, grow to left by=4pt, grow to right by=4pt}}%
  \else
    \tcbset{brainalgpad/.style={}}%
  \fi
  \begin{tcolorbox}[brainstyle, unbreakable,
    title={\textbf{Algorithm~\the\numexpr\value{algorithm}+1\relax:}~#2},
    bottom=2pt, brainalgpad]%
  \refstepcounter{algorithm}#1#3%
  \end{tcolorbox}}
\RenewDocumentEnvironment{algorithm}{O{} +b}{%
  \par\vspace{1em}\def\@captype{algorithm}%
  \brain@algsplit#2\brain@algend\par\medskip}{}
\RequirePackage{needspace}%
\NewDocumentEnvironment{restatement}{mm}
  {\begin{tcolorbox}[brainstyle, title={\textbf{\hyperref[#2]{#1~\ref*{#2}}}}]}
  {\end{tcolorbox}}
\newcommand{\brainTableCaptionMax}{0.6\columnwidth}
\newsavebox{\brain@tblbox}
\newdimen\brain@tblw %
\newdimen\brain@capw %
\newcommand{\brain@measuretable}[1]{%
  \begingroup
    \global\brain@capw=0pt\relax
    \renewcommand{\caption}[2][]{%
      \setbox0=\hbox{\braintablefont\textbf{\tablename~99:}~##2}%
      \global\brain@capw=\wd0\relax}%
    \let\label\@gobble
    \sbox{\brain@tblbox}{\braintablefont\begin{varwidth}{\columnwidth}#1\end{varwidth}}%
    \global\brain@tblw=\wd\brain@tblbox\relax
  \endgroup
  \ifdim\brain@capw>\brainTableCaptionMax\relax \global\brain@capw=\brainTableCaptionMax\relax\fi
  \ifdim\brain@capw>\brain@tblw \global\brain@tblw=\brain@capw\relax\fi
  \sbox0{\begin{braintablebox}{200pt}\global\brain@capw=\linewidth\relax\end{braintablebox}}%
  \global\brain@tblw=\dimexpr\brain@tblw+200pt-\brain@capw+1pt\relax
  \ifdim\brain@tblw>\columnwidth \global\brain@tblw=\columnwidth\relax\fi}
\RenewDocumentEnvironment{table}{o +b}
  {\IfValueTF{#1}{\ifstrequal{#1}{H}{\@tempswatrue}{\@tempswafalse}}{\@tempswafalse}%
   \if@tempswa
     \par\medskip\def\@captype{table}%
   \else
     \IfValueTF{#1}{\oldtable[#1]}{\oldtable}%
   \fi
   \brain@measuretable{#2}%
   \begin{center}\begin{braintablebox}{\brain@tblw}#2\end{braintablebox}\end{center}%
   \IfValueTF{#1}{\ifstrequal{#1}{H}{\par\medskip}{\endoldtable}}{\endoldtable}}
  {}
\makeatother

\setbrainmeta{
  title={On Communication-Efficient Training of Ensembles in Federated Learning},
  authors={
      \mbox{Valery Parfenov\textsuperscript{1,2,3,*}},
      \mbox{Mikhail Aleksandrov\textsuperscript{1,2}},
      \mbox{Daniil Medyakov\textsuperscript{4,1,2}},
      \mbox{Dmitry Bylinkin\textsuperscript{4,1,2}},
      \mbox{Aleksandr Beznosikov\textsuperscript{4,1,2,5}}
  },
  affiliations={
    \textsuperscript{1}Basic Research of Artificial Intelligence Laboratory (BRAIn Lab) \\
    \textsuperscript{2}Moscow Independent Research Institute of Artificial Intelligence \\
    \textsuperscript{3}University of Tyumen \\
    \textsuperscript{4}Federated Learning Problems Laboratory \\
    \textsuperscript{5}Innopolis University \\[0.3em]
    {\small \textsuperscript{*}Corresponding author: \href{mailto:parfenov.vr@gmail.com}{\texttt{parfenov.vr@gmail.com}}}
  },
  abstract={
In recent years, ensemble ideas have found parallels in federated learning (FL). Specific ensemble learning formulations under the federated setup involve information exchange between clients during the training process, making the classic FL communication bottleneck a critical issue. Importantly, the resulting communication patterns differ from those studied in traditional communication-efficient FL methods, placing ensembling outside their analytical scope. In this work, we close this gap by extending classic communication-efficient techniques to the ensembling setting and introducing a new mechanism specifically tailored to it. We instantiate these ideas in four algorithms and provide convergence guarantees for each under the smooth non-convex setup. We further support our theoretical findings with experimental results on image classification tasks.
  },
}

\begin{document}

\begin{mainpart}
\AddToShipoutPictureFG*{\AtTextLowerLeft{%
  \put(0,-15pt){\rule{0.4\textwidth}{0.4pt}}%
  \put(0,-26pt){\footnotesize Accepted at the 40th Conference on Neural Information Processing Systems (NeurIPS 2026).}}}
\thispagestyle{empty}%
\tableofcontents

\section{Introduction}

Ensemble learning refers to the paradigm of combining multiple predictive models to produce a single, often more robust estimator \citep{dietterich2000ensemble,hansen1990neural, zhou2021ensemble}. Over the past decades, ensembles have become part of the toolkit for achieving state-of-the-art results across a wide range of machine learning tasks \citep{zheng2018deep,cao2020ensemble,tanveer2023ensemble}. The core intuition behind this approach lies in leveraging the collective intelligence of multiple models: by aggregating their predictions, ensembles tend to outperform individual learners, particularly regarding generalization and robustness.

The ensembling paradigm offers several universal advantages. Firstly, we can evaluate it from the perspectives of model dimensionality/sample size. When the training set size is insufficient compared to classifier complexity, multiple different learners can achieve similar accuracy yet vary considerably in their generalization behavior. Averaging such predictions effectively reduces the risk of selecting a poorly generalizing classifier \citep{dietterich2000ensemble}. In essence, the ensemble behaves like a form of model regularization by pooling independent sources of stochasticity. 
Secondly, \citeauthor{dietterich2000ensemble} notes that the weighted combination of models increases representational flexibility, enabling the ensemble to approximate target functions more accurately than its individual members.
This observation, in turn, leads to a modification of the widely recognized bias–variance decomposition \citep{geman1992neural} in the context of ensembles: a third component of \textit{diversity} is introduced, opening new opportunities for trade-offs that enable more effective problem solving \citep{hansen1990neural, wood2023unified}.

In recent years, ensemble ideas have found a parallel \citep{jeong2018communication,li2019fedmd,lin2020ensemble} in federated learning (FL) \citep{konevcny2016federated, mcmahan2017communication, smith2017federated, li2020federated, kairouz2021advances}, where  a central server coordinates training across a set of clients that each store local data and share model updates rather than raw samples. The FL paradigm naturally induces heterogeneity \citep{qu2022rethinking,ye2023heterogeneous}: clients often possess data that follow distinct distributions, which leads to divergence among locally trained models. While such heterogeneity poses a significant challenge for conventional FL algorithms, it can be a desirable property from the ensemble perspective, as it increases the diversity among local models, thereby enhancing joint system performance \citep{wood2023unified, breiman1996bagging}.
Furthermore, federated systems frequently exhibit heterogeneity not only in data distributions but also in computational capabilities. Some clients may have constrained resources, while others can afford to train larger or deeper models \citep{pfeiffer2023federated}. Ensemble-based approaches naturally accommodate this client-side network variability, as individual members do not need to share identical architectures \cite{dudek2016heterogeneous}, allowing flexible adaptation to varying client capacities. Moreover, even when identical model classes are used across all clients, the resulting individual learners, trained on distinct local data subsets, serve as naturally personalized ensemble components, thereby enabling improved adaptation to client-specific distributions \citep{m2024personalized}.

From the formal point of view, ensemble training can be introduced as $\min_{x} F(x)$,
where $x = (x_1^\top,x_2^\top,\dots,x_M^\top)^\top$ and $x_m$ represent the weights of the $m$-th ensemble member, $F$ denotes the loss function. 
Currently, the primary approach is independent training. In this setting, $F(x)$ decomposes into the sum 
$
    F(x) = F_{local}(x) = \sum_{m=1}^M F^m_{local}(x_m)
    = \sum_{m=1}^M\frac{1}{N_m}\sum_{i=1}^{N_m}F^m_{i}(x_m),
$
where $m\in\{1,\ldots,M\}$ indexes clients (and their models), while $i\in\{1,\ldots,N_m\}$ indexes observations in client $m$'s local dataset. Thus $F_i^m(x_m)$ is the loss of model $m$ on its $i$th local observation.
We recall that the ensembling technique relies on the diversity effect, while full ensembling at the inference stage poses challenges in a federated setting.
By limiting the bias/variance/diversity trade-off \citep{hansen1990neural, wood2023unified}, this increases the importance of local model quality, which is also a crucial consideration in federated learning formulations \citep{tan2022towards}.
At the same time, $F^m_{\text{local}}(x_m)$ does not depend on $x_n$ for $n \neq m$. Hence, an independent formulation that excludes interactions between clients allows individual nodes to overfit to their local data.

An alternative is joint training \citep{lee2015m,dutt2020coupled} on $N$ observations shared by all clients. For shared observation $i\in\{1,\ldots,N\}$, let $\hat f_i(x_m)\in\mathbb R^a$ denote model $m$'s logit vector, $\overline f_i(x)=M^{-1}\sum_{m=1}^M\hat f_i(x_m)$ their mean, and $\L:\mathbb R^a\to\mathbb R$ the loss
function applied to it. The joint objective in this setup is
$
    F(x) = F_{joint}(x) = \frac{1}{N}\sum_{i=1}^N \L\l( \frac{1}{M}\sum_{m=1}^M \hat f_{i}(x_m) \r).
$
It makes the training procedure consistent with the inference stage. In essence, logit averaging acts as a form of regularization. However, this approach does not correspond to the federated setting, where devices possess their own local datasets.

In this work, we consider a flexible formulation that combines the strengths of both aforementioned techniques. Specifically, we assume that $(i)$ each client possesses its own local dataset, ensuring learner diversity and aligning with the federated setting. Additionally, $(ii)$ all clients share a set of common observations, enabling the use of regularization through a joint component. Hence, the objective function is defined as:
\begin{align}\label{eq:objective}
    &F(x) = \lambda F_{joint}(x) + F_{local}(x)  
    = \frac{\lambda}{N}\sum_{i =1}^{N}\L\l(\frac{1}{M}\sum_{m=1}^{M}\hat f_{i}(x_m)\r)
    + \sum_{m=1}^{M}\frac{1}{N_m}\sum_{i=1}^{N_m}\L\l(f_{i}(x_m)\r),
\end{align}
where $F_{joint}$ is computed over the shared observations by averaging the logits of ensemble members, and $F_{local}$ involves local samples. The parameter $\lambda$ controls the balance between the \textit{individual} and \textit{joint} components.
\paragraph{Shared dataset assumption.} The assumption of an additional shared dataset is established in federated learning, both in settings that communicate logits \citep{chen2020fedbe,lin2020ensemble,tang2022virtual} and gradients \citep{xie2019zeno,park2021sageflow}. We note that this assumption may seem restrictive. However, in practice it can be instantiated via public benchmarks, which exist for many tasks.
Synthetic data can further relax it: federated methods have constructed privacy-preserving generators on the server to approximate clients' data distributions \citep{zhang2022dense,wang2023dfrd,zhang2024one}. As shown by \citet{kotelnikov2023tabddpm}, synthetic data can be sufficiently anonymized (Table 6) and effective for machine learning tasks (Table 4).

Incorporating $F_{joint}$ into formulation \eqref{eq:objective} necessitates aggregating information from ensemble participants during training. In the federated setting, this requirement -- referred to as the 
\emph{communication bottleneck} \citep{mcmahan2017communication} -- can substantially hinder the learning process. Therefore, the performance of algorithms under the federated setup depends on their communication efficiency. To address this issue, the research community has developed a wide range of approaches \citep{seide20141,alistarh2017qsgd,luo2025revisiting} aimed at mitigating the overhead caused by gradient transmission in standard FL formulations. However, in our setup, logits rather than gradients are transmitted, and communication efficiency in this regime remains largely unexplored. Our work aims to fill this gap. The same question is relevant to related settings, such as federated ensemble distillation~\citep{lin2020ensemble,li2019fedmd}.

\section{Brief Related Work}

A detailed overview of related literature is provided in Appendix \ref{app:additional_related}.

\paragraph{Variance reduction.}
Variance reduction (VR) methods address the non-vanishing variance of stochastic gradients by leveraging past information. Two main paradigms are widely used. The first maintains gradient estimates across samples, as in \texttt{SAG} \citep{roux2012stochastic} and \texttt{SAGA} \citep{defazio2014saga}, yielding improved convergence at the cost of additional memory. The second periodically computes reference gradients to construct low-variance estimators, as in \texttt{SVRG} \citep{johnson2013accelerating}, \texttt{SARAH} \citep{nguyen2017sarah}, and \texttt{PAGE} \citep{li2021page}. 

\paragraph{Communication efficiency in federated learning.}
Communication-efficient FL primarily relies on \textit{compression} and \textit{local steps} techniques. Compression methods reduce communication cost via quantization \citep{alistarh2017qsgd} or sparsification \citep{beznosikov2023biased}. 
More advanced error feedback techniques \citep{richtarik2021ef21} focus on stability enhancement. 
Local-step methods, such as \texttt{LocalSGD} \citep{stich2018local} and \texttt{SCAFFOLD} \citep{karimireddy2020scaffold}, reduce communication frequency by performing multiple client-side updates.

\section{Classic Techniques in the New Learning Setup}
\subsection{Compression preliminaries}
First, we highlight a key conceptual difference in the communication pattern of the considered setup. In particular, for each client’s step of the gradient method, the derivatives of $F_{\text{joint}}(x)$ and $F_{\text{local}}(x)$ are required.
From formulation \eqref{eq:objective}, we note that only a single term in the local part depends on $x_m$, which implies that the computation of $\nabla_{x_m} F_{\text{local}} (x)$ is performed entirely locally. In contrast, introducing
$
    \overline f_i(x) = \frac{1}{M} \sum_{m=1}^M \hat f_i(x_m),\label{eq:def_f_hat}
$
we derive
\begin{eqnarray}\label{eq:joint_derivative}
    \nabla_{x_n} F_{\text{joint}}(x) &=& \frac{1}{N}\sum_{i =1}^{N}\nabla_{x_n}\L\l(\frac{1}{M}\sum_{m=1}^{M}\hat f_i(x_m)\r) 
    = \frac{1}{NM}\sum_{i =1}^{N}\frac{\partial \L}{\partial \overline f}\big|_{\overline f_i=\overline f_i(x)}\cdot\frac{\partial \overline f_i(x_n)}{\partial x_n}.
\end{eqnarray}
While the second factor of each term in \eqref{eq:joint_derivative} is computed locally, the derivative $\frac{\partial \L}{\partial \overline f}$ of the first factor is evaluated at $\overline f_i(x) = \frac{1}{M} \sum_{m=1}^M \hat f_i(x_m)$, which necessitates the aggregation of $f_i(x_m)$. Consequently, in the considered setting, it is the logits of each sample from the joint dataset $f_i(x_m)$ that are communicated. This stands in contrast to the standard FL paradigm, in which clients exchange gradient estimates or model states. In this light, transferring compression techniques to the considered federated ensembling setup is nontrivial and requires novel modifications in both the algorithmic design and its theoretical analysis.

For further convenience, we introduce the notation
$
    \nabla\L(a,y) = \frac{\partial \L}{\partial \overline f}\Big|_{\overline f=a}\frac{\partial \overline f}{\partial x}\Big|_{x=y}.
$

Thus, the gradient $\nabla \L (\overline f(x))$ can be rewritten as $\nabla \L (\overline f(x)) = \nabla \L (\overline f (x), x)$, and the compression of the communicated information in the considered setup can essentially be viewed as a perturbation in the first argument of $\nabla \L (\overline f (x), x)$. For compression in this work, we choose contractive operators.
\begin{definition}\label{def:contractive_compressor}
    We say that a map $\Q:\mathbb{R}^d \rightarrow \mathbb{R}^d$ is a \textit{contractive compression operator}, or simply a \textit{contractive compressor}, if there exists a constant $0<\alpha\leq1$ such that the following holds:
    \begin{eqnarray*}
        \E[\|Q(x)-x\|^2] \leq (1-\alpha)\|x\|^2 ~~\text{for all~ $x\in\mathbb{R}^d$}.
    \end{eqnarray*}
\end{definition}
This choice is motivated by the widespread practical use of this specific compression technique, driven by its demonstrated empirical success \citep{beznosikov2023biased}.

\subsection{Algorithm}

We introduce \textbf{J}oint \textbf{EF21} - \texttt{JEF21} (Algorithm \ref{alg:JEF21}).
It inherently incorporates a local steps technique, reflected in Lines \ref{line_jef:p} and \ref{line_jef:(1-p)}. Specifically, with probability $1-p$, in Lines \ref{line_jef:g_no_updete} and \ref{line_jef:h_no_updete}, no new computations or communications are performed. In contrast, Lines \ref{line_jef:4}-\ref{line_jef:g_update}, executed with probability $p$, implement the \texttt{EF21} \citep{richtarik2021ef21} scheme. 
Each client maintains a local state $h_{i,m}^k$, while the server holds $h_{i}^k$. Updates of the form $h_{i,m}^k = h_{i,m}^{k-1} + {\Delta}_{i,m}^k$ allow the transmission of only compressed increments ${\Delta}_{i,m}^k = \Q\l(\hat{f}_i(x_m^k) - h_{i,m}^{k-1}\r)$ to preserve consistency between the local and global states $h_{i}^k = \frac{1}{M}\sum_{m=1}^Mh_{i,m}^k$. 
For \texttt{JEF21} and further algorithms, we use initialization $h^0_{i,m} = \hat f_i(x^0_m)$, ~ $\hat{g}^0_m = \frac{\lambda}{N}\sum_{i = 1}^{N}\nabla_{x_m}\L(\overline f_i(x^0))$.
Finally, in Lines \ref{line_jef:g_def} and \ref{line_jef:update}, the gradient is computed on the local dataset, and the model parameters are updated, respectively.

\subsection{Theoretical analysis}
We conduct an analysis in a non-convex setting. The classic Assumption \ref{ass:lip_con} of objective $L$-smoothness, in the context of a federated ensembling setup, needs to be complemented with Assumptions \ref{ass:f_mean_L_lip}-\ref{ass:joint_lip_con}, which are intuitively similar in spirit and play an analogous role in the analysis.
\begin{assumption}\label{ass:lip_con}
    Let $F$ be $L$-smooth, i.e.,
    $
        \|\nabla F(x_1) - \nabla F(x_2)\| \leq L\|x_1 - x_2\| 
    $
    holds for all $x_1,x_2 \in \mathbb{R}^{dM}$.
\end{assumption}
\begin{assumption}\label{ass:f_mean_L_lip}
    Let $\hat{f}_i$ be $\tilde L_{\hat f}$-Lipschitz, i.e.,
    $
        \|\hat f_i(x_1) - \hat f_i(x_2)\| \leq \tilde L_{\hat f}\|x_1 - x_2\|
    $
    holds for all $x_1,x_2 \in \mathbb{R}^d$ and $i = 1,2,\dots, N$.
\end{assumption}
\begin{assumption}\label{ass:L_lip_con}
    Let $\L$ be $L_{\L}$-smooth, i.e.,
    $
        \|\nabla \L(a_1) - \nabla \L(a_2)\| \leq L_{\L}\|a_1 - a_2\|
    $
    holds for all $a_1,a_2 \in \mathbb{R}^{a}$.
\end{assumption}
\begin{assumption}\label{ass:joint_lip_con}
    For every shared observation $i\in\{1,\ldots,N\}$, let the composition $x\mapsto\L\bigl(\frac{1}{M}\sum_{m=1}^{M}\hat f_i(x_m)\bigr)$ be $L_{joint}$-smooth, i.e.,
    $
        \|\nabla \L(\overline f_i(x_1)) - \nabla \L(\overline f_i(x_2))\| \leq L_{joint}\|x_1 - x_2\|
    $
    holds for all $x_1,x_2\in\mathbb R^{dM}$ and every $i\in\{1,\ldots,N\}$.
\end{assumption}
\begin{assumption}\label{ass:minimizer}
    Let exist finite $F^*$ such that
    $
        F^* \leq F(x), \text{ for all } x \in \mathbb{R}^{dM}.
    $
\end{assumption}
As previously noted, the perturbation of the logits induced by compression corresponds to a perturbation in the first argument of $\nabla \L(\cdot,\cdot)$. To establish theoretical guarantees, it is necessary to control the associated error \\
$
    \l\|\nabla\L\l(a, y\r) - 
    \nabla\L\l(b ,y\r)\r\|
    =
    \l\|\frac{\partial \L}{\partial \overline f}\bigg|_{\overline f = a}\!\!\frac{\partial \overline f}{\partial x}\bigg|_{x=y} 
    \!\!\!-
    \frac{\partial \L}{\partial \overline f}\bigg|_{\overline f = b}\!\frac{\partial \overline f}{\partial x}\bigg|_{x=y}
    \r\|
    \leq
    \l\|\frac{\partial \L}{\partial \overline f}\bigg|_{\overline f = a}
    \!\!\!-
    \frac{\partial \L}{\partial \overline f}\bigg|_{\overline f = b}
    \r\|
    \!\cdot\!
    \l\|\frac{\partial \overline f}{\partial x}\bigg|_{x=y}\r\|
    .
$

From this representation, one can note that the required bound can be obtained by assuming $L_{\L}$ smoothness of $\L$ together with a bounded gradient norm $\frac{\partial \overline f}{\partial x}$, which follows from the Lipschitz continuity of $f$. This reasoning highlights the strong coupling between the compression analysis of logits and Assumptions \ref{ass:f_mean_L_lip}, \ref{ass:L_lip_con}, and is formalized in Lemma \ref{lem:L_1lip}. It guarantees $\frac{\tilde L_{\hat f} L_{\L}}{\sqrt{M}}$-Lipschitz continuity of $\nabla \L(a,y)$ with respect to its first argument.

\begin{wrapfigure}[22]{r}{0.47\textwidth} %
\begin{minipage}{0.47\textwidth}
\vspace{-0.6em}%
\begin{algorithm}[H]
   \caption{JEF21}
   \label{alg:JEF21}
\begin{algorithmic}[1]
   \STATE{\bfseries For $k = 1,2,\dots,K$ do:}
   \STATE\hspace{0.5em}{\bfseries With probability $\mathbf{p}$:}\label{line_jef:p}
   \STATE\hspace{1em}{\bfseries For $m = 1,2,\dots,M$ in parallel do:}\label{line_jef:4}
   \STATE\hspace{1.5em}\alglinelabel{line_jef:delta_def}${\Delta}_{i,m}^k = \Q\l(\hat{f}_i(x_m^k) - h_{i,m}^{k-1}\r)$
   \STATE\hspace{1.5em}\alglinelabel{line_jef:h_update}$h_{i,m}^k = h_{i,m}^{k-1} + {\Delta}_{i,m}^k$
   \STATE\hspace{1.5em}Send $\Delta^k_{i,m}$ to the server
   \STATE\hspace{1em}{\bfseries For $i = 1,2,\dots,N$ server do:} 
   \STATE\hspace{1.5em}$h_{i}^k = h_{i}^{k-1} + \frac{1}{M}\sum_{m=1}^M\Delta_{i,m}^k$
   \STATE\hspace{1.5em}Broadcast $h_{i}^k$ to nodes
   
   \STATE\hspace{1em}{\bfseries For $m = 1,2,\dots,M$ in parallel do:}
   \STATE\hspace{1.5em}$\hat{g}^k_m = \lambda\frac{1}{N}\sum_{i = 1}^{N}\nabla_{x_m}\L(h^k_i,x^{k}_m)$ \label{line_jef:g_update}
   
   \STATE\hspace{0.5em}{\bfseries With probability $\mathbf{1-p}$:} \alglinelabel{line_jef:(1-p)}
   \STATE\hspace{1em}{\bfseries For $m = 1,2,\dots,M$ in parallel do:}
   \STATE\hspace{1.5em}$\hat{g}^k_m = \hat g^{k-1}_m$ \label{line_jef:g_no_updete}
   \STATE\hspace{1.5em}$h_{i,m}^k = h_{i,m}^{k-1}$ \label{line_jef:h_no_updete}
   
    \STATE\hspace{0.5em}{\bfseries For $m = 1,2,\dots,M$ in parallel do:}
   \STATE\hspace{1em}$g^k_m = \nabla_{x_m}\frac{1}{N_{m}}\sum_{i_m=1}^{N_{m}}\L_{i_m}\l(f_{i_m}(x^k_m)\r)$\alglinelabel{line_jef:g_def}
   \STATE\hspace{1em}$x_m^{k+1} = x_m^{k} - \gamma(\hat g^k_m + g^k_m)$\label{line_jef:update}
\end{algorithmic}
\end{algorithm}
\vspace{0mm}%
\end{minipage}
\vspace{0mm}%
\end{wrapfigure}
We provide a theoretical analysis of the generalized Algorithm \ref{alg:jc_framework} in Theorems \ref{th:ODB}-\ref{th:main_iteration}, where all effects induced by \texttt{EF21} are fully isolated by setting $q=1$. However, for clarity of exposition in the main text, we follow a more incremental approach and present a high-level overview below.
To initiate the analysis of the iterations, we rely on the classic descent Lemma \ref{lem:descent}. This immediately reveals that the key ingredient is a relation on $\l\|\hat g^{k+1} - \nabla_{x}\L\l(\overline{f}(x^{k+1}) \r) \r\|$, i.e., the oracle distortion bound. 
This bound is derived in Theorem \ref{th:ODB} ($q=1$) in inequalities \eqref{eq:trible_decomposition}-\eqref{eq:trible_decomposition_second_bound}. In more detail, in \eqref{eq:trible_decomposition}, under the expectation, the probabilistic approach to the local steps naturally separates the analysis into cases with and without local states $h_{i,m}^k$ updates. In the former case \eqref{eq:reible_decomposition_first_bound}, the Cauchy-Schwarz inequality \eqref{bi:CS} and $L_{joint}$-smoothness of $F_{joint}(x)$ (Assumption \ref{ass:joint_lip_con}) yield a recursive term. The latter case \eqref{eq:trible_decomposition} is founded on Lemma \ref{lem:L_1lip} and bounds the oracle distortion in terms of $\sum_{i=1}^{N} \sum_{m=1}^M
     \l\| h^{k+1}_{i,m} - 
    \hat{f}_i(x_m^{k+1}) \r\|^2$. 
Subsequently, in Theorem \ref{th:main_iteration}, we derive recursive relations for the perturbations of the logits $\l\|h^{k}_{i,m} - \hat{f}_i(x_m^{k}) \r\|$. This is achieved by explicitly leveraging their update rules together with Definition \ref{def:contractive_compressor} of a contractive compressor. By combining the resulting estimates with the oracle distortion bound 
in Theorem \ref{th:ODB}
and descent Lemma \ref{lem:descent}, we obtain the convergence guarantees presented in
Corollary \ref{cor:jef21_complexity} below.
\begin{corollary}\label{cor:jef21_complexity}
    Let Assumptions \ref{ass:lip_con}-\ref{ass:minimizer} hold and  $\gamma = \min\l\{\frac{1}{4L}; \frac{p}{2\sqrt{6} \lambda L_{joint} }; \frac{Mp \alpha_1}{30\lambda L_{\L}\tilde{L}_{\hat f}^2 } \r\}$. Then,
    \[
        \mathcal{O}\l(\frac{1}{\varepsilon}
        \cdot 
        \l[L  +
        \frac{\lambda L_{joint}}{p}
        +
        \frac{\lambda L_{\L}\tilde{L}^2_{\hat f}}{M p \alpha_1} \r]\r)
    \]
    iterations and 
    \[
        \mathcal{O}\l(\frac{1}{\varepsilon}
        \cdot N
        \l[p\alpha_1L
        +
        \alpha_1 \lambda L_{joint} 
        +
        \frac{\lambda L_{\L}\tilde{L}^2_{\hat f}}{M} \r]\r)
    \]
    bits communicated from nodes to the server are required for Algorithm \ref{alg:JEF21} to reach $\varepsilon$ accuracy with respect to $\E\|\nabla F(\overline x^K)\|^2$, where $\overline{x}^K\sim U\{x^0,x^1,\dots,x^{K-1}\}$.
\end{corollary}

\paragraph{Discussion.}
The bound decomposes into three terms with distinct origins. The first term follows directly from the descent lemma and depends only on the smoothness constant $L$ of the full objective. The second term arises from the analysis of local steps and is therefore governed by the $L_{joint}$ (as local steps performed w.r.t. joint part of the objective) and ensembling probability $p$. The third term is induced by compression and depends on $M$, $p$, and $\alpha_1$. It additionally scales with $L_{\mathcal{L}}\tilde{L}_{\hat f}^2$, reflecting how the effect of logit perturbations is controlled.
In addition, as the weight $\lambda$ of the joint loss tends to zero, choosing $p\sim\lambda$ keeps the iteration amount in Corollary~\ref{cor:jef21_complexity} bounded while its per-client uplink vanishes. This reflects the diminishing need to communicate for a vanishing joint objective.

It is worth noting that contractive compression and local-step techniques typically do not improve communication complexity \citep{richtarik2021ef21,beznosikov2023biased,luo2025revisiting}. A distinctive feature of the derived guarantees is  the cost additionally scales with the joint dataset size $N$, since logits are transmitted per sample, yielding an average cost of $p\alpha_1Na$ bits per iteration, where $a$ denotes the number of classes.

\section{Novel Perspective on Communication Efficiency}\label{sec:novel_perspective}
\subsection{Motivation}

As follows from the discussion at the end of the previous section, in the new setup, the finite-sum structure \eqref{eq:objective} has a direct impact on communication efficiency. In contrast to classic federated learning, where a single gradient estimator or model parameters are communicated, logits are transmitted for each sample in the joint dataset. This induces a clear analogy with stochastic optimization and enables the direct use of its techniques to reduce communication costs.

For instance, when employing an \texttt{SGD} oracle
$
    \nabla_{\xi} F_{joint} (x) = \frac{\lambda}{|I|}\sum_{i \in I}\L\l(\frac{1}{M}\sum_{m=1}^{M}\hat f_i(x_m)\r),
$
logits need to be communicated only for $i\in I$, i.e. the sampled observations. As in standard stochastic optimization, this also eliminates the need to perform model evaluation and backpropagation on the remaining samples. Consequently, in the considered setup, stochasticity and communication efficiency can be naturally aligned: introducing a single shared source of randomness simultaneously reduces both the number of oracle calls and communicated bits. Further we refer to this mechanism of communication efficiency as \textit{stochasticity-aligned compression}.

\needspace{6\baselineskip}%
\subsection{JPAGE: Stochasticity-Aligned Compression Method}

\begin{wrapfigure}[28]{r}{0.47\textwidth} %
\begin{minipage}{0.47\textwidth}
\vspace{-2.4em}
\begin{algorithm}[H]
   \caption{JPAGE}
   \label{alg:JPAGE}
\begin{algorithmic}[1]
   \STATE{\bfseries For $k = 1,2,\dots,K$ do:}
   \STATE\hspace{0.5em}{\bfseries With probability $\mathbf{p}$:}
   \STATE\hspace{1em}{\bfseries With probability $\mathbf{q}$:} \alglinelabel{line:jpage_pq}
   \STATE\hspace{1.5em}(1) $I_k = I$ 
   \STATE\hspace{1em}{\bfseries With probability $\mathbf{1-q}$:} \label{line_jp:p(1-q)}
   \STATE\hspace{1.5em}(2) $I_k \subset I$, $|I_k| = b$\label{line:jpage_minibatch}
   \STATE\hspace{1em}{\bfseries For $m = 1,2,\dots,M$ in parallel do:}
   \STATE\hspace{1.5em}\alglinelabel{line:jpage_delta_def} 
   Compute $\hat f_i(x^k_m)$ and, in case (2), $\hat f_i(x^{k-1}_m)$ for $ i\in I_k$ and send it to the server%
   \STATE\hspace{1em}{\bfseries For $i\in I_k$ server do:} 
   \STATE\hspace{1.5em}$\overline f_i(x^k) = \frac{1}{M}\sum_{m=1}^{M}\hat f_i(x^k_m)$
   \STATE\hspace{1.5em}(2) $\overline f_i(x^{k-1}) = \frac{1}{M}\sum_{m=1}^{M}\hat f_i(x^{k-1}_m)$
   \STATE\hspace{1.5em}Broadcast logits to nodes
   \STATE\hspace{1em}{\bfseries For $m = 1,2,\dots,M$ in parallel do:}
   \STATE\hspace{0em}$\left[\begin{array}{l}
            (1)\hat{g}^k_m = \lambda\frac{1}{N}\sum_{i = 1}^{N}\nabla_{x_m}\L(\overline f_i(x^k))\\
            (2)\hat{g}^k_m \!=\! \hat{g}^{k-1}_m 
            \!+\! \frac{\lambda}{b}\!
            \sum_{i\in I_k}\!\nabla_{x_m}\!\Big(\!\L(\overline f_i(x^k)\!)\\
            - \L(\overline f_i(x^{k-1})) \Big)
        \end{array}\right.$\label{line:jpage_page_oracle}
   
   \STATE\hspace{0.5em}{\bfseries With probability $\mathbf{1-p}$:} \alglinelabel{line:jpage_(1-p)}
   \STATE\hspace{1em}{\bfseries For $m = 1,2,\dots,M$ in parallel do:}
   \STATE\hspace{1.5em}$\hat{g}^k_m = \hat g^{k-1}_m$\label{line:jp_g_no_update}
   
    \STATE\hspace{0.5em}{\bfseries For $m = 1,2,\dots,M$ in parallel do:}
   \STATE\hspace{1em}$g^k_m = \nabla_{x_m}\frac{1}{N_{m}}\sum_{i_m=1}^{N_{m}}\L_{i_m}\l(f_{i_m}(x^k_m)\r)$\alglinelabel{line:jpage_g_def}
   \STATE\hspace{1em}$x_m^{k+1} = x_m^{k} - \gamma(\hat g^k_m + g^k_m)$
\end{algorithmic}
\end{algorithm}
\vspace{-0.9em}{\small\itshape We provide an improved version of the algorithm in Appendix~\ref{sec:jpage_star}.}\par
\vspace{0em}%
\end{minipage}
\vspace{0em}%
\end{wrapfigure}
Similarly to naive compression, \texttt{SGD} oracle suffers from non-vanishing variance. A standard remedy is the use of variance reduction techniques, which are also applicable in the federated ensembling setup. We focus on the \texttt{PAGE} \citep{li2021page} method. Its probabilistic structure allows us to incorporate and analyze a variant with local steps, presented in \textbf{J}oint \textbf{PAGE} - \texttt{JPAGE} (Algorithm \ref{alg:JPAGE}).

The design of \texttt{JPAGE} follows the same principles as \texttt{JEF21}. Particularly, Lines \ref{line:jpage_(1-p)}-\ref{line:jp_g_no_update} correspond to updates performed without computing or communicating the joint component, while in Lines \ref{line_jef:p}-\ref{line_jef:g_update} the \texttt{EF21} scheme is replaced by a \texttt{PAGE} estimator (Line \ref{line:jpage_page_oracle}). It employs a probabilistic mechanism: with probability $q$, a full gradient is computed, whereas in the remaining case, the previous estimate is refined using only a subset of observations, reducing both the number of oracle evaluations and aggregated logits.

The analysis of \texttt{JPAGE} is provided in Appendix \ref{sec:analysis_jpage}. It largely follows the analysis of \texttt{JEF21}: the probabilistic formulation of local steps allows us to decompose the contributions of updates with and without communication under expectation. The latter contribution is analyzed in the same way as in \texttt{JEF21} using the Cauchy-Schwarz \eqref{bi:CS} inequality, while the former is controlled via the classic \texttt{PAGE} \citep{li2021page} oracle distortion bound. Here, we report only the final convergence guarantees in Corollary \ref{cor:cjp}.

\begin{corollary}\label{cor:cjp}
    Let Assumptions \ref{ass:lip_con}, \ref{ass:joint_lip_con} and \ref{ass:minimizer} hold. Then Algorithm \ref{alg:JPAGE} with $\gamma = \min\l\{ \frac{1}{2L};\frac{pq}{4\lambda L_{joint} }\r\}$ requires
    \[
        \mathcal{O}\l(\frac{1}{\varepsilon}
        \l[L 
        +
        \frac{\lambda L_{joint}}{pq}
        \r]\r)
    \]
    iterations and 
    \[
        \mathcal{O}\l(\frac{1}{\varepsilon}
        \cdot
        p\l(qN+(1-q)b\r)
        \l[L 
        +
        \frac{\lambda L_{joint}}{pq}
        \r]\r)
    \]
    joint objective oracle calls and bits communicated from nodes to the server to reach $\varepsilon$ accuracy with respect to $\E\|\nabla F(\overline x^K)\|^2$, where $\overline{x}^K\sim U\{x^0,x^1,\dots,x^{K-1}\}$.
\end{corollary}

\paragraph{Discussion.} The communication pattern follows a three-regime mixture: no communication with probability $1-p$, full evaluation with probability $pq$, and mini-batch evaluation with probability $p(1-q)$. This induces a multiplicative factor $p(qN+(1-q)b)$ in both oracle and communication complexity, aligning stochastic gradient computation with communication reduction. Finally, incorporating local steps requires the use of the Cauchy-Schwarz inequality, which prevents recovering the classic mini-batch speedup \citep{li2021page} for $b>1$. Appendix~\ref{sec:jpage_star} restores this mini-batch gain by changing the correction's reference point.

\subsection{CJSAGA: Bridging Stochasticity-Aligned and classic Compression}

\begin{wrapfigure}[22]{r}{0.47\textwidth} %
\begin{minipage}{0.47\textwidth}
\vspace{-2.4em}%
\begin{algorithm}[H]
   \caption{CJSAGA}
   \label{alg:CJSAGA}
\begin{algorithmic}[1]
   \STATE{\bfseries For $k = 1,2,\dots,K$ do:}
   \STATE\hspace{0.5em}{\bfseries With probability $\mathbf{p}$:}\label{cjsaga_line:p}
   \STATE\hspace{1em}Sample $I_k \subset I$, $|I_k| = b$ \label{cjsaga_line:ef21_beginning}
   \STATE\hspace{1em}{\bfseries For $m = 1,2,\dots,M$ in parallel do:}   \STATE\hspace{1.5em}\alglinelabel{line_cjs:delta_def}${\Delta}_{i,m}^k = \Q\l(\hat{f}_i(x_m^k) - h_{i,m}^{k-1}\r), ~i\in I_k$
    \STATE\hspace{1.5em}\alglinelabel{line_cjs:h_update}$h_{i,m}^k = h_{i,m}^{k-1} + {\Delta}_{i,m}^k, ~i\in I_k$
    \STATE\hspace{1.5em}\alglinelabel{line_cjs:h_no_update}$h_{i,m}^k = h_{i,m}^{k-1}, ~i\in I \setminus I_k$
   \STATE\hspace{1.5em}Send $\Delta^k_{i,m}$ to the server
   \STATE\hspace{1em}{\bfseries For $i\in I_k$ server do:} 
   \STATE\hspace{1.5em}$h_{i}^k = h_{i}^{k-1} + \frac{1}{M}\sum_{m=1}^M\Delta_{i,m}^k$
   \STATE\hspace{1.5em}Broadcast $h_{i}^k$ to nodes \label{cjsaga_line:broadcast}
   
   \STATE\hspace{1em}{\bfseries For $m = 1,2,\dots,M$ in parallel do:}
   \STATE\hspace{1.5em}$\hat{g}^k_m = \frac{\lambda}{N}\sum_{i= 1}^{N}\nabla_{x_m}\L(h^{k-1}_i,x^{k})  \newline
            +\! \frac{\lambda}{b}\!
            \!\sum_{i\in I_k}\!\nabla_{x_m}\!\l(\L(h^k_i,x^{k}) \!-\! \L(h^{k-1}_i\!\!,x^{k}) \r)$\label{cjs:oracle}
   
   \STATE\hspace{0.5em}{\bfseries With probability $\mathbf{1-p}$:} \alglinelabel{line_cjs:(1-p)}
   \STATE\hspace{1em}{\bfseries For $m = 1,2,\dots,M$ in parallel do:}
   \STATE\hspace{1.5em}$\hat{g}^k_m = \hat g^{k-1}_m$
   \STATE\hspace{1.5em}$h_{i,m}^k = h_{i,m}^{k-1}$ \label{cjsaga_line:h_no_update}
   
    \STATE\hspace{0.5em}{\bfseries For $m = 1,2,\dots,M$ in parallel do:}
   \STATE\hspace{1em}$g^k_m = \nabla_{x_m}\frac{1}{N_{m}}\sum_{i_m=1}^{N_{m}}\L_{i_m}\l(f_{i_m}(x^k_m)\r)$\alglinelabel{line:cjs_g_def}
   \STATE\hspace{1em}$x_m^{k+1} = x_m^{k} - \gamma(\hat g^k_m + g^k_m)$
\end{algorithmic}
\end{algorithm}
\end{minipage}
\end{wrapfigure}
In federated optimization, the communication bottleneck may pose a more severe limitation on algorithmic performance than computational constraints. This naturally raises the question: \textit{Can additional compression be incorporated on top of the stochasticity-aligned one}?

To answer this, we focus on advanced techniques that combine \texttt{EF21} with variance reduction approaches. We first observe that the \texttt{EF21} scheme naturally maintains local states. A similar local memory mechanism forms the backbone of \texttt{SAG}-type variance reduction methods, which motivates us to begin with this class of algorithms. Moreover, in the analysis of the compressed communications, we rely on Lemma \ref{lem:L_1lip}, where the coincidence of the second arguments of the function $\nabla \L (\cdot,\cdot)$ plays a crucial role. This observation further supports the use of a \texttt{SAG}-type oracle of the form \eqref{eq:saga_type_oracle}.
\begin{equation}\label{eq:saga_type_oracle}
\begin{split}
    &\hat{g}^k_m = \frac{\lambda}{N}\sum_{i= 1}^{N}\nabla_{x_m}\L(\overline f_i(x^{k-1}),x^{k})
             \\ &\hspace{-1.1em}+\! \frac{\lambda}{|I_k|}\!
            \sum_{i\in I_k}\!\nabla_{x_m}\!\bigl(\L(\overline f_i(x^k),x^{k})
            \!-\! \L(\overline f_i(x^{k-1}),x^{k}) \bigr).
\end{split}
\end{equation}

We then introduce Algorithm \ref{alg:CJSAGA} \textbf{C}ompressed \textbf{J}oint \textbf{SAGA} - \texttt{CJSAGA}. Lines \ref{cjsaga_line:p} and \ref{line_cjs:(1-p)}-\ref{cjsaga_line:h_no_update} implement the local steps mechanism, which remains unchanged from the previous algorithms. Lines \ref{cjsaga_line:ef21_beginning}-\ref{cjsaga_line:broadcast} describe the error feedback scheme that enables communication-efficient updates of local and global states. The corresponding oracle is provided in Line \ref{cjs:oracle}. Due to this choice, only the logits associated with indexes $i\in I_k$ need to be transmitted. In contrast to \eqref{eq:saga_type_oracle}, the oracle employed here operates on the states $h^k_{i}$ rather than the ground-truth logits $\hat f_i (x^k)$.

The analysis of \texttt{CJSAGA} follows the same general structure as that of \texttt{JEF21}. The only substantial difference lies in the treatment of the oracle distortion bound, presented in Theorem \ref{th:ODB} for the case $q=0$ (inequalities \eqref{eq:page_begining}-\eqref{eq:eq:trible_decomposition_third_bound}). In this analysis, we introduce a virtual sequence $\tilde{h}^k_{i,m} = {h}^{k-1}_{i,m} + \Q_2\l( \hat f_i(x^k_m) - h^{k-1}_{i,m}\r)$ and exploit the key fact that $\frac{\lambda}{b}\sum_{i\in I_{k+1}} 
\l(
\nabla\L\l(h^{k}_{i},x^{k+1}\r)
    -\nabla\L\l(h^{k+1}_{i},x^{k+1}\r)\r)$ constitutes an unbiased estimator of $\frac{\lambda}{N} \sum_{i = 1}^N
    \l(\nabla\L\l( h^{k}_{i},x^{k+1}\r)
    -  \nabla\L\l( \tilde h^{k+1}_{i},x^{k+1}\r)\r)
    $.
Applying Lemma \ref{lem:L_1lip} together with the assumptions and definitions of $h^k_i, \tilde h^k_i, \Q_2$ yields a recursive upper bound on the oracle distortion, with additional terms of the form $\l\| 
      \hat{f}_i(x_m^{k}) - h_{i,m}^{k}\r\|,\l\| \hat{f}_i(x_m^{k}) - \tilde h^{k}_{i,m} \r\|$ and $\| x^{k+1}-x^k\|$.
The remainder of the proof is fully analogous to the derivations for \texttt{JEF21}. We state the final guarantees in Corollary \ref{cor:CJSAGA_complexity}.
\begin{corollary} \label{cor:CJSAGA_complexity}
    Let Assumptions \ref{ass:lip_con}- \ref{ass:minimizer} hold and $\gamma = \min\l\{\frac{1}{4L}; \frac{p}{2\sqrt{6} \lambda L_{joint} }; \frac{Mp\frac{\alpha_2b}{N}}{30\lambda L_{\L}\tilde{L}_{\hat f}^2 } \r\}$. Then,
    \[
        \mathcal{O}\l(\frac{1}{\varepsilon} \l[L 
        +
        \frac{\lambda L_{joint}}{p}
        +
        \frac{\lambda L_{\L}\tilde{L}^2_{\hat f}}{M p \frac{\alpha_2b}{N}} \r]\r)
    \]
    iterations, 
    \[
        \mathcal{O}\l(\frac{1}{\varepsilon}\cdot pN
        \l[L+
        \frac{\lambda L_{joint}}{p}+
        \frac{\lambda L_{\L}\tilde{L}^2_{\hat f}}{M p \frac{\alpha_2b}{N}} \r]\r)\]
    joint objective oracle calls, and
    \[
        \mathcal{O}\l(\frac{1}{\varepsilon} 
        \cdot N
        \l[p\frac{\alpha_2b}{N}L 
        +
        \frac{\alpha_2b}{N}\lambda L_{joint}
        +
        \frac{\lambda L_{\L}\tilde{L}^2_{\hat f}}{M} \r]\r)
    \]
    bits communicated from nodes to the server are required for Algorithm \ref{alg:CJSAGA} to reach $\varepsilon$ accuracy with respect to $\E\|\nabla F(\overline x^K)\|^2$, where $\overline{x}^K\sim U\{x^0,x^1,\dots,x^{K-1}\}$. 
\end{corollary}

\paragraph{Discussion.} As in the previous bounds, the effects of local steps and compression are isolated into separate terms. A distinctive feature is the factor $b/N$ before the compression rate $\alpha_2$. This fully aligns with the intuition behind the employed communication mechanism: at each iteration with ensembling, only the logits corresponding to $b$ out of $N$ joint observations are transmitted and compressed using the compressor $Q_2$, resulting in an effective compression rate of $\alpha_{\text{eff}} = \alpha_2 \frac{b}{N}$. Finally, we note that computing the oracle at Line \ref{cjs:oracle} of Algorithm \ref{alg:CJSAGA}, due to the term $\frac{\lambda}{N}\sum_{i= 1}^{N}\nabla_{x_m}\L(h^{k-1}_i,x^{k})$, requires computation over the entire joint dataset. This prevents any reduction in the number of oracle calls.

\subsection{CJPAGE: Restoring the Advantage in Oracle Calls}
We now aim to achieve an advantage in the number of oracle calls alongside the additional compression. To this end, we revisit the \texttt{CJSAGA} estimator (Line \ref{cjs:oracle}) and examine its mechanism in more detail. The second argument of the function $\nabla \L (\cdot,\cdot)$ in all terms corresponds to the current point $x^k$, reflecting the absence of stochasticity with respect to this argument and necessitating the computation of $\frac{\partial \overline f_i}{\partial x_m}\big|_{x_m=x^k_m}$ over the entire joint dataset. In contrast, the first argument of $\nabla \L (\cdot,\cdot)$ under the full sum $\sum_{i= 1}^{N}\nabla_{x_m}\L(h^{k-1}_i,x^{k})$ represents the local states from the previous iteration, while the correction sum $\sum_{i\in I_k}\nabla_{x_m}\l(\L(h^k_i,x^{k})- \L(h^{k-1}_i,x^{k}) \r)$ additionally uses $b$ updated states $h^k_i$ to complete the oracle into an unbiased estimate with a reduced number of compressed communications. To handle additional stochasticity, we should extend this mechanism to the weights $x$.

\begin{wrapfigure}[31]{r}{0.49\textwidth} %
\begin{minipage}{0.49\textwidth}
\vspace{-1.1em}
\begin{algorithm}[H]
   \caption{CJPAGE}
   \label{alg:CJPAGE}
\begin{algorithmic}[1]
   \STATE{\bfseries For $k=1,2,\dots,K$ do:}
   \STATE\hspace{0.5em}{\bfseries With probability $\mathbf{p}$:} \label{cjp_line:p}
   \STATE\hspace{1em}{\bfseries With probability $\mathbf{q}$:} \alglinelabel{line:cjp_pq}
   \STATE\hspace{1.5em}(1) $I^k = I$ 
   \STATE\hspace{1em}{\bfseries With probability $\mathbf{1-q}$:} \label{line:p(1-q)}
   \STATE\hspace{1.5em}(2) $I^k \subset I$, $|I^k| = b$\label{cjp_line:subset}
   \STATE\hspace{1em}{\bfseries For $m = 1,2,\dots,M$ in parallel do:}
   \STATE\hspace{1.5em}\alglinelabel{line:cjp_delta_def} ${\Delta}_{i,m}^k = \Q_{(\cdot)}\l(\hat{f}_i(x_m^k) - h_{i,m}^{k-1}\r),i\in I^k$
   \STATE\hspace{1.5em}\alglinelabel{line:cjp_h_update} $h_{i,m}^k = h_{i,m}^{k-1} + {\Delta}_{i,m}^k, ~i\in I^k$
   \STATE\hspace{1.5em}\alglinelabel{line:cjp_h_no_update} $h_{i,m}^k = h_{i,m}^{k-1}, ~i\in I \setminus I^k$
   \STATE\hspace{1.5em}Send $\Delta^k_{i,m}$ to the server
   \STATE\hspace{1em}{\bfseries For $i\in I^k$ server do:} 
   \STATE\hspace{1.5em}$h_{i}^k = h_{i}^{k-1} + \frac{1}{M}\sum_{m=1}^M\Delta_{i,m}^k$
   \STATE\hspace{1.5em}Broadcast $h_{i}^k$ to nodes \label{cjp_line:broadcast}
   
   \STATE\hspace{1em}{\bfseries For $m = 1,2,\dots,M$ in parallel do:}
   \STATE\hspace{0.2em}\alglinelabel{line:cjp_pq_oracle}$\left[\begin{array}{l}
            (1)\hat{g}^k_m = \lambda\frac{1}{N}\sum_{i = 1}^{N}\nabla_{x_m}\L(h^k_i,x^{k})\\
            (2)\hat{g}^k_m \!=\! \hat{g}^{k-1}_m  \!+\! \frac{\lambda}{b}\!
            \sum_{i\in I^k}\!\nabla_{x_m}\!\big(\L(h^k_i,x^{k})\\
            ~~~~~~~~~~~~-~ \L(h^{k-1}_i,x^{k-1}) \big)
        \end{array}\right.$
   
   \STATE\hspace{0.5em}{\bfseries With probability $\mathbf{1-p}$:} \alglinelabel{line:cjp_(1-p)}
   \STATE\hspace{1em}{\bfseries For $m = 1,2,\dots,M$ in parallel do:}
   \STATE\hspace{1.5em}$\hat{g}^k_m = \hat g^{k-1}_m$
   \STATE\hspace{1.5em}$h_{i,m}^k = h_{i,m}^{k-1}$ \label{cjp_line:h_noupd}
   
    \STATE\hspace{0.5em}{\bfseries For $m = 1,2,\dots,M$ in parallel do:}
   \STATE\hspace{1em}$g^k_m = \nabla_{x_m}\frac{1}{N_{m}}\sum_{i_m=1}^{N_{m}}\L_{i_m}\l(f_{i_m}(x^k_m)\r)$\alglinelabel{line:cjp_g_def}
   \STATE\hspace{1em}$x_m^{k+1} = x_m^{k} - \gamma(\hat g^k_m + g^k_m)$
\end{algorithmic}
\end{algorithm}
\vspace{-0.9em}{\small\itshape We provide an improved version of the algorithm in Appendix~\ref{sec:cjpage_star}.}\par
\end{minipage}
\end{wrapfigure}
To construct a variance reduction scheme with respect to $x$, we relax the requirement of identical second arguments of the function $\nabla \mathcal{L}(\cdot,\cdot)$ in the estimator and replace the correction sum with
$
    \frac{\lambda}{b}
            \sum_{i\in I^k}\nabla_{x_m}\l(\L(h^k_i,x^{k})- \L(h^{k-1}_i,x^{k-1}) \r).
$
Then, we note that replacing the full sum with $\frac{\lambda}{N}\sum_{i= 1}^{N}\nabla_{x_m}\L(h^{k-1}_i,x^{k-1})$ does not remove the need to process the entire joint dataset. To eliminate this limitation, two design choices arise. The first is to store a reference point $w^k$ together with the corresponding values $\frac{\partial \overline f_i}{\partial x_m}\big|_{x_m=\omega^k_m}$, leading to a \texttt{SAG}-type estimator. However, this approach increases the memory utilization. To avoid this overhead, we adopt an alternative approach: replacing the full sum in the oracle with the estimator from the previous iteration $g_m^{k-1}$, leading to a \texttt{PAGE}-type approximation %
$
    \hat{g}^k_m = \hat{g}^{k-1}_m
            + \frac{\lambda}{b}
            \sum_{i\in I^k}\nabla_{x_m}\l(\L(h^k_i,x^{k})- \L(h^{k-1}_i,x^{k-1}) \r).
$

We are now ready to present the \textbf{C}ompressed \textbf{J}oint \textbf{PAGE} - \texttt{CJPAGE} (Algorithm \ref{alg:CJPAGE}). Lines \ref{cjp_line:p}, \ref{line:cjp_(1-p)}-\ref{cjp_line:h_noupd} implement the local step mechanism. Lines \ref{line:cjp_delta_def}-\ref{cjp_line:broadcast} incorporate the error feedback scheme, analogous to \texttt{JEF21} and \texttt{CJSAGA}.
Finally, Lines \ref{line:cjp_pq_oracle}, \ref{line:cjp_pq}-\ref{cjp_line:subset} implement the \texttt{PAGE}-type estimator introduced above, which requires periodic processing of the full dataset. Notably, we employ different compressors, $\mathcal{Q}_1$ and $\mathcal{Q}_2$, for transmitting logits in iterations involving full or partial joint observation processing. This provides additional flexibility and enables stronger compression of logits during the iterations with full evaluations.

The theoretical analysis is presented in Theorem \ref{th:CJP} and follows the same structure as for the preceding algorithms, with a key difference in the treatment of the oracle distortion bound. In more detail, using points $x$ from different iterations in the oracle (Line \ref{line:cjp_pq_oracle}) complicates the application of Lemma \ref{lem:L_1lip}, which is central to the compression analysis. We overcome this challenge by separating the effects of compression and stochasticity via a carefully chosen add-and-subtract argument, applying the Cauchy-Schwarz \eqref{bi:CS} inequality in the derivation \eqref{eq:cjp_decomposition}. Essentially, it retains only the differences of terms with identical points $x$ in the compression-induced part. We provide the final guarantees in Corollary \ref{cor:cjp_complexity} below.
\begin{corollary}\label{cor:cjp_complexity}
    Let Assumptions \ref{ass:lip_con}- \ref{ass:minimizer} hold and $\gamma = \min\l\{\frac{1}{4L}; \frac{pq}{10 \lambda L_{joint} }; \frac{pqM\l[ \alpha_1q+\frac{\alpha_2b}{N}(1-q) \r]}{50\lambda L_{\L}\tilde{L}_{\hat f}^2 } \r\}$. Then Algorithm \ref{alg:CJPAGE} requires
    \[
        \mathcal{O}\l(\frac{1}{\varepsilon}
        \l[L 
        +
        \frac{\lambda L_{joint}}{pq}
        +
        \frac{\lambda L_{\L}\tilde{L}^2_{\hat f}}{pqM \l[ \alpha_1q+\frac{\alpha_2b}{N}(1-q) \r]} \r]\r)
    \]
    iterations,
    \[
        \mathcal{O}
        \l(
        \frac{1}{\varepsilon} \cdot 
        p\l(qN+(1-q)b\r)
        \l[L 
        +
        \frac{\lambda L_{joint}}{pq}
        +
        \frac{\lambda L_{\L}\tilde{L}^2_{\hat f}}{pqM \l[ \alpha_1q+\frac{\alpha_2b}{N}(1-q) \r]} \r]\r)
    \]
    joint objective oracle calls, and 
    \[
        \mathcal{O}\l(\frac{1}{\varepsilon}
        \cdot p\l( \alpha_1qN+\alpha_2(1-q)b \r)
        \l[L 
        +
        \frac{\lambda L_{joint}}{pq}
        +
        \frac{\lambda L_{\L}\tilde{L}^2_{\hat f}}{pqM \l[ \alpha_1q+\frac{\alpha_2b}{N}(1-q) \r]} \r]\r)
    \]
    bits communicated from nodes to the server to reach $\varepsilon$ accuracy with respect to $\E\|\nabla F(\overline x^K)\|^2$.
\end{corollary}

\paragraph{Discussion.}
As in the guarantees for \texttt{CJSAGA}, the effects induced by different mechanisms can be disentangled in the resulting bounds, while joint objective oracle complexity scales with $qN+(1-q)b$, compared with $N+b$ for \texttt{CJSAGA}.
The factor $\alpha_{\text{eff}} = \alpha_1q+\alpha_2\frac{b}{N}(1-q)$ in the denominator fully aligns with the underlying intuition and once again highlights the close analogy between stochasticity-aligned and classical compression mechanisms discussed in more detail in Appendix~\ref{sec:joint_perspective}.
\section{Experiments}

\paragraph{Setup.}
We evaluate our method on a personalized federated image classification task using ResNet-18~\citep{he2016deepresnet} trained on CIFAR-10~\citep{alex2009learning} across $10$ clients. An additional experimental setup on the larger Food-101 task is presented in Appendix~\ref{sec:food101_setup}.
To model statistical heterogeneity, we partition the data using a Dirichlet distribution with parameter $\alpha = 0.5$. 
Each client is assigned $1000$ local samples with client-specific label skew, along with access to a shared dataset of $3000$ samples. 
Performance is evaluated on client-specific validation sets that follow the same distribution as each client’s local data, capturing personalization quality. 
We focus on \texttt{CJPAGE} in ablations, as it represents the most advanced variant of our method.

\begin{wrapfigure}{l}{0.5\textwidth}
    \vspace{-1.5em}
    \centering
    \makebox[\linewidth][c]{\includegraphics[width=1.04\linewidth]{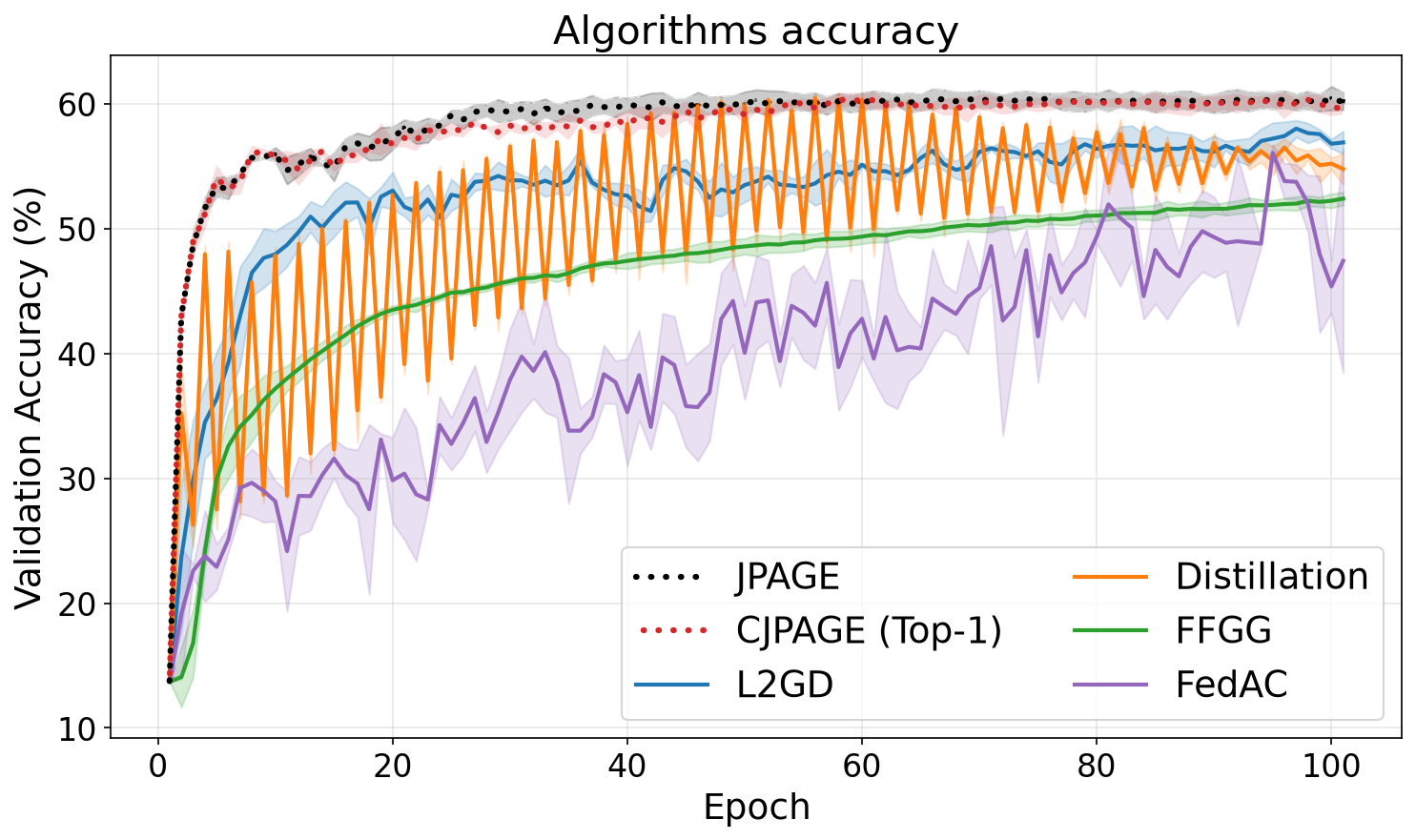}}
    \caption{\texttt{JPAGE} and \texttt{CJPAGE} against baselines.}
    \label{fig:main_baselines}
    \vspace{-1.5em}
\end{wrapfigure}

\paragraph{Baselines.}
We compare against several personalized federated learning methods:
(i) \texttt{FFGG}~\citep{mishchenko2023partially}, which splits parameters into shared and local components; 
(ii) \texttt{L2GD}~\citep{hanzely2020federated}, which regularizes local models toward a global solution; 
(iii) \texttt{FedAC}~\citep{s23229016}, a clustering-based approach for non-IID data; 
and (iv) \texttt{Distillation}~\citep{lin2020ensemble}, where clients align predictions via server-aggregated outputs.

\vspace{-0.3em}
\paragraph{Discussion.}
Figure~\ref{fig:main_baselines} highlights several important trends. 
First, \texttt{JPAGE} demonstrates stable and monotonic convergence, in contrast to \texttt{Distillation}, which suffers from late-stage degradation. 
Second, consistent improvements over \texttt{L2GD} and \texttt{FedAC} indicate better adaptation to heterogeneous client distributions. 
Finally, unlike clustering- or regularization-based methods, \texttt{JPAGE} does not rely on sensitive hyperparameter tuning or client grouping, resulting in more robust optimization behavior.

\begin{wraptable}[10]{l}{0.42\textwidth} %
\vspace{-1.9em}
\begin{braintablebox}{\linewidth}%
\begingroup
\centering
\caption{Per-client communication (MB) to reach $50\%$ validation accuracy.}
\label{tab:target_accuracy_communication}
\footnotesize
\renewcommand{\arraystretch}{0.8}
\begin{tabular}{@{}lcc@{}}
\toprule
Method & Uplink & Downlink \\
\midrule
\texttt{JPAGE} & $0.65\pm0.2$ & $0.65\pm0.2$ \\
\texttt{CJPAGE} & $0.10\pm0.03$ & $0.65\pm0.2$ \\
\texttt{Distillation} & $0.44\pm0.07$ & $0.44\pm0.07$ \\
\texttt{L2GD} & $2700\pm600$ & $2700\pm600$ \\
\texttt{FFGG} & $2800\pm300$ & $2800\pm300$ \\
\texttt{FedAC} & $620\pm50$ & $620\pm50$ \\
\bottomrule
\end{tabular}
\endgroup
\end{braintablebox}
\vspace{-1em}
\end{wraptable}

Table~\ref{tab:target_accuracy_communication} reports per-client communication required to reach $50\%$ validation accuracy. \texttt{CJPAGE} has the lowest uplink cost among the compared methods. Its downlink exceeds its uplink since compression is applied only to client-to-server messages. This advantage combines the small dimension of logits for selected observations ($a\ll d$, where $d$ is the model dimension) with local steps, mini-batching, and compression. In the same ResNet-18/CIFAR-10 setting, the configuration $N=3000$, $b=64$, $p=q=0.1$ with Top-1 compression and $32$-bit logits yields an expected uplink payload of approximately $1.1\times10^3$ bits per client update. In stark contrast, an uncompressed ResNet-18 gradient requires approximately $3.5\times10^8$ bits.

Figure~\ref{fig:ablation_main} shows that reducing $C   $ parameter in \texttt{Top-C} compressor (i.e., increasing compression) leads to only a minor degradation in accuracy, while preserving overall convergence behavior across different values of $p$. 
Hence, aggressive compression appears to be the best choice for the considered setup, indicating the robustness of the method to communication constraints.
Additional ablations on compression, local-step probability, and communication cost, as well as full experimental details, are provided in Appendix~\ref{sec:exp_appendix}.

\vspace{-0.9em}
\begin{figure}[H]
    \centering
    \begin{minipage}[t]{0.49\textwidth}
        \centering
        {\footnotesize $p=1.0$}\par\vspace{0.2em}
        \includegraphics[width=0.75\linewidth]{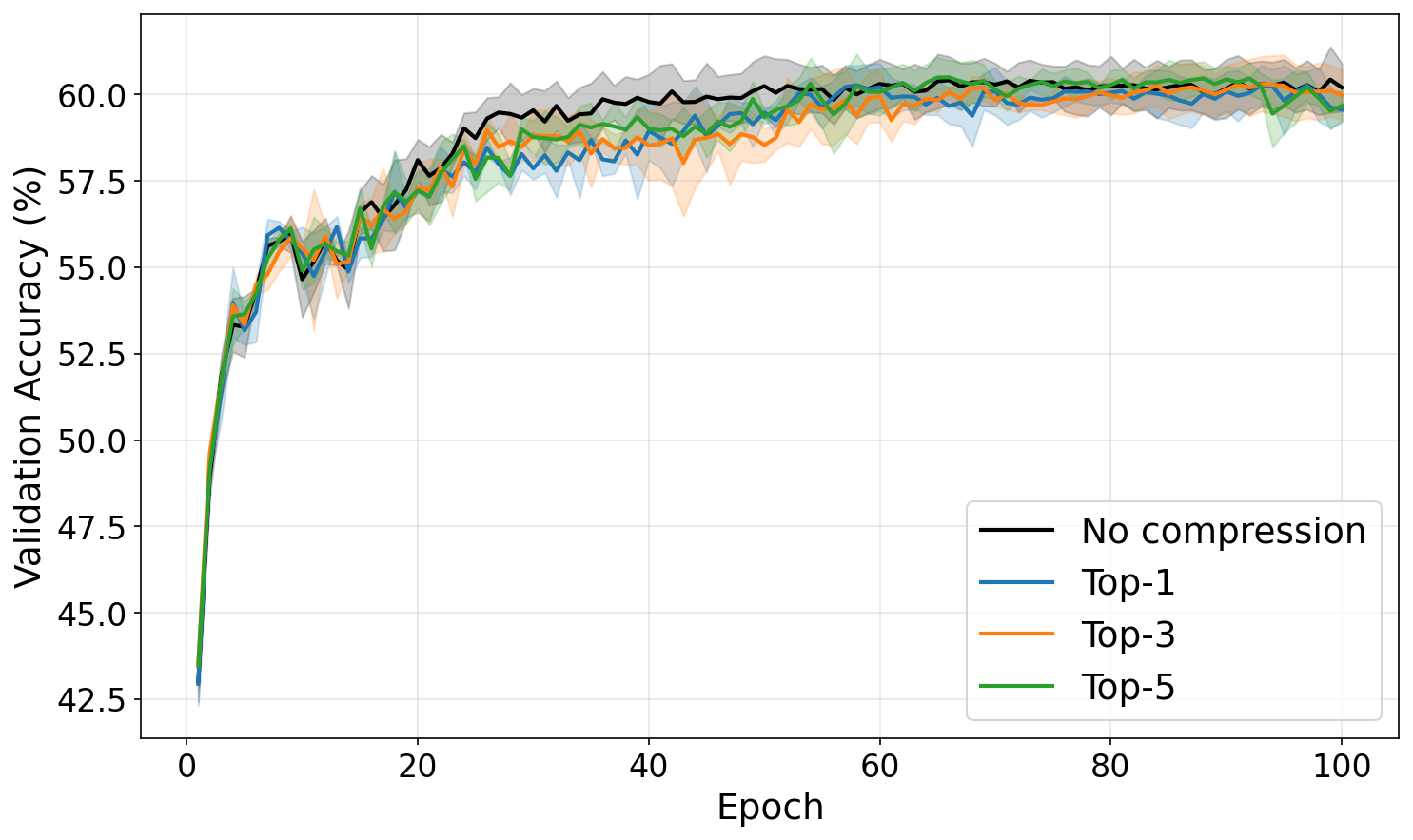}
    \end{minipage}\hfill
    \begin{minipage}[t]{0.49\textwidth}
        \centering
        {\footnotesize $p=0.1$}\par\vspace{0.2em}
        \includegraphics[width=0.75\linewidth]{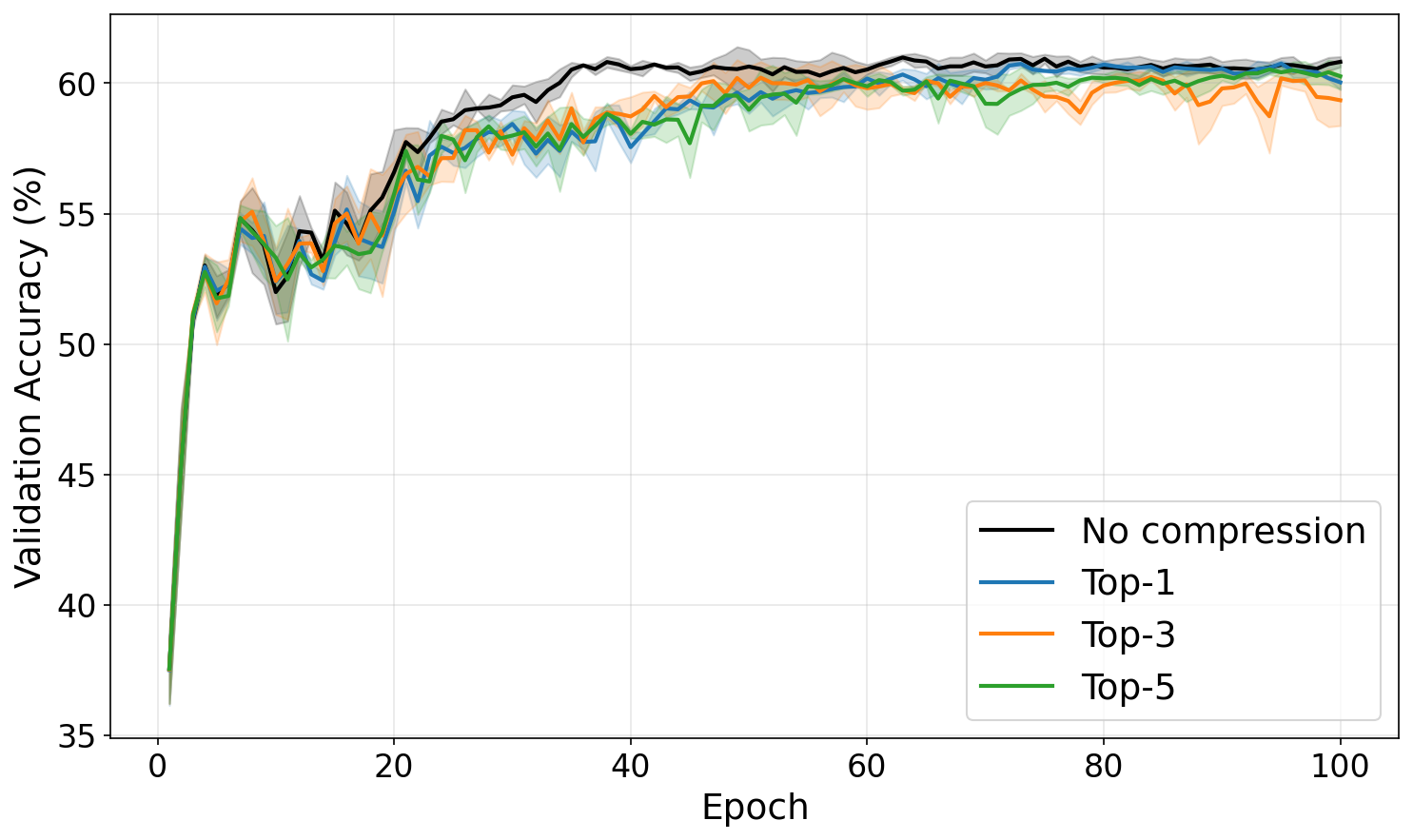}
    \end{minipage}
    \vspace{-0.4em}
    \caption{Acc. vs epoch across different $C,p$.}
    \label{fig:ablation_main}
\end{figure}
\vspace{-1.8em}
\paragraph{Summary.}
Overall, \texttt{CJPAGE} consistently outperforms strong personalized federated learning baselines, exhibits stable training dynamics under non-IID data, and admits communication-efficient variants with minimal loss in performance. Exchanging logits creates a distinct communication tradeoff: a full joint update scales with $aN$, the output dimension and the shared-set size, rather than the model dimension $d$ of a gradient update. Standard compression and local steps reduce the payload and frequency of these updates without changing their dependence on $N$. Stochasticity-aligned compression changes that dependence: a mini-batch update sends logits for $b$ instead of $N$ observations. Theoretically, this softens the dependence of total communication on $N$ from linear to $\sqrt N$ when $b\sim\sqrt N$ and $q=b/N$ (Appendix~\ref{sec:jpage_star}).

\section{Conclusion}
In this work, we present a systematic view of communication efficiency in the federated ensembling setup. On the one hand, we extend classic techniques such as local steps and compression to this setting. On the other hand, we explore new opportunities enabled by its deviation from the standard FL formulation. These insights inform the design of four algorithms: \texttt{JEF21}, \texttt{JPAGE}, \texttt{CJSAGA}, and \texttt{CJPAGE}. For each of them, we establish convergence guarantees in the smooth non-convex setting. The proposed methods incorporate advanced variance reduction and error-feedback techniques while simultaneously combining multiple communication-efficiency mechanisms, thereby enhancing their practical relevance. Conducted experiments verify our findings.
\section{Limitations and future work}\label{sec:limitations}
\paragraph{Implementation constraints.}
To evaluate the joint objective, each client computes logits, retains the corresponding computation graph until the aggregated values arrive from the server, and then performs backpropagation. This can constrain gradient accumulation, where several forward and backward passes contribute to a single optimizer step. If the joint data are processed in microbatches whose logits are communicated together, the client must retain each microbatch's graph and activations until aggregation or recompute its forward pass to rebuild the graph before backpropagation. Without gradient accumulation, only one such graph is needed at a time, so this constraint introduces no additional storage or recomputation.

\paragraph{Cross-algorithm guidance.} The four methods progressively combine local steps, variance reduction, and two forms of compression. Their effects on joint-dataset processing and logit communication suggest the following choices. When communication is the sole bottleneck, \texttt{JEF21} (Algorithm~\ref{alg:JEF21}) offers the simplest direct reduction through compression.
If further communication reduction is needed, \texttt{CJSAGA} (Algorithm~\ref{alg:CJSAGA}) adds stochasticity-aligned compression. When clients cannot process the full shared set at every joint update, \texttt{JPAGE} (Algorithm~\ref{alg:JPAGE}) reduces oracle work.
 If communication is also limiting, \texttt{CJPAGE} (Algorithm~\ref{alg:CJPAGE}) combines these mechanisms with standard compression. These recommendations require systematic validation across model scales, compute and network regimes, which we leave to future work.

\renewcommand{\acksection}{\section*{Acknowledgments}}
\newpage
\begin{ack}
The contribution of Valery Parfenov to this study was supported by the Ministry of Science and Higher Education of the Russian Federation, project FEWZ-2024-0052.
\end{ack}

\end{mainpart}

\begin{appendixpart}
\allowdisplaybreaks

\section{A Joint Perspective on Stochasticity-Aligned and Classic Compression}\label{sec:joint_perspective}

\begin{wrapfigure}{l}{0.18\textwidth}
    \centering
    \vspace{-1.1em}

    \begin{minipage}{0.17\textwidth}
        \centering
        \includegraphics[width=\linewidth]{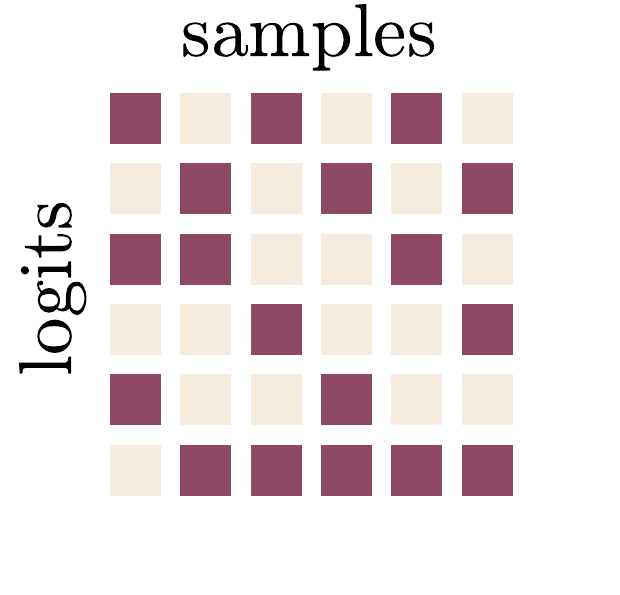}
        \\[-0.4em]
        {\footnotesize $(i)$ Top-$K$}
    \end{minipage}

    \vspace{0.0em}

    \begin{minipage}{0.17\textwidth}
        \centering
        \includegraphics[width=\linewidth]{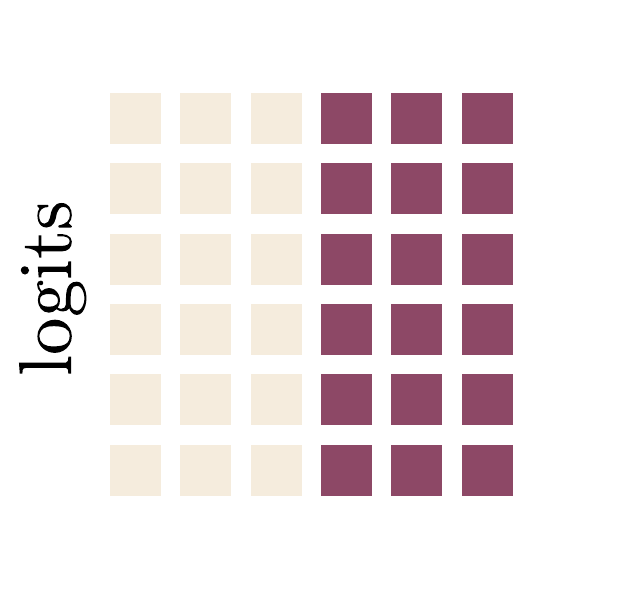}
        \\[-0.3em]
        {\footnotesize $(ii)$ Structured}
    \end{minipage}

    \vspace{0.0em}

    \begin{minipage}{0.17\textwidth}
        \centering
        \includegraphics[width=\linewidth]{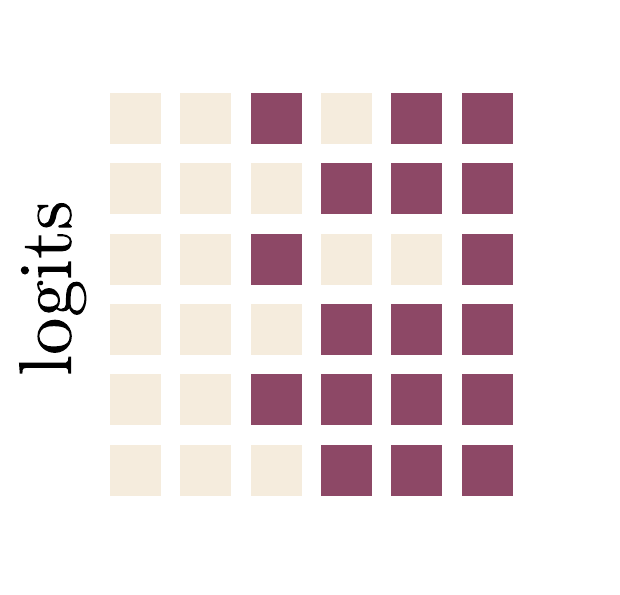}
        \\[-0.3em]
        {\footnotesize $(iii)$ Combination}
    \end{minipage}

    \vspace{0.0em}
    \caption{sparsification illustration}
    \label{fig:sparsification}
    \vspace{-1.0em}
\end{wrapfigure}

The mechanisms described in the main text, along with the derived bounds, reveal a similarity between stochasticity-aligned and classic compression. In this section, we elaborate on this connection.

One of the most widely used compression mechanisms in practice is sparsification. For contractive operators, a canonical example is the \texttt{Top-C} method, which retains only the $C$ largest components of its input and sets the remaining ones to zero. For $a$-dimensional logits, its contraction rate in Definition~\ref{def:contractive_compressor} is $\alpha=C/a$. In our setting, the compressed quantity can be viewed as a matrix. Its columns correspond to logits for individual samples, while the rows represent logits of a given class across different data points. The output of a \texttt{Top-50} compressor is illustrated in panel $(i)$ of Figure \ref{fig:sparsification}. Such a mechanism can be directly employed in \texttt{JEF21}.

Stochasticity-aligned compression operates by updating logits $\hat f_i(x_m)$ (or states $h_{i,m}^k$) only for a subset of all observations. For each sample, either all logits (or states) are transmitted, or none of them. This behavior is illustrated in panel $(ii)$ of Figure \ref{fig:sparsification}. To ensure comparable communication across all variants, we sparsify half of the inputs in this illustration. In light of the above, stochasticity-aligned compression can be viewed as a form of structured sparsification.   Importantly, the absence of updates for a subset of samples enables computations to be performed only on a fraction of the data, thereby reducing the number of oracle calls per iteration, as in \texttt{JPAGE}.

Finally, it is possible to transmit logits (states) for a fraction of the dataset and use additional sparsification, as done in \texttt{CJSAGA} and \texttt{CJPAGE}. This regime is depicted in panel $(iii)$ of Figure \ref{fig:sparsification}.

\section{Additional Related Works}\label{app:additional_related}
We thoroughly covered ensembles and their natural adaptability to the federated learning setting in the introduction. In this section, we focus on another relevant fields for our work: variance reduction and communication efficiency.

\paragraph{Variance reduction.}

In the context of modern large-scale problems, computing the full gradient is often computationally prohibitive \citep{bottou2010large,dean2012large}, making stochastic optimization particularly relevant. One of the earliest methods for working with stochastic oracles is \texttt{SGD} \citep{robbins1951stochastic}, which offers computational advantages but suffers from non vanishing variance \citep{bottou2009curiously,moulines2011non,gower2020variance} and converges only to a neighborhood of the optimum.
To address this issue, variance reduction (VR) methods \citep{roux2012stochastic} were developed. These algorithms share a common idea: leveraging information from previous iterations to improve the quality of gradient approximations. 
Currently, two orthogonal approaches have emerged in this line of research. The first relies on storing previously computed mini-batch gradients and therefore incurs additional memory overhead. The earliest algorithm in this branch is \texttt{SAG} \citep{roux2012stochastic}, followed by a major advancement with \texttt{SAGA} \citep{defazio2014saga}, which employs an unbiased gradient estimator and is adapted to proximal operators. Further extensions of the gradient history paradigm include \texttt{L-SAGA} and \texttt{SAGA-AS} \citep{qian2019saga}.
The second, orthogonal approach avoids additional memory requirements but periodically necessitates computing the full gradient with a small probability. This line of work originated with \texttt{SVRG} \citep{johnson2013accelerating} and was followed by \texttt{SARAH} \citep{nguyen2017sarah}. More recently, \texttt{PAGE} \citep{li2021page} was proposed, replacing the nested loop structure with a probabilistic update scheme. Contemporary representatives of this family include \texttt{SPIDER} \citep{fang2018spider}, \texttt{STORM} \citep{cutkosky2019momentum}, and \texttt{Katyusha} \citep{allen2018katyusha}.

\paragraph{Communication efficiency.}
One of the primary contemporary approaches in this area is \textit{compression methods}. Their core idea is to mitigate the high costs of communication by compressing the transmitted information. Early works on compression focused on one-bit quantization \citep{seide20141, bernstein2018signsgd}. Subsequently, the community formalized this paradigm through the introduction of unbiased and contractive compression operators \citep{beznosikov2023biased}. 

 One of the first compression algorithms was \texttt{QSGD} \cite{alistarh2017qsgd}, a  version of \texttt{SGD} with quantized communications. Notably, even with exact local oracles, it converged only to a neighborhood of the optimum. Indeed, it exhibits substantial similarity to the \texttt{SGD} issue mentioned in the previous paragraph: as the algorithm approaches the optimum, the gradient of a smooth function approaches zero, while \texttt{SGD} and \texttt{QSGD} oracles can substantially deviate from zero, causing unstable behavior near the minima.
Using a variance reduction-inspired modification -- transmitting the difference of local oracles rather than their absolute values -- the authors of the \texttt{DIANA} \citep{mishchenko2025distributed} algorithm overcame this problem. Subsequent works \citep{gorbunov2021marina, tyurin2022dasha} introduced variance reduction techniques for the local oracles themselves.

For practical applications, contractive compressors have proven to be the most effective \citep{alistarh2018convergence, beznosikov2023biased}, with \texttt{Top-$k$} sparsification as their primary representative. A major breakthrough in contractive compression was the error feedback technique, initially proposed as a successful heuristic \citep{seide20141, strom2015scalable}, and later accompanied by theoretical guarantees \citep{stich2018sparsified, karimireddy2019error}. Later, \citeauthor{richtarik2021ef21} showed that local state difference compression can be interpreted as a variant of the error feedback, which led to the development of the \texttt{EF21} \citep{richtarik2021ef21} algorithm with a simplified design and convergence analysis in a nonconvex setup. 
The most recent improvements in this area are presented in \citep{fatkhullin2025ef21, gao2025accelerated}.

An orthogonal direction for improving communication efficiency is the use of \textit{local steps} \citep{stich2018local, gorbunov2021local}. The key insight in this area is that clients can update their models independently after computing gradients on their own data. Performing several such local updates, followed by the aggregation and averaging of the client models, allows for effectively taking a larger optimization step per communication round. 
Incorporating this procedure into \texttt{SGD} led to the first algorithm in this area, known as \texttt{LocalSGD} \citep{stich2018local}. However, this idea is not a remedy for the communication bottleneck in federated learning. In particular, using an excessively large number of local updates may cause clients to overfit to their local data, and averaging may fail to produce a high-quality state. This phenomenon, known as \textit{client drift} \citep{shi2022optimization}, prevents learning a global model within a single communication round and necessitates periodic communication \citep[Table 3]{karimireddy2020scaffold}. 
A major subsequent step in this direction was the \texttt{SCAFFOLD} algorithm \citep{karimireddy2020scaffold}. Inspired by the variance reduction technique \texttt{SAGA} \citep{defazio2014saga}, the authors introduced a variance-reduced scheme for local steps that leverages the most recently aggregated global gradient to mitigate client drift.
The ideas behind \texttt{LocalSGD} and \texttt{SCAFFOLD} have demonstrated strong practical performance and have been widely developed within the research community \citep{murata2021bias, karimireddy2021breaking, mishchenko2022proxskip, takezawa2025fedmuon}. Nevertheless, understanding local-step methods from the perspective of theoretical guarantees remains challenging and leaves several open questions \citep{luo2025revisiting}. For example, it has not yet been theoretically established that local steps provide acceleration under a general non-convex federated learning setup.

\clearpage
\section{Additional experiments}\label{sec:exp_appendix}
\subsection{Additional experimental details for ResNet-18/CIFAR-10}\label{C5}
This subsection reports the hyperparameters of the methods compared in Figure~\ref{fig:main_baselines}. All experiments ran for $100$ epochs. A grid search over the \texttt{JPAGE} learning rate $\gamma$ and joint-loss weight $\lambda$ selected $\gamma=10^{-3}$, linearly decayed to $10^{-5}$, and $\lambda=1$. \texttt{CJPAGE} used the same learning-rate schedule and $\lambda$. For Figure~\ref{fig:main_baselines}, we set $p=1$ and fixed $b=64$ and $q=0.1$ without tuning for both methods, \texttt{CJPAGE} additionally used Top-$C$ compression with $C=1$.

We utilized the following configurations for the baseline methods, selected based on their respective optimal performances:
\begin{itemize}
    \item \texttt{FedAC}: We set the clustering thresholds $\alpha = 5.0$ and $\beta = 0.0$. The number of local epochs is set to $E=1$, and the learning rate is set to $\gamma=0.001$.
    \item \texttt{L2GD}: We use probability $p=0.75$ and $\lambda = 1.0$. The learning rate is set to $\gamma=0.001$.
    \item \texttt{FFGG}: Following the partial personalization strategy, we designated the final classifier layer as local parameters and the remaining layers as global parameters. We used separate learning rates: $\gamma_{global} = 0.001$ for shared parameters and $\gamma_{local} = 0.01$ for private parameters. The method was configured with $k=5$ and $\tau=6$.
    \item \texttt{Distillation}: We perform a distillation epoch after each local epoch. We pick learning rate $\gamma=0.001$.
\end{itemize}

The experiments are implemented in Python using the PyTorch library \citep{torch}, leveraging both a single CPU (Intel Xeon 2.20 GHz) and a single GPU (NVIDIA A100) for computation. The total runtime for all experiments is approximately 100 GPU-hours.
Unless stated otherwise, subsequent experiments use these hyperparameter settings.

\subsection{Experimental setup}
We evaluate our theoretical findings on a classic federated learning classification task. We train the ResNet-18 \citep{he2016deepresnet} model on the subset of CIFAR-10 \citep{alex2009learning} dataset shared across 10 clients.

The shared part of the dataset, corresponding to the joint component of loss \eqref{eq:objective}, consists of $3000$ samples and is distributed across all clients. 
Following the characteristic features of the federated setup, each node is additionally endowed with a local dataset of $1000$ observations that have a client-specific class distribution. The complete data partitioning is constructed to model data heterogeneity using a Dirichlet distribution with parameter $\alpha = 0.5$, a commonly adopted choice in federated learning, and is reported in Table \ref{tab:data_train}.

\begin{table}[h]
\centering
\caption{Distribution of training and shared datasets across clients.}
\label{tab:data_train}
\resizebox{\textwidth}{!}{
\begin{tabular}{|l|ccccccccccc|}
\hline
Class & $C_1$ & $C_2$ & $C_3$ & $C_4$ & $C_5$ & $C_6$ & $C_7$ & $C_8$ & $C_9$ & $C_{10}$ & Shared \\
\hline
airplane   &   1 & 197 & 138 &  23 &  67 &  69 &  49 &  83 &   2 &  83 & 300 \\
automobile &  89 &   0 &  40 & 185 &  60 &  98 &   1 & 103 &  68 &   2 & 300 \\
bird       & 258 &   0 &  97 & 110 & 132 &  36 &   5 &  33 & 488 &  19 & 300 \\
cat        &  29 & 377 &   0 &   5 &  99 & 216 & 127 & 326 &  12 & 133 & 300 \\
deer       & 155 &  74 & 159 &  36 & 453 & 183 & 512 &  52 &  52 &   5 & 300 \\
dog        &  16 &  45 & 184 &  34 &   2 &  63 &  67 &  75 &  70 &  66 & 300 \\
frog       &  11 &  41 & 257 & 365 &   2 &  33 & 204 & 293 & 234 & 456 & 300 \\
horse      &   0 &  49 &  46 &  22 &   9 & 103 &   0 &  28 &  64 &  40 & 300 \\
ship       & 410 & 182 &  78 & 105 &  21 & 167 &  20 &   0 &   8 & 109 & 300 \\
truck      &  31 &  35 &   1 & 115 & 155 &  32 &  15 &   7 &   2 &  87 & 300 \\
\hline
Total      &1000 &1000 &1000 &1000 &1000 &1000 &1000 &1000 &1000 &1000 &3000 \\
\hline
\end{tabular}
}
\end{table}

We evaluate models performance on personalized data distributions. To this end, each client is assigned a validation dataset with a corresponding class partition, represented in Table \ref{tab:data_val}.

\begin{table}[t]
\centering
\caption{Distribution of classes across clients validation datasets.}
\label{tab:data_val}
\resizebox{0.8\textwidth}{!}{
\begin{tabular}{|l|cccccccccc|}
\hline
Class & $C_1$ & $C_2$ & $C_3$ & $C_4$ & $C_5$ & $C_6$ & $C_7$ & $C_8$ & $C_9$ & $C_{10}$ \\
\hline
airplane   &  0 & 99 & 69 & 11 & 34 & 34 & 25 & 42 &  1 & 42 \\
automobile & 45 &  0 & 20 & 93 & 29 & 49 &  0 & 52 & 34 &  1 \\
bird       &129 &  0 & 48 & 55 & 66 & 18 &  2 & 16 &244 &  9 \\
cat        & 14 &189 &  0 &  2 & 50 &108 & 64 &163 &  6 & 67 \\
deer       & 78 & 37 & 80 & 18 &227 & 92 &256 & 26 & 26 &  2 \\
dog        &  8 & 22 & 92 & 16 &  1 & 31 & 34 & 37 & 35 & 32 \\
frog       &  5 & 20 &129 &183 &  1 & 16 &102 &147 &117 &228 \\
horse      &  0 & 25 & 23 & 11 &  4 & 52 &  0 & 14 & 32 & 20 \\
ship       &205 & 91 & 39 & 53 & 10 & 84 & 10 &  0 &  4 & 55 \\
truck      & 16 & 17 &  0 & 58 & 78 & 16 &  7 &  3 &  1 & 44 \\
\hline
Total      &500 &500 &500 &500 &500 &500 &500 &500 &500 &500 \\
\hline
\end{tabular}
}
\end{table}

\subsection{Comparison of JPAGE with the baselines}

We compare Algorithm \ref{alg:JPAGE} with personalized federated learning approaches, namely \texttt{FFGG} \citep{mishchenko2023partially}, \texttt{L2GD} \citep{hanzely2020federated}, and the clustering-based method \texttt{FedAC} \citep{s23229016}. \texttt{FFGG} introduces a partially personalized framework that splits variables into shared global parameters, which are used to learn data representations, and private local parameters that are fine-tuned for specific clients. \texttt{L2GD} incorporates a regularization term that penalizes deviations of local models from the global average. \texttt{FedAC} addresses non-IID data via automatic clustering, dynamically grouping clients. Finally, we include a \texttt{Distillation} \citep{lin2020ensemble} baseline where clients align their objectives by training to predict the server-aggregated mean of all client outputs.

As summarized in Table \ref{tab:results_comparison}, the proposed method \texttt{JPAGE} achieves the highest performance with a validation accuracy of $60.40\%$, outperforming the \texttt{L2GD}, \texttt{FFGG}, and \texttt{FedAC} baselines. Additionally, Figure \ref{fig:main_baselines} illustrates the convergence trajectories throughout the training process. Although the \texttt{Distillation} approach reaches comparable peak accuracy, it exhibits performance degradation in the later stages, whereas \texttt{JPAGE} and \texttt{CJPAGE} maintain stability while converging.

\begin{table}[H]
\centering
\caption{Comparison of JPAGE, CJPAGE with varying $C$ and fixed $p=1.0$, and the baselines in terms of the average of the five highest validation accuracies achieved during training.}
\label{tab:results_comparison}
\resizebox{\textwidth}{!}{
\begin{tabular}{l|c|c|c|c|c|c|c|c}
\toprule
Method & \textbf{\texttt{JPAGE} (Ours)} & \texttt{L2GD} & \texttt{Distillation} & \texttt{FedAC} & \texttt{FFGG} & \textbf{\texttt{CJPAGE}} ($C=5$) & \textbf{\texttt{CJPAGE}} ($C=3$) & \textbf{\texttt{CJPAGE}} ($C=1$)\\
\midrule
Accuracy (\%) & \textbf{60.40} & 57.56 & 60.31 & 57.51 & 52.19 & \textit{59.67} & \textit{59.99} & \textit{59.57}\\
\bottomrule
\end{tabular}
}
\end{table}

The proposed methods combine compression, local steps, and joint-dataset mini-batching in different ways. The following sections examine their practical effects.

\subsection{Ablation study on the compression rate}

We evaluate the impact of the compression rates $\alpha_1$ and $\alpha_2$ on the performance of \texttt{CJPAGE} (Algorithm \ref{alg:CJPAGE}). We set $\alpha_1 = \alpha_2$ (both equal to $C/a$ for Top-$C$ compression) and vary $C \in \{1, 3, 5, 10\}$ accordingly for different ensembling probabilities $p \in \{0.1, 0.3, 1.0\}$. Figure~\ref{fig:ablation_compression_epoch} shows accuracy against training epochs (top) and transferred bits (bottom).
As observed, introducing compression leads to mild degradation in performance. However, further increasing the compression level does not yield a statistically significant deterioration. At the same time, decreasing $C$ substantially reduces uplink communication. In this light, aggressive compression appears to be the most favorable choice for the considered setup.

\begin{figure}[htbp]
    \centering
    \begin{minipage}{0.32\textwidth}
        \centering
        \includegraphics[width=\linewidth]{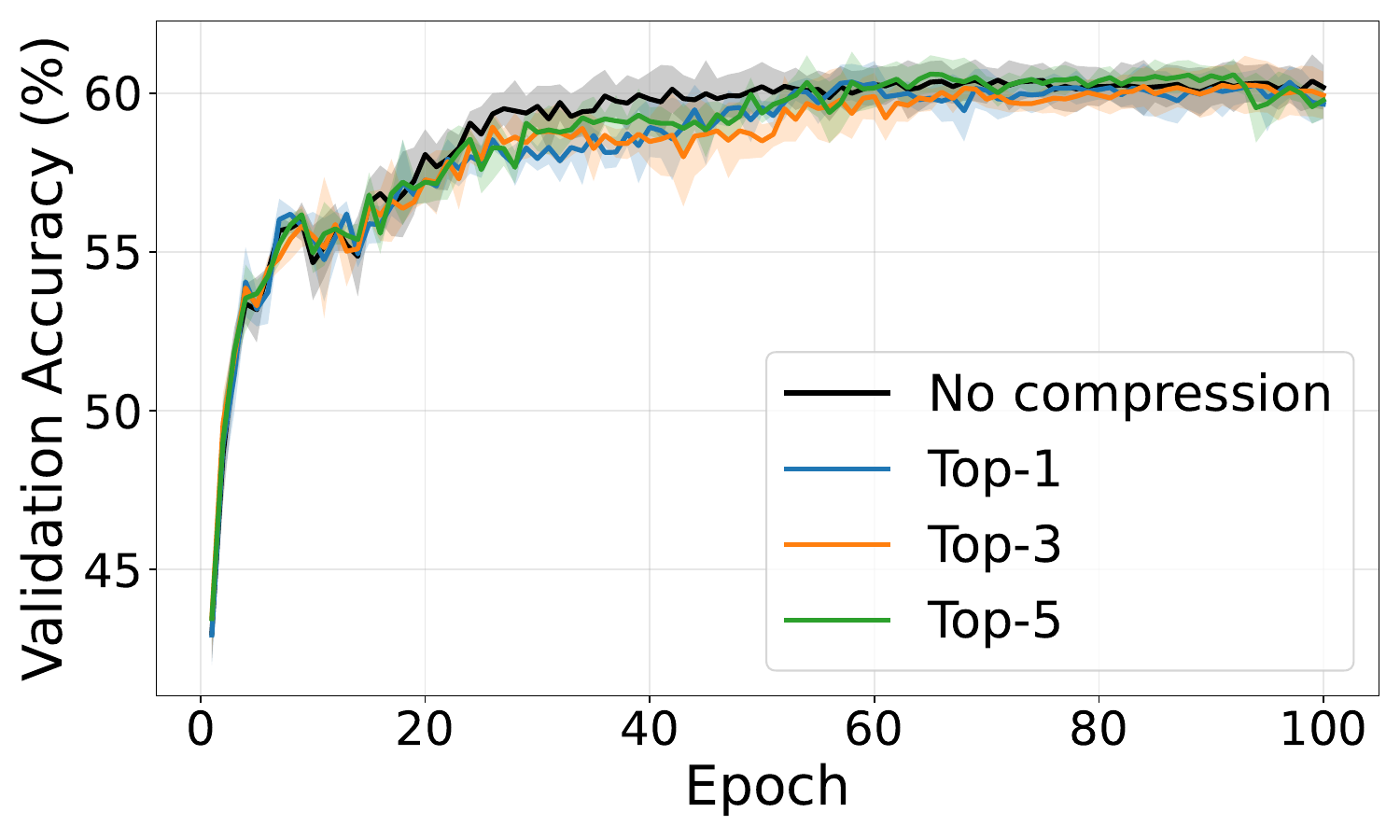}
        \\[-0.4em]
        {\footnotesize $(i)$ $p=1.0$}
    \end{minipage}
    \hfill
    \begin{minipage}{0.32\textwidth}
        \centering
        \includegraphics[width=\linewidth]{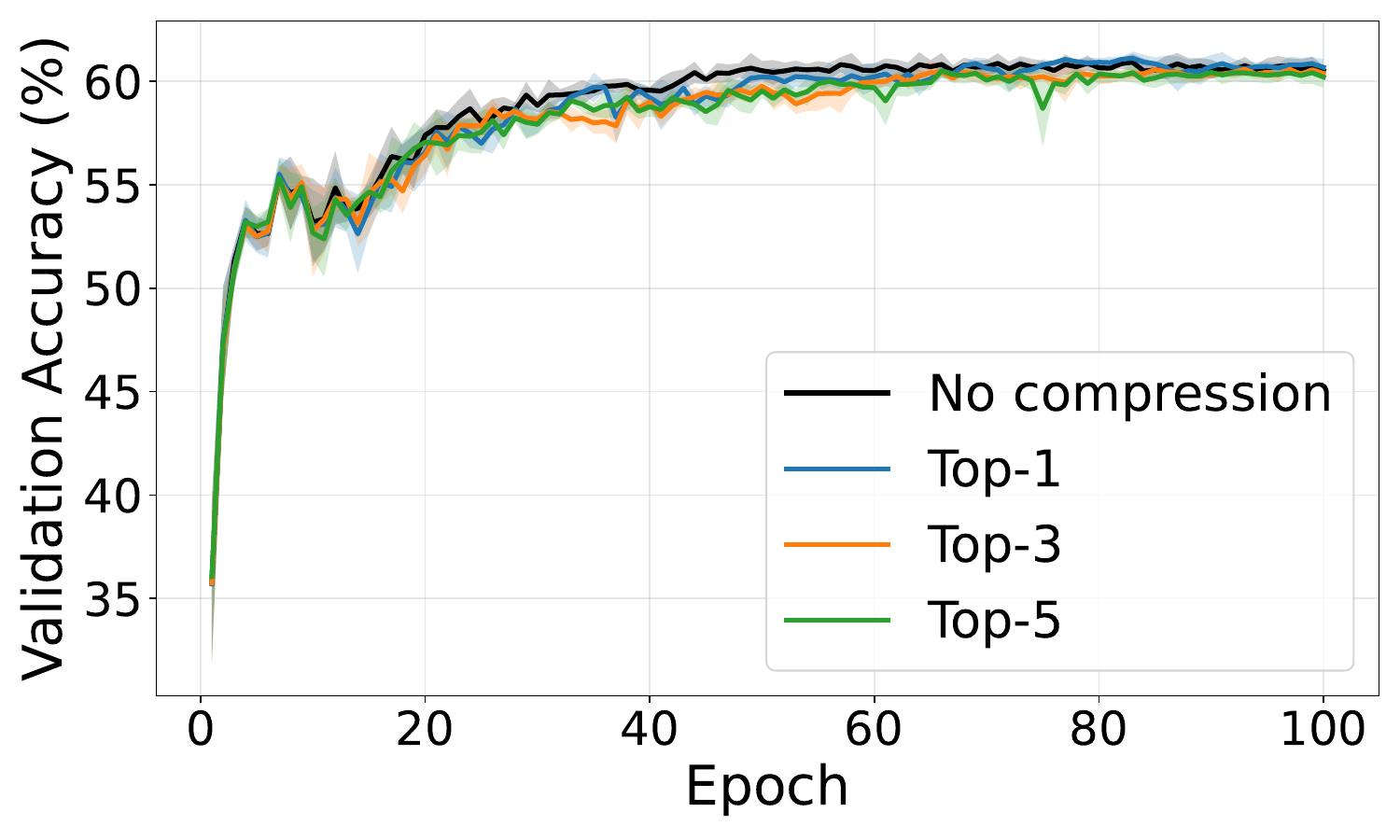}
        \\[-0.4em]
        {\footnotesize $(ii)$ $p=0.3$}
    \end{minipage}
    \hfill
    \begin{minipage}{0.32\textwidth}
        \centering
        \includegraphics[width=\linewidth]{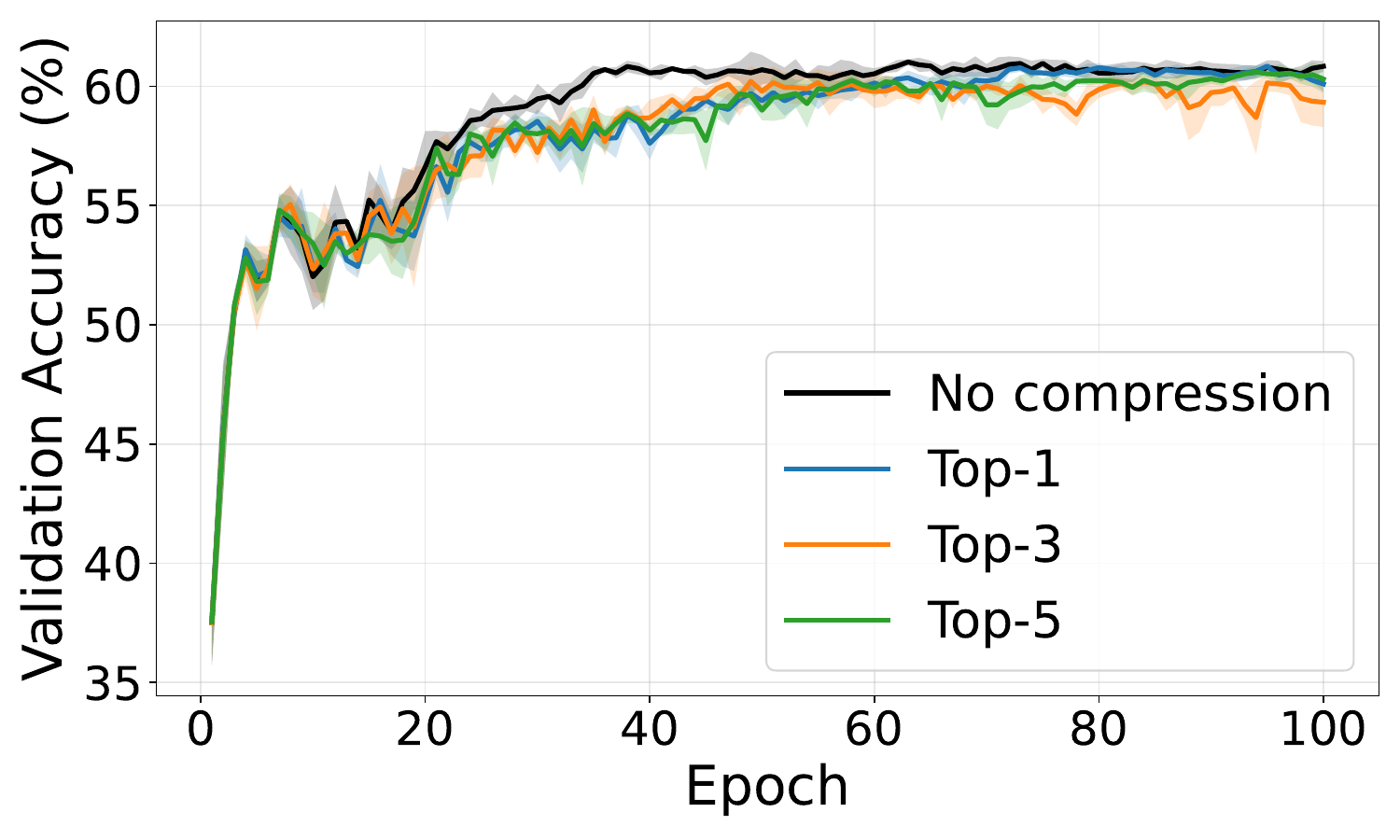}
        \\[-0.4em]
        {\footnotesize $(iii)$ $p=0.1$}
    \end{minipage}
    \hfill
    \par\vspace{0.3em}
    \begin{minipage}{0.32\textwidth}
        \centering
        \includegraphics[width=\linewidth]{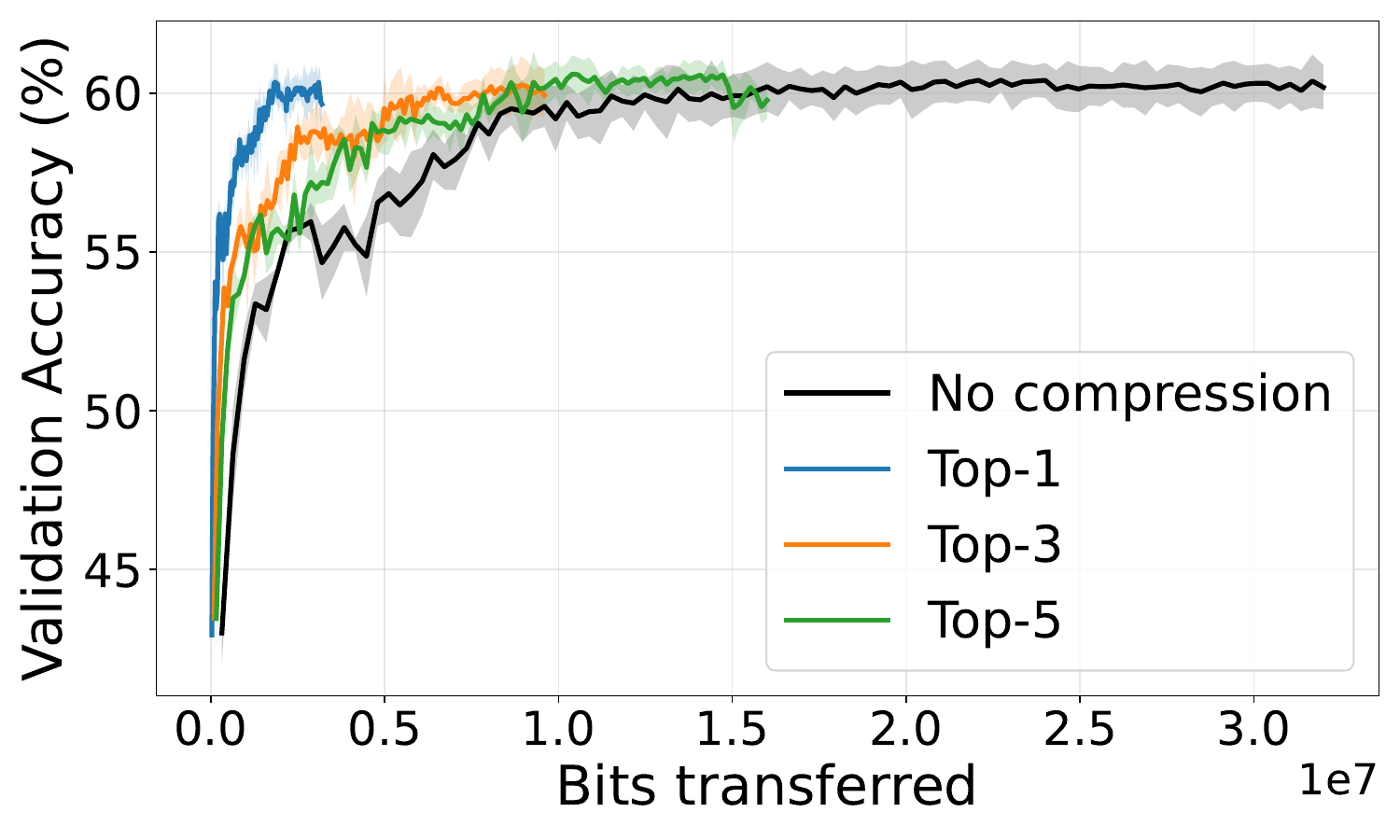}
        \\[-0.4em]
        {\footnotesize $(i)$ $p=1.0$}
    \end{minipage}
    \hfill
    \begin{minipage}{0.32\textwidth}
        \centering
        \includegraphics[width=\linewidth]{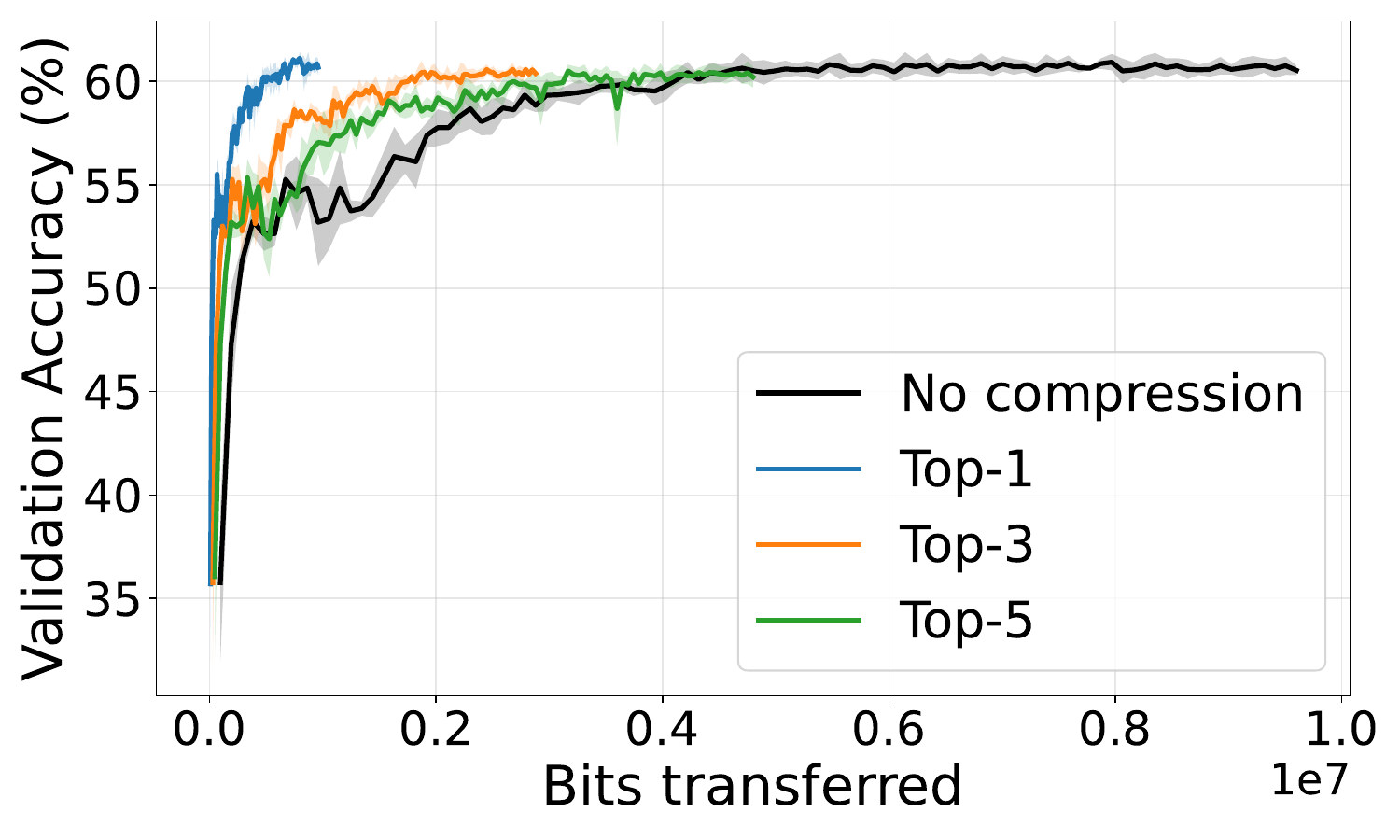}
        \\[-0.4em]
        {\footnotesize $(ii)$ $p=0.3$}
    \end{minipage}
    \hfill
    \begin{minipage}{0.32\textwidth}
        \centering
        \includegraphics[width=\linewidth]{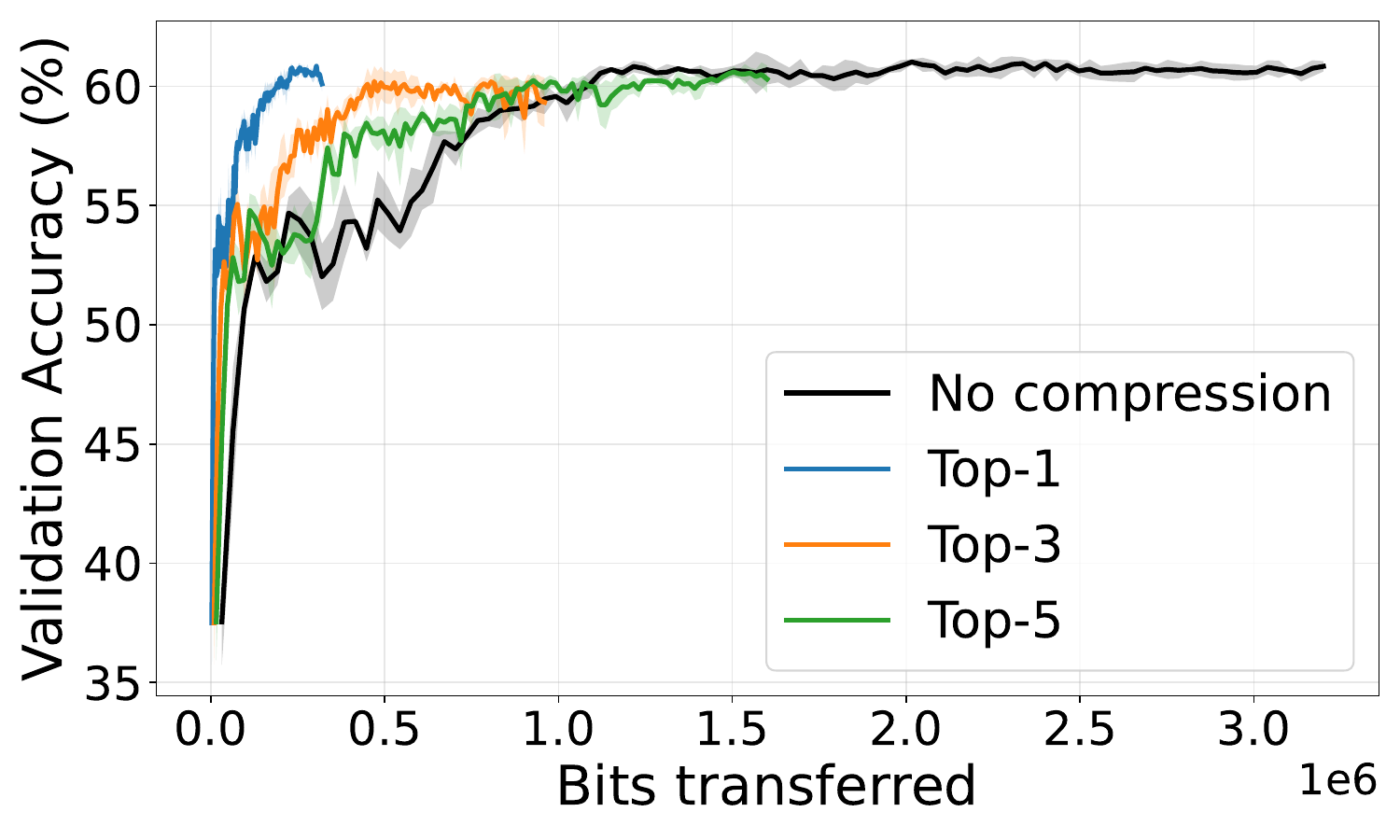}
        \\[-0.4em]
        {\footnotesize $(iii)$ $p=0.1$}
    \end{minipage}
    \hfill
    \caption{Compression-rate ablation for \texttt{CJPAGE} at $p=1,0.3,0.1$ (left to right): accuracy versus epochs (top) and uplink bits (bottom).}
    \label{fig:ablation_compression_epoch}
\end{figure}

\subsection{Ablation study on the local-step probability}
In this section, we study the effect of the ensembling probability $p$ on the performance of \texttt{CJPAGE}. We vary $p$ over the set $\{0.1, 0.3, 1.0\}$ for $C \in \{10, 5, 3, 1\}$. Figure~\ref{fig:ablation_prob_epoch} shows accuracy against training epochs (left) and transferred bits (right). Notably, across all compression levels, a slowdown in accuracy improvement is observed as the ensembling probability decreases, particularly in the range of epochs 5-25. At the same time, the use of local steps substantially reduces communication, leading to faster progress in terms of communicated bits.

\begin{figure}[htbp]
    \centering
    \begin{minipage}[t]{0.43\textwidth}
        \centering
        \includegraphics[width=\linewidth]{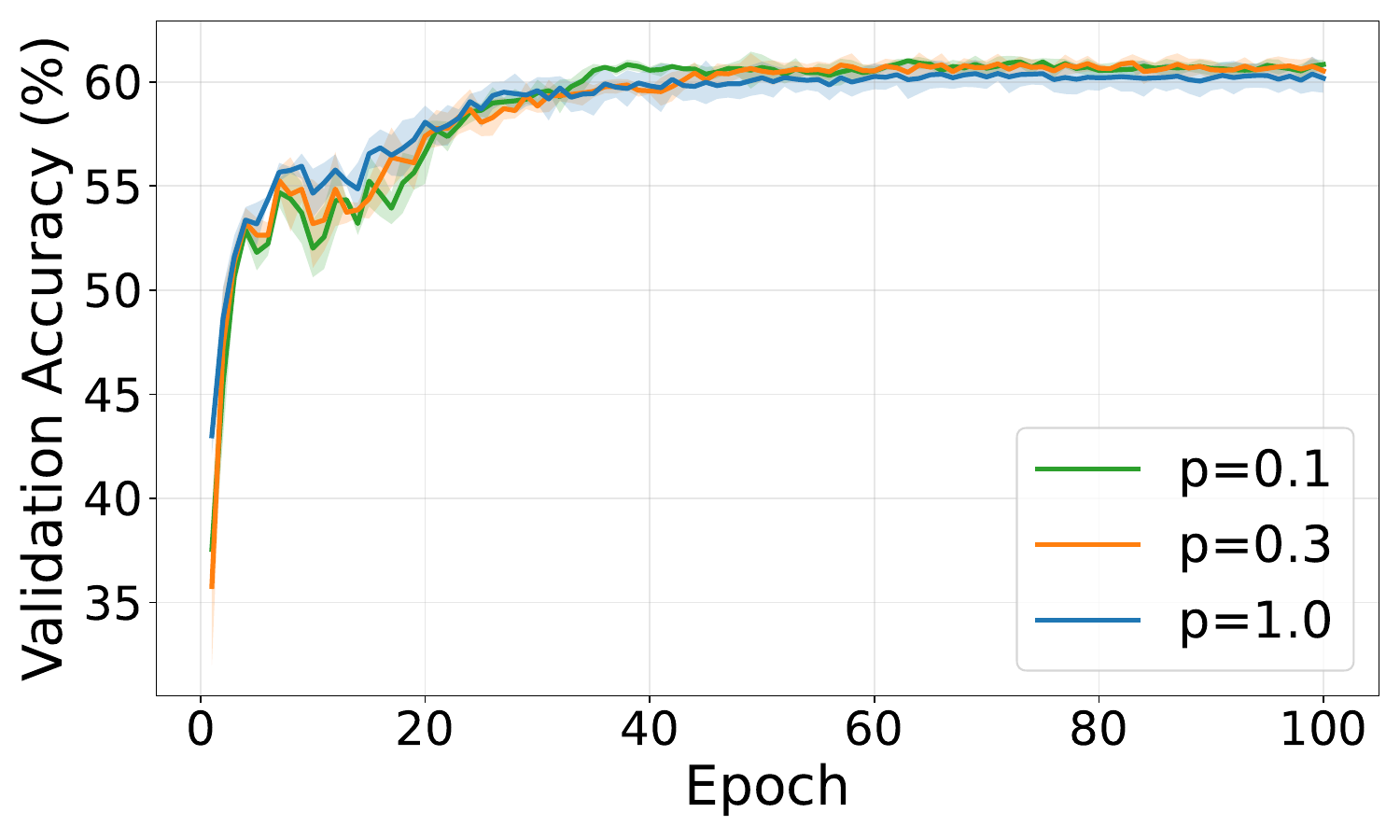}
        \\[-0.4em]
        {\footnotesize $(i)$ $C=10$}
    \end{minipage}
    \hfill
    \begin{minipage}[t]{0.43\textwidth}
        \centering
        \includegraphics[width=\linewidth]{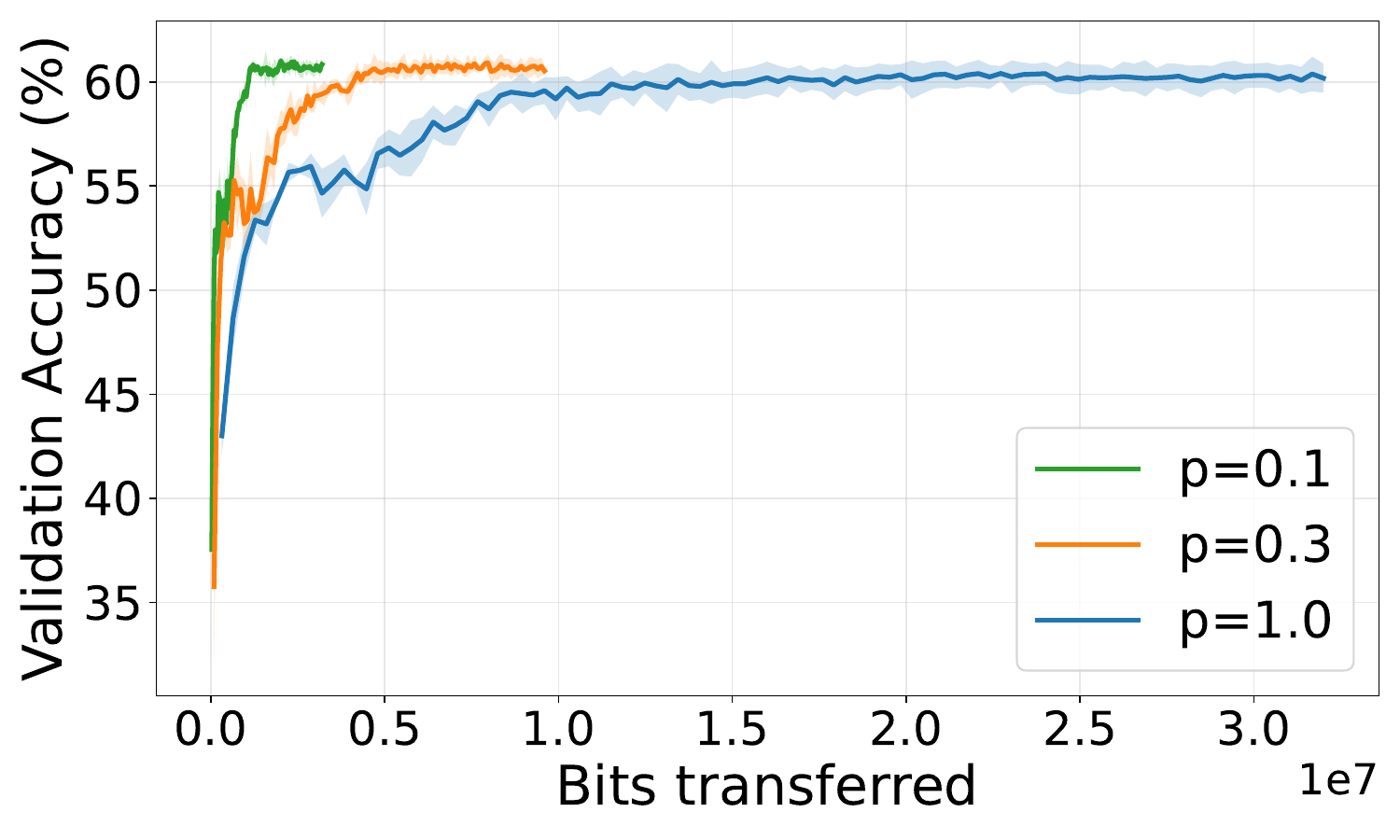}
        \\[-0.4em]
        {\footnotesize $(i)$ $C=10$}
    \end{minipage}
    \par\vspace{0.2em}\noindent
    \begin{minipage}[t]{0.43\textwidth}
        \centering
        \includegraphics[width=\linewidth]{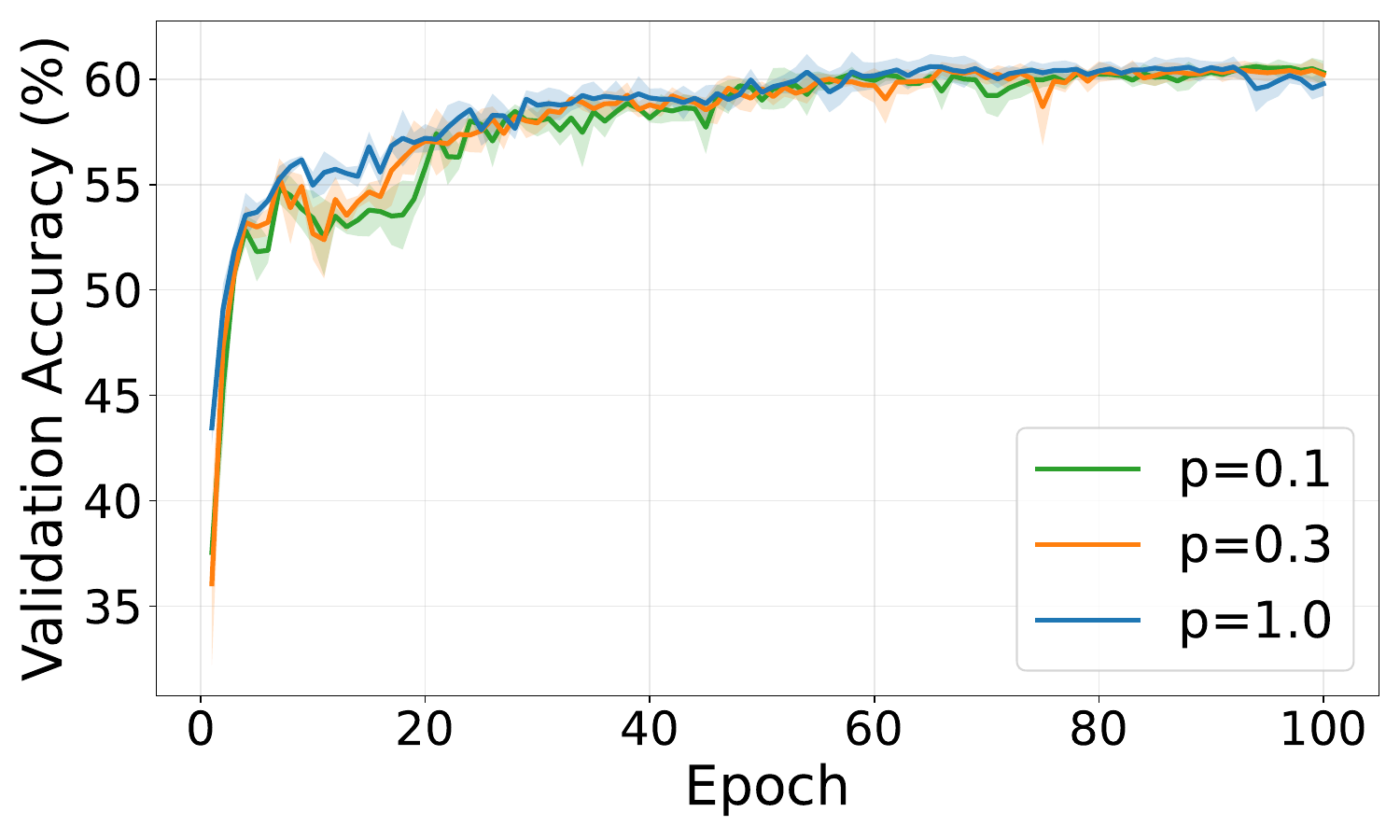}
        \\[-0.4em]
        {\footnotesize $(ii)$ $C=5$}
    \end{minipage}
    \hfill
    \begin{minipage}[t]{0.43\textwidth}
        \centering
        \includegraphics[width=\linewidth]{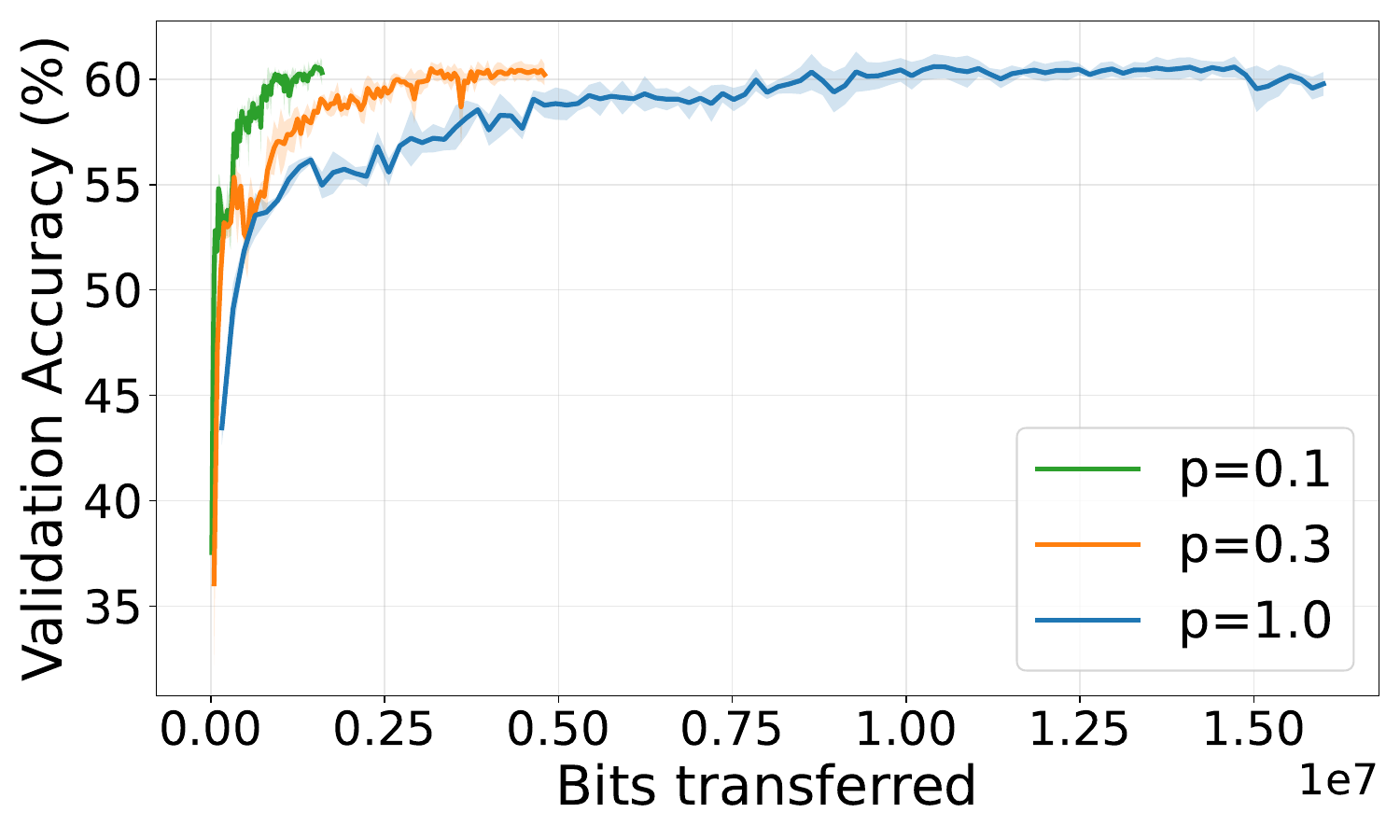}
        \\[-0.4em]
        {\footnotesize $(ii)$ $C=5$}
    \end{minipage}
    \par\vspace{0.35em}\noindent
    \begin{minipage}[t]{0.43\textwidth}
        \centering
        \includegraphics[width=\linewidth]{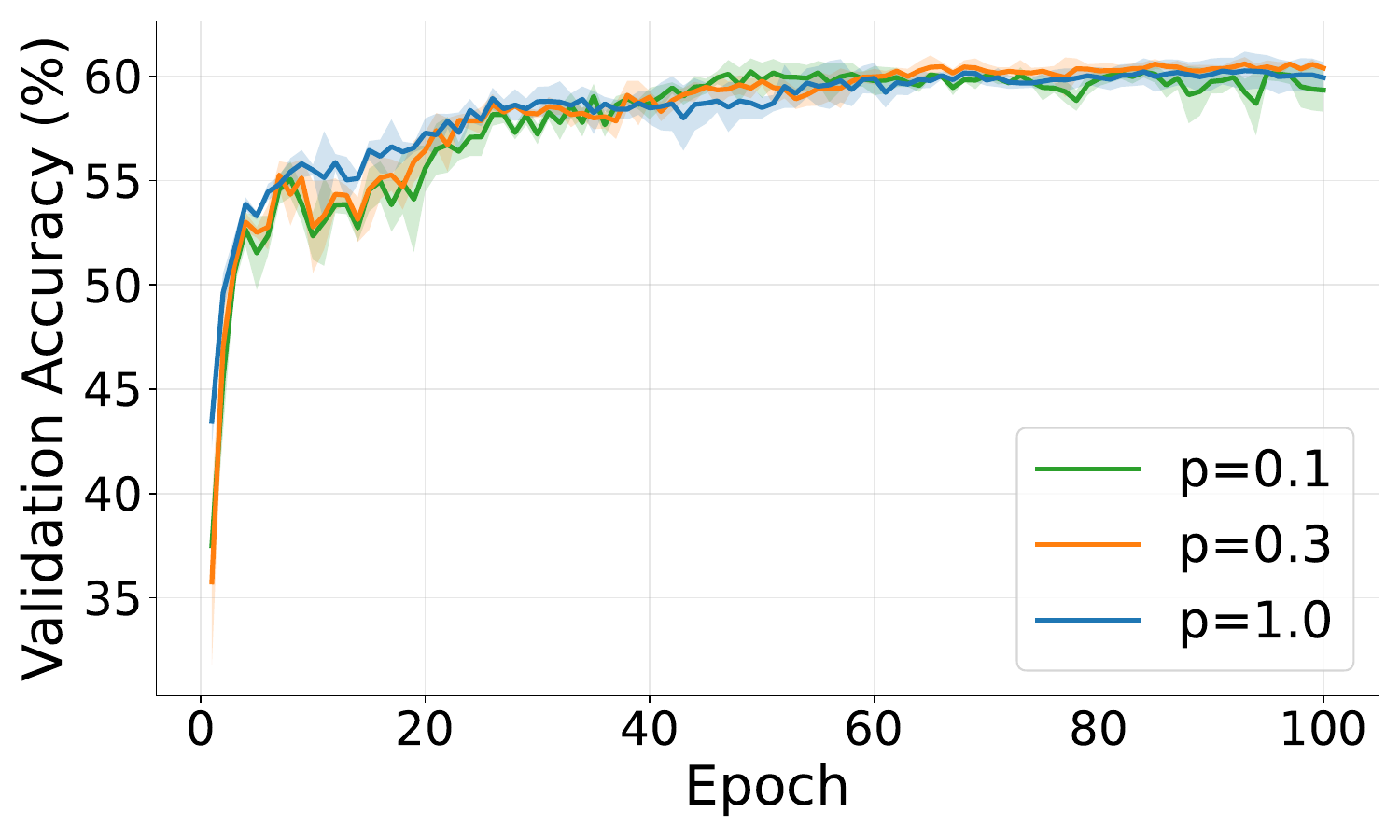}
        \\[-0.4em]
        {\footnotesize $(iii)$ $C=3$}
    \end{minipage}
    \hfill
    \begin{minipage}[t]{0.43\textwidth}
        \centering
        \includegraphics[width=\linewidth]{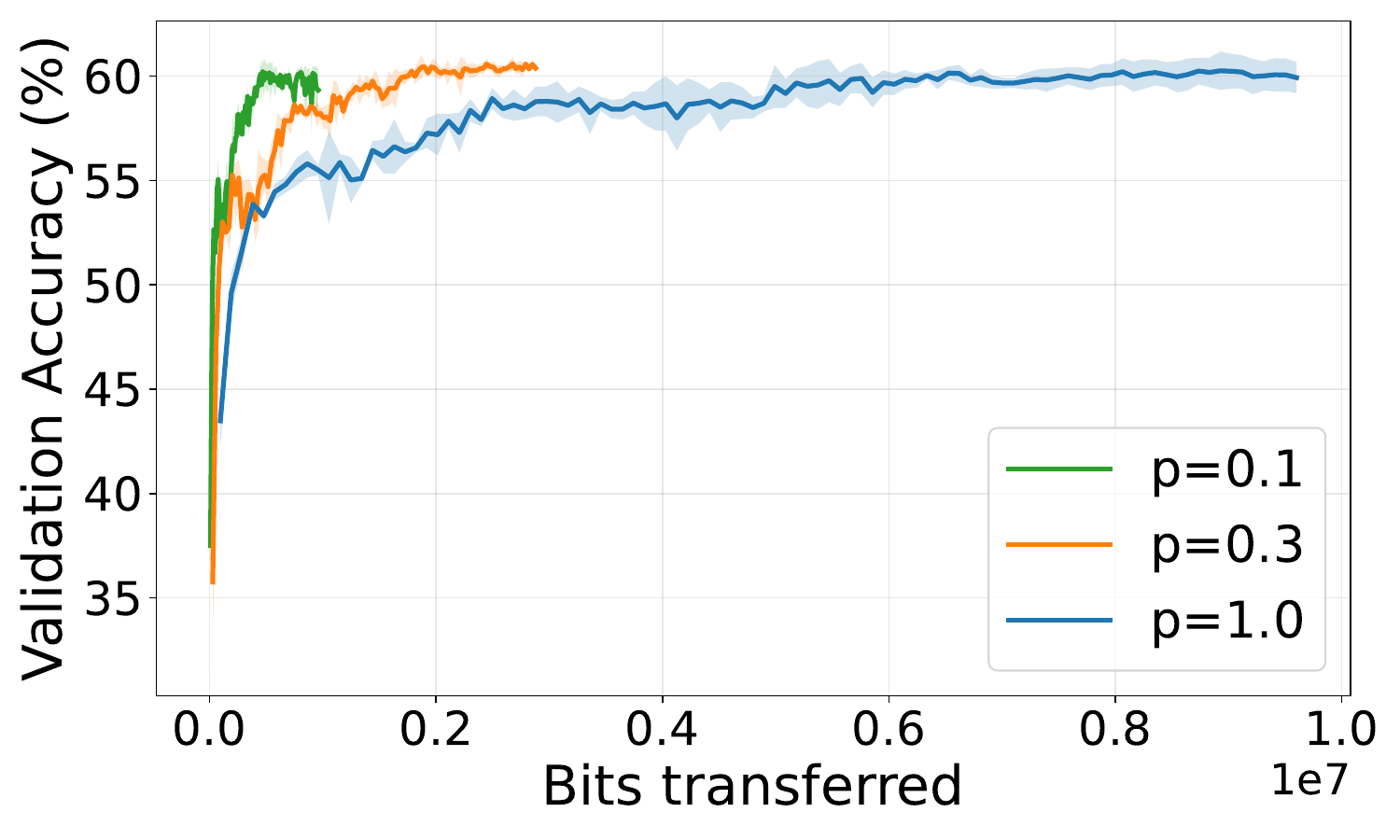}
        \\[-0.4em]
        {\footnotesize $(iii)$ $C=3$}
    \end{minipage}
    \par\vspace{0.2em}\noindent
    \begin{minipage}[t]{0.43\textwidth}
        \centering
        \includegraphics[width=\linewidth]{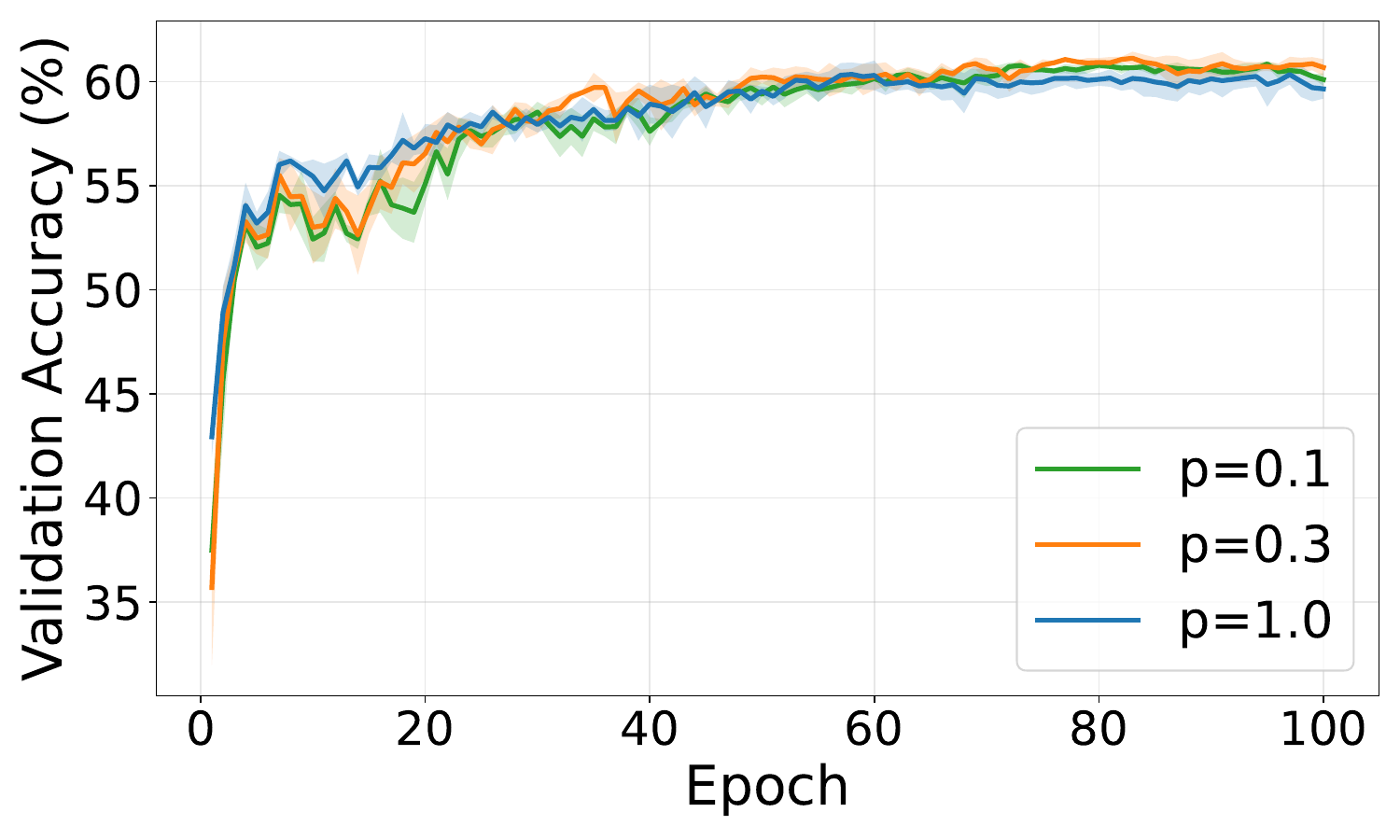}
        \\[-0.4em]
        {\footnotesize $(iv)$ $C=1$}
    \end{minipage}
    \hfill
    \begin{minipage}[t]{0.43\textwidth}
        \centering
        \includegraphics[width=\linewidth]{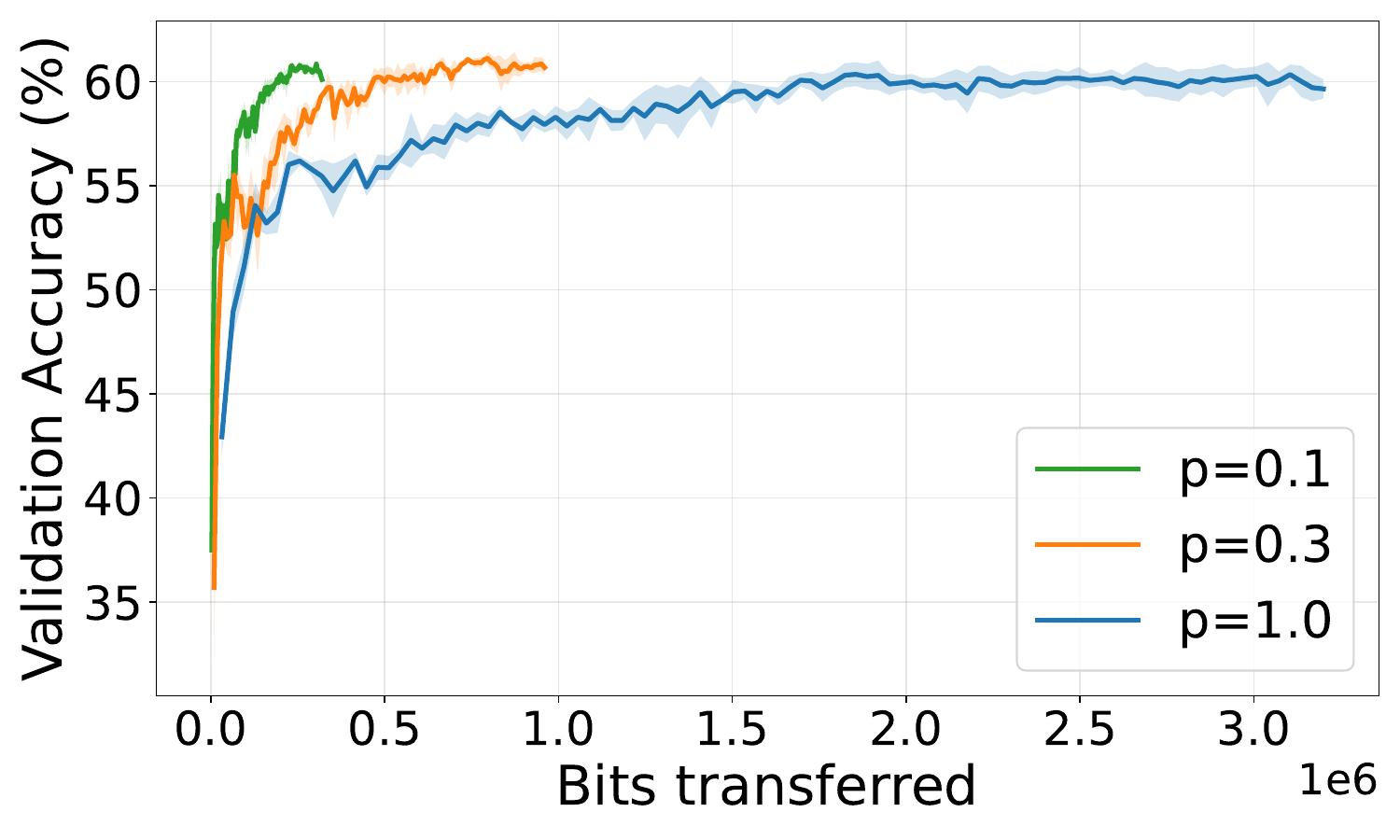}
        \\[-0.4em]
        {\footnotesize $(iv)$ $C=1$}
    \end{minipage}
    \caption{Ensembling-probability ($p$) ablation for \texttt{CJPAGE} at $C=10,5,3,1$ (top to bottom): accuracy versus epochs (left) and transferred bits (right).}
    \label{fig:ablation_prob_epoch}
\end{figure}
We further compare \texttt{CJPAGE}, \texttt{CJSAGA}, and \texttt{JEF21} at $p\in\{1,0.3,0.1\}$. All methods use Top-$C$ compression with $C=1$ and train for $100$ epochs with $\lambda=1$ and a learning rate decaying linearly from $10^{-3}$ to $10^{-5}$. We set $b=64$ for \texttt{CJSAGA} and \texttt{CJPAGE}, and $q=0.1$ for \texttt{CJPAGE}. Table~\ref{tab:ensemble_probability_results} reports validation accuracy, communication volume, and joint-oracle calls.
\begin{table}[H]
\centering

\caption{Ensembling-probability ablation: validation accuracy, communication, and joint-oracle calls.}
\label{tab:ensemble_probability_results}
\small
\begin{tabular}{@{}lcccc@{}}
\toprule
Method & $p$ & Accuracy (\%) & Communication (MB) & Oracle calls ($10^6$) \\
\midrule
\texttt{CJPAGE} & $1$ & $61.4\pm0.4$ & $44.9$ & $5$ \\
\texttt{CJPAGE} & $0.3$ & $61.4\pm0.4$ & $13.1$ & $1.5$ \\
\texttt{CJPAGE} & $0.1$ & $61.6\pm0.3$ & $4.6$ & $0.5$ \\
\addlinespace
\texttt{CJSAGA} & $1$ & $61.7\pm0.3$ & $44.9$ & $50$ \\
\texttt{CJSAGA} & $0.3$ & $61.8\pm0.3$ & $13.1$ & $15$ \\
\texttt{CJSAGA} & $0.1$ & $61.5\pm0.7$ & $4.6$ & $5$ \\
\addlinespace
\texttt{JEF21} & $1$ & $61.9\pm0.2$ & $2105.7$ & $48$ \\
\texttt{JEF21} & $0.3$ & $62.18\pm0.09$ & $636.1$ & $15$ \\
\texttt{JEF21} & $0.1$ & $61.9\pm0.2$ & $200$ & $5$ \\
\bottomrule
\end{tabular}
\end{table}
Within each method, mean accuracy varies by at most $0.32\%$ across the tested $p$, while reducing $p$ from $1$ to $0.1$ lowers communication and joint-oracle calls by approximately an order of magnitude. The methods thus retain accuracy under infrequent ensembling in this setting.

\subsection{Ablation study on the mini-batch size}
Using the same CIFAR-10 setup for \texttt{CJPAGE}, with $p=1$, $q=0.1$, and $C=5$, we vary the joint mini-batch size $b$. Table~\ref{tab:minibatch_ablation} reports the resulting validation accuracy.
\begin{table}[H]
\centering

\caption{Validation accuracy under different joint mini-batch sizes.}
\label{tab:minibatch_ablation}
\begin{tabular}{@{}cc@{}}
\toprule
$b$ & Accuracy (\%) \\
\midrule
$16$ & $59.7\pm0.5$ \\
$32$ & $60\pm1$ \\
$64$ & $60.0\pm0.4$ \\
\bottomrule
\end{tabular}
\end{table}
The mean accuracies vary by at most $0.37\%$ across the tested mini-batch sizes.

\subsection{Ablation study on the shared-dataset size and label distribution}
We assess sensitivity to the quality of the shared dataset using \texttt{CJPAGE} in the same ResNet-18/CIFAR-10 setting, with $p=q=0.1$, $b=64$, and $C=1$. We vary the shared-set size $N\in\{500,1000,3000\}$ and, for $N=3000$, its class imbalance through a Dirichlet distribution with $\alpha\in\{1,0.5\}$. Table~\ref{tab:shared_data_ablation} reports validation accuracy over three seeds.
\begin{table}[H]
\centering

\caption{Validation accuracy across shared-set sizes and label distributions.}
\label{tab:shared_data_ablation}
\begin{tabular}{@{}lc@{}}
\toprule
Shared set & Accuracy (\%) \\
\midrule
Balanced, $N=500$ & $60.8\pm0.7$ \\
Balanced, $N=1000$ & $61.0\pm0.7$ \\
Balanced, $N=3000$ & $60.4\pm0.4$ \\
Dirichlet $\alpha=1$, $N=3000$ & $60.8\pm0.8$ \\
Dirichlet $\alpha=0.5$, $N=3000$ & $60.5\pm0.4$ \\
\bottomrule
\end{tabular}
\end{table}
Mean accuracy remains between $60.4\%$ and $61.0\%$ across these settings, showing robustness to the tested shared-set sizes and class imbalance.

\
\subsection{Additional experimental setup}\label{sec:food101_setup}
We test the methods on Food-101~\citep{bossard2014food}, which has 101 classes, using ImageNet-1K-pretrained FasterViT-0~\citep{hatamizadeh2024fastervit} with a new classification head and LoRA. Each of 20 clients has 1,000 training and 500 validation images with client-specific label distributions drawn from a Dirichlet partition with $\alpha=0.5$. A disjoint, class-balanced set of $N=3{,}000$ images is shared across clients. We compare \texttt{JPAGE} and \texttt{CJPAGE} with \texttt{L2GD}, \texttt{FedAC}, and \texttt{FFGG} over three seeds.

\begin{figure}[t]
\centering
\begin{minipage}{0.55\textwidth}
    \centering
    \vspace{-0.8em}
    \includegraphics[width=\linewidth]{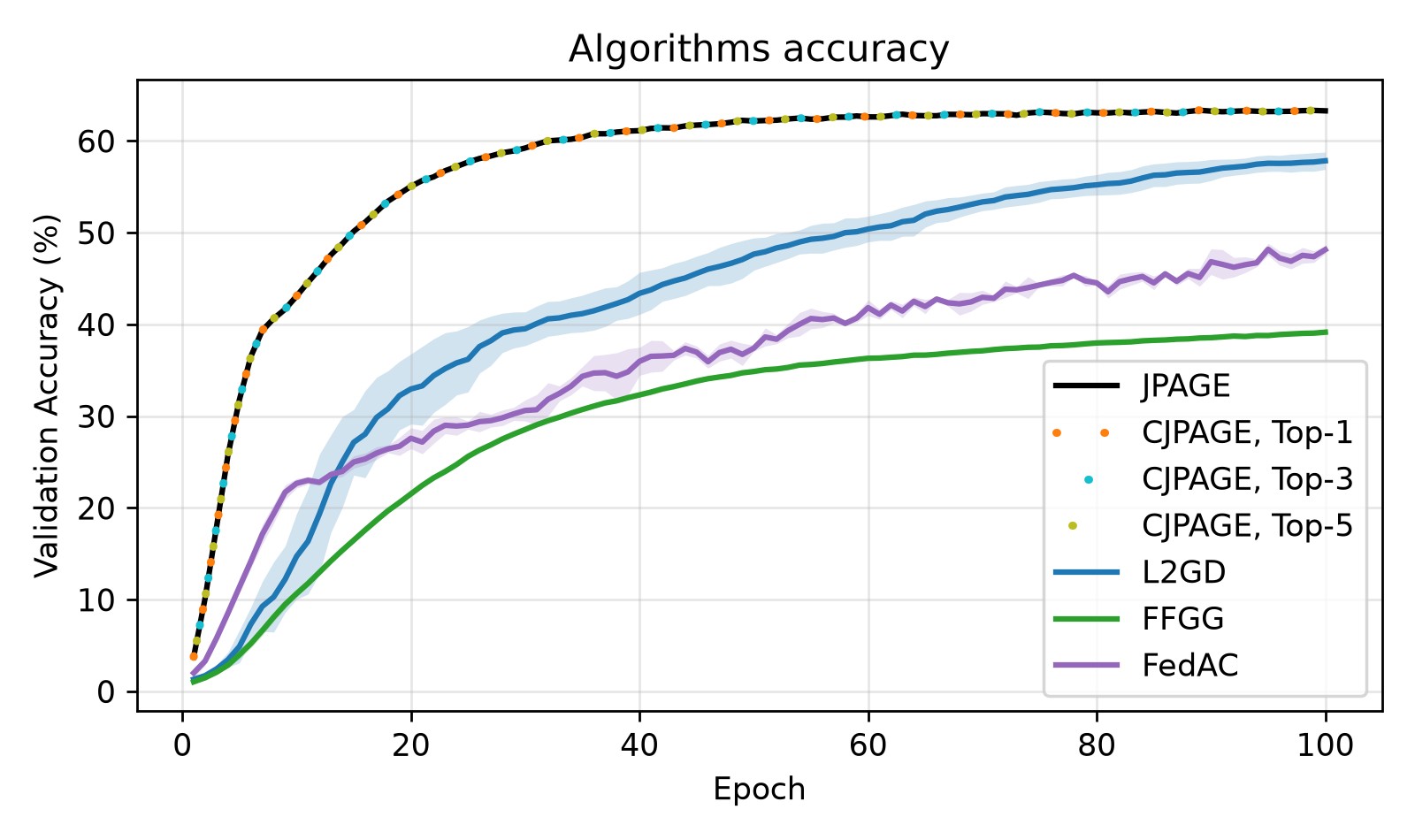}
    \caption{Mean client validation accuracy on Food-101 over three seeds.}
    \label{fig:food101_accuracy}
    \vspace{-0.8em}
\end{minipage}
\end{figure}
Figure~\ref{fig:food101_accuracy} shows \texttt{JPAGE} and \texttt{CJPAGE} converging to approximately $63.3\%$ accuracy, compared with $57.8\%$, $48.2\%$, and $39.2\%$ for \texttt{L2GD}, \texttt{FedAC}, and \texttt{FFGG}. Notably, all three \texttt{CJPAGE} variants track \texttt{JPAGE}, and even the most aggressive Top-1 ($C=1$) compression causes no visible convergence loss.

Table~\ref{tab:food101_targets} reports epochs and per-client uplink and downlink communication to reach three validation-accuracy targets. At $40\%$, \texttt{JPAGE} and \texttt{CJPAGE} require $8$ epochs, about $4.0$ and $6.7$ times fewer than \texttt{L2GD} and \texttt{FedAC}, respectively. With $C=1$, \texttt{CJPAGE} uses about $970$ and $53$ times less uplink than these baselines. Its downlink is about $14$ times smaller than \texttt{L2GD}'s but $1.4$ times larger than \texttt{FedAC}'s. \texttt{FedAC} does not reach $50\%$. At $55\%$, the \texttt{PAGE}-type methods need about $4$ times fewer epochs than \texttt{L2GD}, with uplink savings from $14$ times for \texttt{JPAGE} to $940$ times for \texttt{CJPAGE} at $C=1$. Only the logit-communication methods reach $60\%$, where $C=1$ reduces uplink about $65$ times relative to \texttt{JPAGE}. For parameter-sharing baselines, communication counts only LoRA adapters.
\WFclear

\begin{table}[H]
\centering
\begingroup\small
\setlength{\tabcolsep}{2.5pt}
\caption{Epochs and per-client communication (MB) to reach each mean validation-accuracy target (mean $\pm$ standard deviation over three seeds). A dash indicates that no seed reached the target within 100 epochs.}
\label{tab:food101_targets}
\resizebox{\linewidth}{!}{%
\begin{tabular}{@{}l*{9}{c}@{}}
\toprule
& \multicolumn{3}{c}{$40\%$} & \multicolumn{3}{c}{$55\%$} & \multicolumn{3}{c}{$60\%$} \\
\cmidrule(lr){2-4}\cmidrule(lr){5-7}\cmidrule(l){8-10}
Method & Epochs & Uplink & Downlink & Epochs & Uplink & Downlink & Epochs & Uplink & Downlink \\
\midrule
\texttt{CJPAGE}, $C=1$ & $8$ & $0.14\pm0.02$ & $10\pm2$ & $20.3\pm0.5$ & $0.35\pm0.01$ & $23.6\pm0.5$ & $33.0\pm0.8$ & $0.54\pm0.02$ & $37\pm1$ \\
\texttt{CJPAGE}, $C=3$ & $8$ & $0.42\pm0.07$ & $10\pm2$ & $20.3\pm0.5$ & $1.05\pm0.02$ & $23.6\pm0.5$ & $32.3\pm0.5$ & $1.58\pm0.08$ & $35\pm2$ \\
\texttt{CJPAGE}, $C=5$ & $8$ & $0.7\pm0.1$ & $10\pm2$ & $20.3\pm0.5$ & $1.75\pm0.04$ & $23.6\pm0.5$ & $32.3\pm0.5$ & $2.6\pm0.1$ & $35\pm2$ \\
\texttt{JPAGE} & $8$ & $10\pm2$ & $10\pm2$ & $20.3\pm0.5$ & $23.6\pm0.5$ & $23.6\pm0.5$ & $32.3\pm0.5$ & $35\pm2$ & $35\pm2$ \\
\texttt{L2GD} & $32\pm7$ & $136\pm4$ & $136\pm4$ & $79\pm7$ & $329\pm5$ & $329\pm5$ & -- & -- & -- \\
\texttt{FedAC} & $54\pm2$ & $7.4\pm0.3$ & $7.4\pm0.3$ & -- & -- & -- & -- & -- & -- \\
\texttt{FFGG} & -- & -- & -- & -- & -- & -- & -- & -- & -- \\
\bottomrule
\end{tabular}
}
\endgroup
\end{table}

We use the following configurations for our methods and baselines:
{
\begin{itemize}
    \item \texttt{JPAGE} and \texttt{CJPAGE}: We set $\lambda=p=1$, $q=0.1$, $b=64$, and the learning rate to $3\times10^{-4}$. \texttt{CJPAGE} uses Top-$C$ compression with $C\in\{1,3,5\}$.
    \item \texttt{L2GD}: We set $\lambda=1$, $p=0.75$, and the learning rate to $3\times10^{-4}$.
    \item \texttt{FedAC}: We set $\alpha=5$, $\beta=0$, one local epoch, and the learning rate to $3\times10^{-4}$.
    \item \texttt{FFGG}: We use $K=5$, $\tau=6$, a local head, and separate learning rates of $3\times10^{-4}$ for global parameters and $3\times10^{-3}$ for local parameters.
\end{itemize}
}

All methods use AdamW-style updates, batch size 128, weight decay $0.01$, dropout $0.1$, and 100 epochs without a learning-rate schedule. Images are resized to $224\times224$ and normalized using Food-101 statistics. Random cropping with padding 4 and horizontal flipping are applied only to local training data.

\clearpage
\section{Missing proofs}\label{sec:proofs}

As already outlined in the main part of the paper, we analyze the generalized Algorithm \ref{alg:jc_framework} in Appendix \ref{sec:gen_iter_analysisi}. The results for \texttt{JEF21} and \texttt{CJSAGA} are obtained in Appendix \ref{sec:CJS_appendix} by setting $q=1$ and $q=0$, respectively. This derivation further underpins the guarantees for \texttt{CJPAGE} in Appendix \ref{sec:CJP_apendix}, which differs only in the oracle used with probability $1-q$ at Line \ref{line:framework_oracle}.

\begin{algorithm}[h]
   \caption{Generalized algorithm}
   \label{alg:jc_framework}
\begin{algorithmic}[1] 
   \STATE {\bfseries With probability $\mathbf{p}$:}
   \STATE\hspace{0.5em} {\bfseries With probability $\mathbf{q}$:} \alglinelabel{line:pq}
   \STATE\hspace{1em}(1) $I_k = I$ 
   \STATE\hspace{0.5em} {\bfseries With probability $\mathbf{1-q}$:} \label{line_cjp:p(1-q)}
   \STATE\hspace{1em} (2) $I_k \subset I$, $|I_k| = b$
   \STATE\hspace{0.5em} {\bfseries For $m = 1,2,\dots,M$ nodes in parallel do:}
   \STATE\hspace{1em}\alglinelabel{line:delta_def} ${\Delta}_{i,m}^k = \Q_{(\cdot)}\l(\hat{f}_i(x_m^k) - h_{i,m}^{k-1}\r), ~i\in I_k$
   \STATE\hspace{1em}\alglinelabel{line:h_update} $h_{i,m}^k = h_{i,m}^{k-1} + {\Delta}_{i,m}^k, ~i\in I_k$
   \STATE\hspace{1em}\alglinelabel{line:h_no_update} $h_{i,m}^k = h_{i,m}^{k-1}, ~i\in I \setminus I_k$
   \STATE\hspace{1em} Send $\Delta^k_{i,m}$ to the server
   \STATE\hspace{0.5em} {\bfseries For $i\in I_k$ server do:} 
   \STATE\hspace{1em} $h_{i}^k = \frac{1}{M}\sum_{m=1}^Mh_{i,m}^k$
   \STATE\hspace{1em} Broadcast $h_{i}^k$ to nodes
   
   \STATE\hspace{0.5em} {\bfseries For $m = 1,2,\dots,M$ nodes in parallel do:}
   \STATE\hspace{0.5em} $\left[\begin{array}{l}
            (1)\hat{g}^k_m = \lambda\frac{1}{N}\sum_{i = 1}^{N}\nabla_{x_m}\L(h^k_i,x^{k})\\
            (2)\hat{g}^k_m = \frac{\lambda}{N}\sum_{i= 1}^{N}\nabla_{x_m}\L(h^{k-1}_i,x^{k}) 
            + \frac{\lambda}{b}
            \sum_{i\in I_k}\nabla_{x_m}\l(\L(h^k_i,x^{k})- \L(h^{k-1}_i,x^{k}_{m}) \r)
        \end{array}\right.$\label{line:framework_oracle}
   
   \STATE {\bfseries With probability $\mathbf{1-p}$:} \alglinelabel{line:(1-p)}
   \STATE\hspace{0.5em} {\bfseries For $m = 1,2,\dots,M; i\in I_k$ nodes in parallel do:}
   \STATE\hspace{1em} $\hat{g}^k_m = \hat g^{k-1}_m$
   \STATE\hspace{1em} $h_{i,m}^k = h_{i,m}^{k-1}$
   
    \STATE {\bfseries For $m = 1,2,\dots,M$ nodes in parallel do:}
   \STATE\hspace{0.5em} $g^k_m = \nabla_{x_m}\frac{1}{N_{m}}\sum_{i_m=1}^{N_{m}}\L_{i_m}\l(f_{i_m}(x^k_m)\r)$\alglinelabel{line:g_def}
   \STATE\hspace{0.5em} $x_m^{k+1} = x_m^{k} - \gamma(\hat g^k_m + g^k_m)$
\end{algorithmic}
\end{algorithm}

\subsection{General inequalities and additional notation}
Suppose $x, y, x_i \in\mathbb R^d$. Then, following inequality holds:
\begin{align}
    &\label{bi:Fen}\tag{Fen}\left\langle x, y\right\rangle \leq \frac{\beta}{2}\left\|x\right\|^2 + \frac{1}{2\beta}\left\|y\right\|^2,\\
    &\label{bi:CS}\tag{CS}\begin{array}{l} \l\|x+y\r\|^2 \leq \l(1+\alpha\r)\l\|x\r\|^2 + \l(1+\alpha^{-1}\r)\l\|y\r\|^2,\\
    \left\|\sum_{i=1}^{n} x_i\right\|^2 \quad \leqslant  \quad n \sum_{i=1}^{n} \|x_i\|^2.
    \end{array}
\end{align}

We recall $x = (x_1^\top,x_2^\top, \dots,x_M^\top)^\top$ - vector, which combines all local model states $x_m$. Hence, we can conclude $\|x\|^2 = \sum_{m=1}^M\|x_m\|^2$. Similarly $g = (g_1^\top,g_2^\top, \dots,g_M^\top)^\top$. Then, we define $\overline f_i(x) = \frac{1}{M} \sum_{m=1}^M \hat f^m_i(x_m)$ and $\L\l(\overline{f}(x^{k+1})\r) = \frac{1}{N}\sum_{i=1}^N \L\l(\overline{f}_i(x^{k+1})\r)$. 
Additionally, we will need the event indicators from Algorithm \ref{alg:jc_framework}, with probabilities 
$pq$, 
$p(1 - q)$ and 
$(1-p)$ from 
Lines \ref{line:pq}, \ref{line:p(1-q)} and \ref{line:(1-p)}. Indicators of these events on the iteration k we denote as $\mathbb{I}^k_{pq}$, $\mathbb{I}^k_{p(1-q)}$ and $\mathbb{I}^k_{(1-p)}$ respectively, $I_p = \mathbb{I}^k_{p(1-q)} + \mathbb{I}^k_{pq} = 1 - \mathbb{I}^k_{1-p}$. We denote a $\sigma$-algebra generated by $x^k$ and all previous variables (variables with iteration index less than $k$) as $\mathcal F^k$.

\begin{definition}\label{def:compression_factor}
    Let $\| z\|_{bits}$ represents the amount of bits required to encode the vector $z \in \mathbb{R}^d$, $c$ denotes the number of bits per floating
    point value, and $d$ is the dimensionality of the problem (i.e.,
    $cd=\|z\|_{bits}$). Then for compression operator $\Q$ we define the expected density of compressed vector 
    \begin{eqnarray*}
        q_\alpha = \frac{\E\|\Q(z)\|_{bits}}{cd}.
    \end{eqnarray*}
\end{definition}

We proceed by proving Lemma \ref{lem:L_1lip}, which is central to the compression analysis in the federated ensembling setup.

\begin{lemma}\label{lem:L_1lip}
    Let Assumptions \ref{ass:f_mean_L_lip} and \ref{ass:L_lip_con} hold. Then function $\nabla\L(a,y) = \frac{\partial \L}{\partial \overline f}\big|_{\overline f=a}\frac{\partial \overline f}{\partial x}\big|_{x=y}$ is $\frac{\tilde L_{\hat f} L_{\L}}{\sqrt{M}}$-Lipschitz with respect to the first variable, i.e.
    \begin{eqnarray*}
        \l\|\nabla\L\l(a, y\r) - 
    \nabla\L\l(b ,y\r)\r\| \leq \frac{\tilde L_{\hat f} L_{\L}}{\sqrt{M}}\| a - b\|  .
    \end{eqnarray*}
\end{lemma}
\begin{proof}
We use explicitly the definition of $\nabla\L\l(\cdot, \cdot \r)$ and Assumption \ref{ass:L_lip_con}. Additionally we utilize Assumption \ref{ass:f_mean_L_lip} to bound $\l\|\frac{\partial \overline f}{\partial x}\bigg|_{x=y}\r\|^2 \leq \sum_{m=1}^M \l\|\frac{1}{M}\frac{\partial \hat f_i}{\partial x_m}\bigg|_{x_m=y_m}\r\|^2
\leq \frac{\tilde L_{\hat f}^2}{M}$.
\begin{eqnarray}\label{eq:L_lip_begin}
    \l\|\nabla\L\l(a, y\r) - 
    \nabla\L\l(b ,y\r)\r\|^2 
    &=&
    \l\|\frac{\partial \L}{\partial \overline f}\bigg|_{\overline f = a}\frac{\partial \overline f}{\partial x}\bigg|_{x=y} 
    -
    \frac{\partial \L}{\partial \overline f}\bigg|_{\overline f = b}\frac{\partial \overline f}{\partial x}\bigg|_{x=y}
    \r\|^2 \notag\\
    &\leq& 
    \l\|\frac{\partial \overline f}{\partial x}\bigg|_{x=y}\r\|^2
    \l\|\frac{\partial \L}{\partial \overline f}\bigg|_{\overline f = a}
    -
    \frac{\partial \L}{\partial \overline f}\bigg|_{\overline f = b}
    \r\|^2 \notag\\
    &\overset{\substack{\ref{ass:f_mean_L_lip}\\ \ref{ass:L_lip_con}}}{\leq}& \frac{\tilde L_{\hat f}^2 L_{\L}^2}{M}\| a - b\|^2.  \notag
\end{eqnarray}
\end{proof}

\subsection{Analysis of a generalized iteration}\label{sec:gen_iter_analysisi}

To initiate the analysis, we rely on the classic descent Lemma \ref{lem:descent}.

\begin{lemma}[Lemma 2 \citep{li2021page}]\label{lem:descent}
    Let function $F$ is $L$-smooth and let $x^{k+1} = x^k - \gamma G^k$. Then for any $G^t \in \mathbb{R}^d$ and $\gamma > 0$, we have
\begin{eqnarray*}
F(x^{k+1}) \leq F(x^k) - \frac{\gamma}{2} \|\nabla F(x^k)\|^2 - \left( \frac{1}{2\gamma} - \frac{L}{2} \right) \| x^k - x^{k+1} \|^2 + \frac{\gamma}{2} \| G^k - \nabla F(x^k) \|^2.
\end{eqnarray*}
\end{lemma}

As shown in Lemma \ref{lem:descent}, the key quantity in the analysis is the oracle distortion bound $\| G^k - \nabla F(x^k) \|^2$. In Theorem \ref{th:ODB} below, we establish a recursive relation for it.

\begin{theorem}[Oracle distortion bound]\label{th:ODB}
    Let Assumptions \ref{ass:lip_con}--\ref{ass:joint_lip_con} be satisfied. Then for Algorithm \ref{alg:jc_framework} the following oracle distortion bound holds:
    \begin{eqnarray}\label{eq:ODB}
    &&\E\l[   \l\|\hat g^{k+1} - \nabla_{x}\L\l(\overline{f}(x^{k+1}) \r) \r\|^2 \Big|\mathcal F^{k+1} \r] \notag \\
    &&\leq 
    \l( 1+\frac{p}{2} \r) (1-p)\l\| \hat g^k -\nabla\L\l(\overline f (x^{k})\r)\r\|^2 \notag \\
    &&~~~~~~+~ \l( \l( 1+\frac{2}{p} \r) (1-p) \lambda^2 L^2_{joint} + \frac{4{p(1-q)}\lambda^2 L_{\L}^2 \tilde L_{\hat f}^4}{M^2b}
      (1+c_1^{-1})\r)\l\|x^{k+1}-x^k\r\|^2 \notag\\
    &&~~~~~~+~
     \frac{4{p(1-q)}\lambda^2 \tilde L_{\hat f}^2 L_{\L}^2}{M^2bN} (1+c_1) \sum_{m=1}^M \sum_{i=1}^N
     \l\| 
      \hat{f}_i(x_m^{k}) - h_{i,m}^{k}\r\|^2\notag \\
    &&~~~~~~+~
    \frac{\lambda^2 \tilde L_{\hat f}^2 L_{\L}^2}{M^2N} p (1-q) \sum_{i=1}^{N} \sum_{m=1}^M
     \E \bigg[\l\| \tilde h^{k+1}_{i,m} - 
    \hat{f}_i(x_m^{k+1}) \r\|^2 \Big| \mathcal F^{k+1}\bigg]\notag\\
    &&~~~~~~+~\frac{\lambda^2 \tilde L_{\hat f}^2 L_{\L}^2}{M^2N}\sum_{i=1}^{N} \sum_{m=1}^M
     \E \bigg[\mathbb{I}^{k+1}_{pq}\l\| h^{k+1}_{i,m} - 
    \hat{f}_i(x_m^{k+1}) \r\|^2 \Big| \mathcal F^{k+1}\bigg] .
\end{eqnarray}
\end{theorem}
\begin{proof}
We start evaluation of the oracle distortion term by the substitution of the explicit target function formulation and Line \ref{line:g_def} of the Algorithm \ref{alg:jc_framework}.
\begin{eqnarray}\label{eq:ODB_preparation}
    &&\sum_{m=1}^{M}\l\|\l(\hat g^{k+1}_m + g^{k+1}_m \r) - \nabla_{x_m} F(x^{k+1}) \r\|^2 = \sum_{m=1}^{M}\l\|\hat g^{k+1}_m - \nabla_{x_m}\L\l(\overline{f}(x^{k+1}) \r) \r\|^2 \notag \\
    &&=
    \l\|\hat g^{k+1} - \nabla_{x}\L\l(\overline{f}(x^{k+1}) \r) \r\|^2.
\end{eqnarray}
Then we consider the conditional expectation on $\mathcal F^{k+1}$.
\begin{eqnarray} \label{eq:trible_decomposition}
    &&\hspace{-2em}\E\l[   \l\|\hat g^{k+1} - \nabla\L\l(\overline{f}(x^{k+1}) \r) \r\|^2  \Big|\mathcal{F}^{k+1} \r] \notag \\
    &&\hspace{-2em}= \E \l[\mathbb{I}^{k+1}_{1-p}\l\| \hat g^k -\nabla\L\l(\overline f (x^{k+1})\r)\r\|^2 \big| \mathcal{F}^{k+1}\r]  \notag \\
    &&\hspace{-2em}~~~~~~+~  \E \Bigg[\mathbb{I}^{k+1}_{pq} \l\| \frac{\lambda}{N}\sum_{i=1}^N \nabla\L\l(\frac{1}{M}\sum_{m=1}^M h^{k+1}_{i,m},x^{k+1}\r) - 
    \frac{\lambda}{N}\sum_{i=1}^N \nabla\L\l(\frac{1}{M}\sum_{m=1}^M\hat{f}_i(x_m^{k+1})\r) \r\|^2 \bigg| \mathcal{F}^{k+1} \Bigg] \notag\\
    &&\hspace{-2em}~~~~~~+~ 
     \E \Bigg[\mathbb{I}^{k+1}_{p(1-q)} \Bigg\| \frac{\lambda}{N}\sum_{i= 1}^{N}\nabla\L(h^{k}_i,x^{k+1}) + \frac{\lambda}{b}\sum_{i\in I_{k+1}} \nabla\L\l(\frac{1}{M}\sum_{m=1}^M h^{k+1}_{i,m},x^{k+1}\r) 
    \notag\\
    &&\hspace{-2em}~~~~~~-~\frac{\lambda}{b}\sum_{i\in I_{k+1}} \nabla\L\l(\frac{1}{M}\sum_{m=1}^M h^{k}_{i,m},x^{k+1}\r) - 
    \frac{\lambda}{N}\sum_{i=1}^N \nabla\L\l(\frac{1}{M}\sum_{m=1}^M\hat{f}_i(x_m^{k+1})\r)
     \Bigg\|^2 \bigg| \mathcal{F}^{k+1} \Bigg].
\end{eqnarray}

Let us examine \eqref{eq:trible_decomposition} terms separately. Firstly, we note that $g^k$ and $x^{k+1}$ are $\mathcal F^{k+1}$ measurable and $\mathbb{I}^{k+1}_{1-p}$ is independent to it.
\begin{eqnarray} \label{eq:reible_decomposition_first_bound}
    &&\E \l[ \mathbb{I}^{k+1}_{1-p}\l\| \hat g^k -\nabla\L\l(\overline f (x^{k+1})\r)\r\|^2  | \mathcal{F}^{k+1} \r]\notag \\
    &&= (1-p)\l\| \hat g^k -\nabla\L\l(\overline f (x^{k+1})\r)\r\|^2 \notag \\
    &&\overset{\eqref{bi:CS}}{\leq}
    \l( 1+c_0 \r) (1-p)\l\| \hat g^k -\nabla\L\l(\overline f (x^{k})\r)\r\|^2 \notag\\
    &&+~ \l( 1+c_0^{-1} \r) (1-p)\l\| \nabla\frac{\lambda}{N}\sum_{i=1}^N \L\l(\frac{1}{M}\sum_{m=1}^M\hat{f}_i(x_m^{k+1})\r) -\nabla\frac{\lambda}{N}\sum_{i=1}^N \L\l(\frac{1}{M}\sum_{m=1}^M\hat{f}_i(x_m^{k})\r)\r\|^2 \notag \\
    &&\overset{\ref{ass:joint_lip_con}}{\leq}
    \l( 1+c_0 \r) (1-p)\l\| \hat g^k -\nabla\L\l(\overline f (x^{k})\r)\r\|^2 
    +
    \l( 1+c_0^{-1} \r) (1-p) \lambda^2 L_{joint}^2 \l\| x^{k+1} - x^{k}\r\|^2.
\end{eqnarray}

At the next step we work with the second term of \eqref{eq:trible_decomposition}. 

\begin{eqnarray}\label{eq:trible_decomposition_second_bound}
    &&\mathbb{I}^{k+1}_{pq} \l\| \frac{\lambda}{N}\sum_{i=1}^N \nabla\L\l(\frac{1}{M}\sum_{m=1}^M h^{k+1}_{i,m},x^{k+1}\r) - 
    \nabla\frac{\lambda}{N}\sum_{i=1}^N \L\l(\frac{1}{M}\sum_{m=1}^M\hat{f}_i(x_m^{k+1})\r) \r\|^2 \notag\\
    &&\overset{\eqref{bi:CS}}{\leq} \frac{\mathbb{I}^{k+1}_{pq}\lambda^2}{N}\sum_{i=1}^{N} 
     \l\| \nabla \L\l(\frac{1}{M}\sum_{m=1}^M h^{k+1}_{i,m},x^{k+1}\r) - 
    \nabla \L\l(\frac{1}{M}\sum_{m=1}^M\hat{f}_i(x_m^{k+1})\r) \r\|^2 \notag \\
    &&\overset{\eqref{lem:L_1lip}}{\leq} \frac{\mathbb{I}^{k+1}_{pq}\lambda^2 \tilde L_{\hat f}^2 L_{\L}^2}{NM}\sum_{i=1}^{N}
     \l\| \frac{1}{M}\sum_{m=1}^M h^{k+1}_{i,m} - 
    \frac{1}{M}\sum_{m=1}^M\hat{f}_i(x_m^{k+1}) \r\|^2
  \notag \\
    &&\overset{\eqref{bi:CS}}{\leq} \frac{\mathbb{I}^{k+1}_{pq}\lambda^2 \tilde L_{\hat f}^2 L_{\L}^2}{M^2N}\sum_{i=1}^{N} \sum_{m=1}^M
     \l\| h^{k+1}_{i,m} - 
    \hat{f}_i(x_m^{k+1}) \r\|^2.
\end{eqnarray}

Now we continue with the last term of \eqref{eq:trible_decomposition}. 
We introduce the virtual sequence $\tilde{h}^k_{i,m} = {h}^{k-1}_{i,m} + \Q_2\l( \hat f_i(x^k_m) - h^{k-1}_{i,m}\r)$.
Then, we add and subtract $\frac{\lambda}{N}\sum_{i = 1}^N \nabla\L\l(\frac{1}{M}\sum_{m=1}^M \tilde h^{k+1}_{i,m},x^{k+1}\r)$ inside the last term of \eqref{eq:trible_decomposition}. 
\begin{eqnarray}\label{eq:page_begining}
    &&\mathbb{I}^{k+1}_{p(1-q)}\Bigg\| 
    \frac{\lambda}{N}\sum_{i = 1}^N \nabla\L\l(\frac{1}{M}\sum_{m=1}^M h^{k}_{i,m},x^{k+1}\r)
    - \frac{\lambda}{N}\sum_{i = 1}^N \nabla\L\l(\frac{1}{M}\sum_{m=1}^M \tilde h^{k+1}_{i,m},x^{k+1}\r)\notag\\
    &&~~~~~~-~ \Bigg[  
    \frac{\lambda}{b}\sum_{i\in I_{k+1}} \nabla\L\l(\frac{1}{M}\sum_{m=1}^M h^{k}_{i,m},x^{k+1}\r)
    - \frac{\lambda}{b}\sum_{i\in I_{k+1}} \nabla\L\l(\frac{1}{M}\sum_{m=1}^M h^{k+1}_{i,m},x^{k+1}\r)
    \Bigg] \notag \\
    &&~~~~~~+~ 
    \frac{\lambda}{N}\sum_{i = 1}^N \nabla\L\l(\frac{1}{M}\sum_{m=1}^M\tilde h^{k+1}_{i,m},x^{k+1}\r)
    - \frac{\lambda}{N}\sum_{i=1}^N \nabla\L\l(\frac{1}{M}\sum_{m=1}^M\hat{f}_i(x_m^{k+1})\r)
     \Bigg\|^2 \notag \\
     &&=~ \mathbb{I}^{k+1}_{p(1-q)}\Bigg\| 
    \frac{\lambda}{N}\sum_{i = 1}^N \nabla\L\l(\frac{1}{M}\sum_{m=1}^M h^{k}_{i,m},x^{k+1}\r)
    - \frac{\lambda}{N}\sum_{i = 1}^N \nabla\L\l(\frac{1}{M}\sum_{m=1}^M \tilde h^{k+1}_{i,m},x^{k+1}\r) \notag\\
    &&~~~~~~-~ \Bigg[  
    \frac{\lambda}{b}\sum_{i\in I_{k+1}} \nabla\L\l(\frac{1}{M}\sum_{m=1}^M h^{k}_{i,m},x^{k+1}\r)
    - \frac{\lambda}{b}\sum_{i\in I_{k+1}} \nabla\L\l(\frac{1}{M}\sum_{m=1}^M h^{k+1}_{i,m},x^{k+1}\r)
    \Bigg] \Bigg\|^2\notag \\
    &&~~~~~~+~ \mathbb{I}^{k+1}_{p(1-q)}
    \Bigg\|\frac{\lambda}{N}\sum_{i = 1}^N \nabla\L\l(\frac{1}{M}\sum_{m=1}^M \tilde h^{k+1}_{i,m},x^{k+1}\r)
    - \frac{\lambda}{N}\sum_{i=1}^N \nabla\L\l(\frac{1}{M}\sum_{m=1}^M\hat{f}_i(x_m^{k+1})\r)
     \Bigg\|^2 \notag \\
     &&~~~~~~+~ \mathbb{I}^{k+1}_{p(1-q)} \Bigg\langle 
    \frac{\lambda}{N}\sum_{i = 1}^N \nabla\L\l(\frac{1}{M}\sum_{m=1}^M h^{k}_{i,m},x^{k+1}\r)
    - \frac{\lambda}{N}\sum_{i = 1}^N \nabla\L\l(\frac{1}{M}\sum_{m=1}^M \tilde h^{k+1}_{i,m},x^{k+1}\r)\notag\\
    &&~~~~~~-~ \Bigg[  
    \frac{\lambda}{b}\sum_{i\in I_{k+1}} \nabla\L\l(\frac{1}{M}\sum_{m=1}^M h^{k}_{i,m},x^{k+1}\r)
    - \frac{\lambda}{b}\sum_{i\in I_{k+1}} \nabla\L\l(\frac{1}{M}\sum_{m=1}^M h^{k+1}_{i,m},x^{k+1}\r)
    \Bigg], \notag \\
    &&~~~~~~~~~~ 
    \frac{\lambda}{N}\sum_{i = 1}^N \nabla\L\l(\frac{1}{M}\sum_{m=1}^M \tilde h^{k+1}_{i,m},x^{k+1}\r)
    - \frac{\lambda}{N}\sum_{i=1}^N \nabla\L\l(\frac{1}{M}\sum_{m=1}^M\hat{f}_i(x_m^{k+1})\r)
     \Bigg\rangle .
\end{eqnarray}

Then we take expectation over batch $I_{k+1}$. We use that $\tilde h^{k+1}_{i,m}$ is independent of $I_{k+1}$ as well as $\hat{f}_i(x_m^{k+1})$. It allows us to move the expectation insede the dot product and eliminate it in the \eqref{eq:page_begining} RHS. Hence, after conditioning on $\mathcal{F}^{k+1}$ we derive

\begin{eqnarray}\label{eq:page_style_term}
    &&\E \Bigg[\mathbb{I}^{k+1}_{p(1-q)} \Bigg\| \frac{\lambda}{N}\sum_{i = 1}^N \nabla\L\l(\frac{1}{M}\sum_{m=1}^M h^{k}_{i,m},x^{k+1}\r) + \Bigg[ \frac{\lambda}{b}\sum_{i\in I_{k+1}} \nabla\L\l(\frac{1}{M}\sum_{m=1}^M h^{k+1}_{i,m},x^{k+1}\r) \notag\\
    &&~~~~~~-~\frac{\lambda}{b}\sum_{i\in I_{k+1}} \nabla\L\l(\frac{1}{M}\sum_{m=1}^M h^{k}_{i,m},x^{k+1}\r)\Bigg]
    - 
    \frac{\lambda}{N}\sum_{i=1}^N \nabla\L\l(\frac{1}{M}\sum_{m=1}^M\hat{f}_i(x_m^{k+1})\r)
     \Bigg\|^2 \bigg| \mathcal F^{k+1} \Bigg] \notag \\
     &&=  \E \Bigg[ \mathbb{I}^{k+1}_{p(1-q)} \Bigg\| 
    \frac{\lambda}{N}\sum_{i = 1}^N \nabla\L\l(\frac{1}{M}\sum_{m=1}^M h^{k}_{i,m},x^{k+1}\r)
    - \frac{\lambda}{N}\sum_{i = 1}^N \nabla\L\l(\frac{1}{M}\sum_{m=1}^M \tilde h^{k+1}_{i,m},x^{k+1}\r) \notag\\
    &&~~~~~~-~ \Bigg[  
    \frac{\lambda}{b}\sum_{i\in I_{k+1}} \nabla\L\l(\frac{1}{M}\sum_{m=1}^M h^{k}_{i,m},x^{k+1}\r)
    - \frac{\lambda}{b}\sum_{i\in I_{k+1}} \nabla\L\l(\frac{1}{M}\sum_{m=1}^M h^{k+1}_{i,m},x^{k+1}\r)
    \Bigg] \Bigg\|^2\notag \\
    &&~~~~~~~~~~~~~~~~~~+~ \mathbb{I}^{k+1}_{p(1-q)}
    \Bigg\|\frac{\lambda}{N}\sum_{i = 1}^N \nabla\L\l(\frac{1}{M}\sum_{m=1}^M \tilde h^{k+1}_{i,m},x^{k+1}\r) \notag \\
    &&~~~~~~~~~~~~~~~~~~~~~~~~~~~~~~~~~~-~ \frac{\lambda}{N}\sum_{i=1}^N \nabla\L\l(\frac{1}{M}\sum_{m=1}^M\hat{f}_i(x_m^{k+1})\r)
     \Bigg\|^2 \bigg| \mathcal F^{k+1} \Bigg].
\end{eqnarray}

We continue by considering the first term of \eqref{eq:page_style_term} RHS.

\begin{eqnarray}\label{eq:page_var_1}
    && \E \Bigg[
    \mathbb{I}^{k+1}_{p(1-q)} \Bigg\|
    \Bigg(
    \frac{\lambda}{b}\sum_{i\in I_{k+1}} \nabla\L\l(\frac{1}{M}\sum_{m=1}^M h^{k}_{i,m},x^{k+1}\r)
    - \frac{\lambda}{b}\sum_{i\in I_{k+1}} \nabla\L\l(\frac{1}{M}\sum_{m=1}^M \tilde h^{k+1}_{i,m},x^{k+1}\r)
    \Bigg) \notag\\
    &&~~~~~~-~
    \Bigg(
    \frac{\lambda}{N}\sum_{i = 1}^N \nabla\L\l(\frac{1}{M}\sum_{m=1}^M h^{k}_{i,m},x^{k+1}\r)
    - \frac{\lambda}{N}\sum_{i = 1}^N \nabla\L\l(\frac{1}{M}\sum_{m=1}^M h^{k+1}_{i,m},x^{k+1}\r)  
    \Bigg)
    \Bigg\|^2 \bigg| \mathcal F^{k+1}
    \Bigg]\notag \\
    &&\leq
    \E \Bigg[  \frac{\mathbb{I}^{k+1}_{p(1-q)}}{b^2} \sum_{j=1}^{b}
    \Bigg\|\Bigg(
     \lambda  \nabla\L\l(\frac{1}{M}\sum_{m=1}^M h^{k}_{j,m},x^{k+1}\r)
    -  \lambda \nabla \L\l(\frac{1}{M}\sum_{m=1}^M \tilde h^{k+1}_{j,m},x^{k+1}\r)
    \Bigg) \notag\\
    &&~~~~~~-~
    \Bigg(
    \frac{\lambda}{N}\sum_{i = 1}^N \nabla\L\l(\frac{1}{M}\sum_{m=1}^M h^{k}_{i,m},x^{k+1}\r)
    - \frac{\lambda}{N}\sum_{i = 1}^N \nabla\L\l(\frac{1}{M}\sum_{m=1}^M h^{k+1}_{i,m},x^{k+1}\r)  
    \Bigg)
    \Bigg\|^2 \bigg| \mathcal F^{k+1}
    \Bigg]\notag \\
    &&\leq
    \frac{1}{b} 
    \E \Bigg[ \mathbb{I}^{k+1}_{p(1-q)} \Bigg\|
     \lambda  \nabla\L\l(\frac{1}{M}\sum_{m=1}^M h^{k}_{j,m},x^{k+1}\r)
    -  \lambda \nabla\L\l(\frac{1}{M}\sum_{m=1}^M \tilde h^{k+1}_{j,m},x^{k+1}\r)
    \Bigg\|^2 \bigg| \mathcal F^{k+1}
    \Bigg]\notag \\
    &&\overset{\eqref{lem:L_1lip}}{\leq}
    \frac{\lambda^2 \tilde L_{\hat f}^2 L_{\L}^2}{Mb}
    \E \Bigg[ \mathbb{I}^{k+1}_{p(1-q)} \Bigg\|
    \frac{1}{M}\sum_{m=1}^M h^{k}_{j,m}
    - \frac{1}{M}\sum_{m=1}^M \tilde h^{k+1}_{j,m}
    \Bigg\|^2 \bigg| \mathcal F^{k+1}
    \Bigg]\notag \\
    &&\overset{\eqref{bi:CS}}{\leq}
    \frac{\lambda^2 \tilde L_{\hat f}^2 L_{\L}^2}{M^2b} \sum_{m=1}^M
    \E \l[ \mathbb{I}^{k+1}_{p(1-q)} \l\|
     h^{k}_{j,m} - \tilde h^{k+1}_{j,m}
    \r\|^2 \big| \mathcal F^{k+1}
    \r].
\end{eqnarray}

We proceed by using the definition of virtual sequence $\tilde{h}^k_{i,m} = {h}^{k-1}_{i,m} + \Q_2\l( \hat f_i(x^k_m) - h^{k-1}_{i,m}\r)$.

\begin{eqnarray}\label{eq:page_var_2}
    &&\frac{\lambda^2 \tilde L_{\hat f}^2 L_{\L}^2}{M^2b} \sum_{m=1}^M
    \E \l[ \mathbb{I}^{k+1}_{p(1-q)} \l\|
     h^{k}_{j,m} - \tilde h^{k+1}_{j,m}
    \r\|^2 \big| \mathcal F^{k+1}
    \r] \notag \\
    &&{=}
    \frac{\lambda^2 \tilde L_{\hat f}^2 L_{\L}^2}{M^2b} \sum_{m=1}^M
    \E \l[ \mathbb{I}^{k+1}_{p(1-q)} \l\|
     \Q_{2}\l(\hat{f}_j(x_m^{k+1}) - h_{j,m}^{k}\r)
    \r\|^2 \big| \mathcal F^{k+1}
    \r]\notag \\
    &&=
    \frac{\mathbb{I}^{k+1}_{p(1-q)}\lambda^2 \tilde L_{\hat f}^2 L_{\L}^2}{M^2b} \sum_{m=1}^M
    \E \l[ \l\| 
     \Q_{2}\l(\hat{f}_j(x_m^{k+1}) - h_{j,m}^{k}\r) \pm \l(\hat{f}_j(x_m^{k+1}) - h_{j,m}^{k}\r)
    \r\|^2 \big| \mathcal F^{k+1}
    \r]\notag \\
    &&\overset{\eqref{bi:CS}}{\leq}
    \frac{\lambda^2 \tilde L_{\hat f}^2 L_{\L}^2}{M^2b} \sum_{m=1}^M
    \E \bigg[ 2 \mathbb{I}^{k+1}_{p(1-q)}\l\|
     \Q_{2}\l(\hat{f}_j(x_m^{k+1}) - h_{j,m}^{k}\r) - \l(\hat{f}_j(x_m^{k+1}) - h_{j,m}^{k}\r)\r\|^2  \notag \\
     &&~~~~~~+~
     2\mathbb{I}^{k+1}_{p(1-q)}\l\|
     \l(\hat{f}_j(x_m^{k+1}) - h_{j,m}^{k}\r)
    \r\|^2
    \big| \mathcal F^{k+1}
    \bigg].
\end{eqnarray}
We note, that $\Q_2$ on iteration $k+1$ is independent to the $\mathcal F^{k+1}$. It enables us to take expectation over $\Q_2$ under the $\E[\cdot |\mathcal{F}^{k+1}]$ and use the Definition \ref{def:contractive_compressor} of the contractive compressor.
\begin{eqnarray}\label{eq:page_var_3}
&&
    \frac{\lambda^2 \tilde L_{\hat f}^2 L_{\L}^2}{M^2b} \sum_{m=1}^M
    \E \bigg[ 2 \mathbb{I}^{k+1}_{p(1-q)}\l\|
     \Q_{2}\l(\hat{f}_j(x_m^{k+1}) - h_{j,m}^{k}\r) - \l(\hat{f}_j(x_m^{k+1}) - h_{j,m}^{k}\r)\r\|^2  \notag \\
     &&~~~~~~+~
     2\mathbb{I}^{k+1}_{p(1-q)}\l\|
     \l(\hat{f}_j(x_m^{k+1}) - h_{j,m}^{k}\r)
    \r\|^2
    \big| \mathcal F^{k+1}
    \bigg] \notag \\
    &&{\leq}
    \frac{\lambda^2 \tilde L_{\hat f}^2 L_{\L}^2}{M^2b} \sum_{m=1}^M
    \E \bigg[  2\mathbb{I}^{k+1}_{p(1-q)}(1-\alpha)\l\|
      \l(\hat{f}_j(x_m^{k+1}) - h_{j,m}^{k}\r)\r\|^2 \notag\\ 
     &&~~~~~~+~
     2\mathbb{I}^{k+1}_{p(1-q)}\l\|
     \l(\hat{f}_j(x_m^{k+1}) - h_{j,m}^{k}\r)
    \r\|^2
    \big| \mathcal F^{k+1}
    \bigg]\notag \\
    && {\leq}
    \frac{4\lambda^2 \tilde L_{\hat f}^2 L_{\L}^2}{M^2b} \sum_{m=1}^M
    \E \bigg[\mathbb{I}^{k+1}_{p(1-q)}\l\|
      \l(\hat{f}_j(x_m^{k+1}) - h_{j,m}^{k}\r)\r\|^2  
    \big| \mathcal F^{k+1}
    \bigg]  \notag \\
    && {=}
    \frac{4{p(1-q)}\lambda^2 \tilde L_{\hat f}^2 L_{\L}^2}{M^2bN} \sum_{m=1}^M \sum_{i=1}^N
    \l\|
      \l(\hat{f}_i(x_m^{k+1}) - h_{i,m}^{k}\r)\r\|^2 \notag \\
    &&= \frac{4{p(1-q)}\lambda^2 \tilde L_{\hat f}^2 L_{\L}^2}{M^2bN} \sum_{m=1}^M \sum_{i=1}^N
    \l\|
      \l(\hat{f}_i(x_m^{k+1}) - h_{i,m}^{k} \pm \hat{f}_i(x_m^{k})\r)\r\|^2 \notag \\
    &&\overset{\eqref{bi:CS}}{\leq} \frac{4{p(1-q)}\lambda^2 \tilde L_{\hat f}^2 L_{\L}^2}{M^2bN} \sum_{m=1}^M \sum_{i=1}^N
    \bigg( (1+c_1)\l\| 
      \hat{f}_i(x_m^{k}) - h_{i,m}^{k}\r\|^2 \notag \\
      &&~~~~~~+~ (1+c_1^{-1})\l\| \hat{f}_i(x_m^{k+1}) - \hat{f}_i(x_m^{k})\r\|^2 \bigg)\notag \\
      &&\overset{\eqref{ass:f_mean_L_lip}}{\leq} \frac{4{p(1-q)}\lambda^2 \tilde L_{\hat f}^2 L_{\L}^2}{M^2bN} \sum_{m=1}^M \sum_{i=1}^N
    \bigg( (1+c_1)\l\| 
      \hat{f}_i(x_m^{k}) - h_{i,m}^{k}\r\|^2 \notag\\
      &&~~~~~~+~ (1+c_1^{-1})\tilde L^2_{\hat f}\l\| x_m^{k+1} - x_m^{k}\r\|^2 \bigg).
\end{eqnarray}

Finally, \eqref{eq:page_var_1}, \eqref{eq:page_var_2}, and \eqref{eq:page_var_3} provides the further bound

\begin{eqnarray}\label{eq:page_var_final}
    && \E \Bigg[
    \mathbb{I}^{k+1}_{p(1-q)} \Bigg\|
    \Bigg(
    \frac{\lambda}{b}\sum_{i\in I_{k+1}} \nabla\L\l(\frac{1}{M}\sum_{m=1}^M h^{k}_{i,m},x^{k+1}\r)
    - \frac{\lambda}{b}\sum_{i\in I_{k+1}} \nabla\L\l(\frac{1}{M}\sum_{m=1}^M \tilde h^{k+1}_{i,m},x^{k+1}\r)
    \Bigg) \notag\\
    &&~~~~~~-~
    \Bigg(
    \frac{\lambda}{N}\sum_{i = 1}^N \nabla\L\l(\frac{1}{M}\sum_{m=1}^M h^{k}_{i,m},x^{k+1}\r)
    - \frac{\lambda}{N}\sum_{i = 1}^N \nabla\L\l(\frac{1}{M}\sum_{m=1}^M h^{k+1}_{i,m},x^{k+1}\r)  
    \Bigg)
    \Bigg\|^2 \bigg| \mathcal F^{k+1}
    \Bigg]\notag \\
    &&\leq \frac{4{p(1-q)}\lambda^2 \tilde L_{\hat f}^2 L_{\L}^2}{M^2bN} \sum_{m=1}^M \sum_{i=1}^N
    \bigg( (1+c_1)\l\| 
      \hat{f}_i(x_m^{k}) - h_{i,m}^{k}\r\|^2 \notag\\
      &&~~~~~~+~ (1+c_1^{-1})\tilde L^2_{\hat f}\l\| x_m^{k+1} - x_m^{k}\r\|^2 \bigg).
\end{eqnarray}

The evaluation of the second term in \eqref{eq:page_style_term} coincides with \eqref{eq:trible_decomposition_second_bound} up to indicator function. Using it along with \eqref{eq:page_var_final} we transform \eqref{eq:page_style_term} into

\begin{eqnarray}\label{eq:eq:trible_decomposition_third_bound}
    &&\E \Bigg[ \Bigg\| \frac{\lambda}{N}\sum_{i = 1}^N \nabla\L\l(\frac{1}{M}\sum_{m=1}^M h^{k}_{i,m},x^{k+1}\r)
    + \Bigg[ \frac{\lambda}{b}\sum_{i\in I_{k+1}} \nabla\L\l(\frac{1}{M}\sum_{m=1}^M \tilde h^{k+1}_{i,m},x^{k+1}\r) \notag\\
    &&~~~~~~-~\frac{\lambda}{b}\sum_{i\in I_{k+1}} \nabla\L\l(\frac{1}{M}\sum_{m=1}^M h^{k}_{i,m}\r)\Bigg]
    - 
    \frac{\lambda}{N}\sum_{i=1}^N \nabla\L\l(\frac{1}{M}\sum_{m=1}^M\hat{f}_i(x_m^{k+1})\r)
     \Bigg\|^2 \bigg| \mathcal{F}^{k+1} \Bigg] \notag \\
     &&\leq  \frac{4{p(1-q)}\lambda^2 \tilde L_{\hat f}^2 L_{\L}^2}{M^2bN} \sum_{m=1}^M \sum_{i=1}^N
    \Big( (1+c_1)\l\| 
    \hat{f}_i(x_m^{k}) - h_{i,m}^{k}\r\|^2 \notag\\
    &&~~~~~~+~ (1+c_1^{-1})\tilde L^2_{\hat f}\l\| x_m^{k+1} - x_m^{k}\r\|^2 \Big)\notag \\
    &&~~~~~~+~
    \frac{\lambda^2 \tilde L_{\hat f}^2 L_{\L}^2}{M^2N}\sum_{i=1}^{N} \sum_{m=1}^M
     \E \bigg[\mathbb{I}^{k+1}_{p(1-q)}\l\| \tilde h^{k+1}_{i,m} - 
    \hat{f}_i(x_m^{k+1}) \r\|^2 \bigg| \mathcal F^{k+1}\bigg]
     .
\end{eqnarray}

Since $\mathbb{I}^{k+1}_{p(1-q)}$ independent to $ \tilde h^{k+1}_{i,m} - 
    \hat{f}_i(x_m^{k+1}) $ and $\mathcal F^{k+1}$ expectation in last term can be transformed into ${p(1-q)}\E \l[\l\| \tilde h^{k+1}_{i,m} - 
    \hat{f}_i(x_m^{k+1}) \r\|^2 \Big| \mathcal F^{k+1}\r]$.
    
Finally, we substitute \eqref{eq:reible_decomposition_first_bound} with $c_0 = \frac{p}{2}$, \eqref{eq:trible_decomposition_second_bound} and \eqref{eq:eq:trible_decomposition_third_bound} into \eqref{eq:trible_decomposition}.

\begin{eqnarray} \label{eq:ODB_prefinal}
    &&\E\l[   \l\|\hat g^{k+1} - \nabla\L\l(\overline{f}(x^{k+1}) \r) \r\|^2  \Big|\mathcal F^{k+1} \r] \notag \\
    &&\leq 
    \l( 1+\frac{p}{2} \r) (1-p)\l\| \hat g^k -\nabla\L\l(\overline f (x^{k})\r)\r\|^2
    + \l( 1+\frac{2}{p} \r) (1-p)\lambda^2 L^2_{joint} \l\|x^{k+1}-x^k\r\|^2 \notag\\
    &&~~~~~~+~\frac{\lambda^2 \tilde L_{\hat f}^2 L_{\L}^2}{M^2N}\sum_{i=1}^{N} \sum_{m=1}^M
     \E \bigg[\mathbb{I}^{k+1}_{pq}\l\| h^{k+1}_{i,m} - 
    \hat{f}_i(x_m^{k+1}) \r\|^2 \Big| \mathcal F^{k+1}\bigg]\notag \\
    &&~~~~~~+~
     \frac{4p(1-q)\lambda^2 \tilde L_{\hat f}^2 L_{\L}^2}{M^2bN} \sum_{m=1}^M \sum_{i=1}^N
    \bigg( (1+c_1)\l\| 
      \hat{f}_i(x_m^{k}) - h_{i,m}^{k}\r\|^2 \notag\\
      &&~~~~~~+~ (1+c_1^{-1})\tilde L^2_{\hat f}\l\| x_m^{k+1} - x_m^{k}\r\|^2 \bigg)\notag \\
      \notag \\
    &&~~~~~~+~
    \frac{\lambda^2 \tilde L_{\hat f}^2 L_{\L}^2}{M^2N} p(1-q) \sum_{i=1}^{N} \sum_{m=1}^M
     \E \bigg[\l\| \tilde h^{k+1}_{i,m} - 
    \hat{f}_i(x_m^{k+1}) \r\|^2 \Big| \mathcal F^{k+1}\bigg]
    .
\end{eqnarray}

By rearranging the terms in \eqref{eq:ODB_prefinal} and applying \eqref{eq:ODB_preparation} we get the required result.

\end{proof}

We now observe that, to complete the iteration analysis using Lemma \ref{lem:descent} and Theorem \ref{th:ODB}, it remains to establish bounds on the perturbations of the logits $\l\| \hat{f}_i(x_m^{k}) - h_{i,m}^{k}\r\|^2$ induced by the compression scheme. In Theorem \ref{th:main_iteration} below, we derive recursive relations for these quantities, and completing the analysis of an iteration of Algorithm \ref{alg:jc_framework}.

\begin{theorem}\label{th:main_iteration}
    Let Assumptions \ref{ass:lip_con} - \ref{ass:minimizer} be satisfied and 
    \begin{eqnarray*}
    \gamma \leq \min\l\{\frac{1}{4L}; \frac{p}{2\sqrt{6} \lambda L_{joint} }; \frac{pM\l[ \alpha_1q+\frac{\alpha_2b}{N}(1-q) \r]}{30\lambda L_{\L}\tilde{L}_{\hat f}^2 } \r\}.
    \end{eqnarray*}
    Then for Algorithm
    \ref{alg:jc_framework} the following bound holds

\begin{eqnarray}\label{eq:ne_kracodil}
    &&\frac{\gamma}{2} \E\|\nabla F(x^k)\|^2 
    \leq
    \E \Bigg[
    F(x^k) - F(x^{k+1}) +
    \frac{\gamma}{p}
    \bigg( 
    \l\| \hat g^k -\nabla\L\l(\overline f (x^{k})\r)\r\|^2 \notag\\
    &&~~~~-~ \l\|\hat g^{k+1} - \nabla_{x}\L\l(\overline{f}(x^{k+1}) \r) \r\|^2
    \bigg)
    \notag \\
    &&~~~~~~+~ 
     \frac{32\gamma \lambda^2 L^2_{\L} \tilde L^2_{\hat f}}{Mp\l(\alpha_1 q + \frac{\alpha_2 b}{N}(1-q)\r)}
    \frac{1}{MN} \sum_{m=1}^M \sum_{i=1}^N 
    \bigg(
    \l\| h_{i,m}^{k} - \hat{f}_i(x_m^{k})\r\|^2 \notag \\
     && ~~~~~~-~
      \| h^{k+1}_{i,m} - \hat f_i(x^{k+1}_m)\|^2
    \bigg)
    \Bigg].
\end{eqnarray}
    
\end{theorem}
\begin{proof}
    In order to work further with the results of Theorem \ref{th:ODB}, we need to obtain recursive relations for expressions of the form $\| h^{k+1}_{i,m} - \hat f_i (x^{k+1}_m) \|^2$ and $\| h^{k+1}_{i,m} - \hat f_i (x^{k+1}_m) \|^2$. We will use the definition of indicators and relation $\mathbb{I}^k_{p(1-q)} + \mathbb{I}^k_{pq} + \mathbb{I}^k_{1-p} = 1 $.

\begin{eqnarray}\label{eq:h_I_pq_rec}
    &&\frac{1}{N}\sum_{i=1}^{N}\E\l[\mathbb{I}^{k+1}_{pq}\| h^{k+1}_{i,m} - \hat f_i(x^{k+1}_m)\|^2 |\mathcal F^{k+1}\r] \notag \\
    &&\overset{\ref{line:delta_def},\ref{line:h_update}}{=} \frac{1}{N}\sum_{i=1}^{N} \E\l[\mathbb{I}^{k+1}_{pq} \|h^k_{i,m} + \Q_1(\hat f_i(x^{k+1}_m) - h^k_{i,m}) - \hat f_i(x^{k+1}_{m})\|^2|\F^{k+1}\r] \notag \\
    &&\overset{\ref{def:contractive_compressor}}{\leq} \frac{1}{N}\sum_{i=1}^{N}\E\l[\mathbb{I}^{k+1}_{pq} (1-\alpha_1) \|h^k_{i,m}  - \hat f_i(x^{k+1}_{m})\|^2|\F^{k+1}\r] \notag \\
    &&= \frac{1}{N}\sum_{i=1}^{N}\E\l[\mathbb{I}^{k+1}_{pq} (1-\alpha_1) \|h^k_{i,m}  - \hat f_i(x^{k+1}_{m}) \pm \hat f_i(x^{k}_{m})\|^2|\F^{k+1}\r] \notag \\
    &&\overset{\eqref{bi:CS}}{\leq} \frac{(1-\alpha_1)}{N}\sum_{i=1}^{N} \E\Big[\mathbb{I}^{k+1}_{pq}  \big\{(1+c_2)\|\hat f_i(x^{k}_{m}) -h^k_{i,m}\|^2 \notag \\
    && ~~~~~~+~ (1+c_2^{-1})\|\hat f_i(x^{k+1}_{m}) - \hat f_i(x^{k}_{m})\|^2 \big\}
    \Big|\F^{k+1}\Big] \notag \\
    &&\overset{\ref{ass:f_mean_L_lip}}{\leq} (1-\alpha_1)pq \sum_{i=1}^{N}
    \bigg(
        \frac{(1+c_2)}{N}\|\hat f_i(x^{k}_{m}) -h^k_{i,m}\|^2 
        + (1+c_2^{-1}){\tilde{L}_{\hat{f}}^2}\| x^{k+1}_{m} - x^{k}_{m}\|^2
    \bigg).
\end{eqnarray}

Then, we note $\mathbb{I}^{k+1}_{(1-p)}\| h^{k+1}_{i,m} - \hat f_i(x^{k+1}_m)\|^2 = \mathbb{I}^{k+1}_{(1-p)}\| h^{k}_{i,m} - \hat f_i(x^{k+1}_m)\|^2$. With the same usage of \eqref{bi:CS} as in \eqref{eq:h_I_pq_rec} it yields

\begin{eqnarray}\label{eq:h_I_1p_rec}
    \frac{1}{N}\sum_{i=1}^{N}\E\l[\mathbb{I}^{k+1}_{(1-p)}\| h^{k+1}_{i,m} - \hat f_i(x^{k+1}_m)\|^2 |\mathcal F^{k+1}\r] 
    &\leq&
    (1-p) \sum_{i=1}^{N}
    \bigg(
        \frac{(1+c_3)}{N}\|\hat f_i(x^{k}_{m}) -h^k_{i,m}\|^2 \notag \\
        &&+~ (1+c_3^{-1}){\tilde{L}_{\hat{f}}^2}\| x^{k+1}_{m} - x^{k}_{m}\|^2
    \bigg).
\end{eqnarray}

Finally, under the $\mathbb{I}^{k+1}_{p(1-q)}$ term $\| h^{k+1}_{i,m} - \hat f_i(x^{k+1}_m)\|^2$ equals to $\| h^{k}_{i,m} - \hat f_i(x^{k+1}_m)\|^2$ with probability $\frac{|I\setminus I_{k+1}|}{|I|} = \frac{N-b}{N}$ and to $\| h^{k}_{i,m} + \Q(h^{k}_{i,m} - \hat f_i(x^{k+1}_m)) - \hat f_i(x^{k+1}_m)\|^2$ with probability $\frac{|I_{k+1}|}{|I|}=\frac{b}{N}$. It provides

\begin{eqnarray}\label{eq:h_I_p1q_rec}
    &&\frac{1}{N}\sum_{i=1}^{N}\E\l[\mathbb{I}^{k+1}_{p(1-q)}\| h^{k+1}_{i,m} - \hat f_i(x^{k+1}_m)\|^2 |\mathcal F^{k+1}\r] \notag \\
    &&\leq
    {p(1-q)} \sum_{i=1}^{N}
    \bigg(\frac{N-b}{N^2}\Big[
        (1+c_5)\|\hat f_i(x^{k}_{m}) -h^k_{i,m}\|^2 
        + N(1+c_5^{-1}){\tilde{L}_{\hat{f}}^2}\| x^{k+1}_{m} - x^{k}_{m}\|^2 \Big]\notag \\
        &&~~~~~~ + ~ \frac{(1-\alpha_2)b}{N^2}
        \Big[
            (1+c_4)\|\hat f_i(x^{k}_{m}) -h^k_{i,m}\|^2
        + N(1+c_4^{-1}){\tilde{L}_{\hat{f}}^2}\| x^{k+1}_{m} - x^{k}_{m}\|^2
        \Big]
    \bigg).
\end{eqnarray}

Reasoning in \eqref{eq:h_I_pq_rec} also provides the relation on $\| \tilde h^{k+1}_{i,m} - \hat f_i (x^{k+1}_m) \|^2$.

\begin{eqnarray}\label{eq:tilde_h_rec}
    &&\frac{1}{N}\sum_{i=1}^{N}\E\l[\| \tilde h^{k+1}_{i,m} - \hat f_i(x^{k+1}_m)\|^2 |\mathcal F^{k+1}\r] \notag \\
    &&\leq 
    (1-\alpha_2) \sum_{i=1}^{N}
    \bigg(
        \frac{(1+c_6)}{N}\|\hat f_i(x^{k}_{m}) -h^k_{i,m}\|^2 
        + (1+c_6^{-1}){\tilde{L}_{\hat{f}}^2}\| x^{k+1}_{m} - x^{k}_{m}\|^2
    \bigg).
\end{eqnarray}

Lemma \ref{lem:descent} in our notation along with equation \eqref{eq:ODB_preparation} provides

\begin{eqnarray}\label{eq:des_for_rec}
    F(x^{k+1}) 
    &\leq& 
    F(x^k) - \frac{\gamma}{2} \|\nabla F(x^k)\|^2 - \left( \frac{1}{2\gamma} - \frac{L}{2} \right) \| x^k - x^{k+1} \|^2 \notag\\
    &&~~~~~~+~ \frac{\gamma}{2} \l\|\hat g^{k} - \nabla_{x}\L\l(\overline f(x^{k}) \r) \r\|^2.
\end{eqnarray}

At the next step we summing $\E\big[\eqref{eq:des_for_rec} + \gamma A\eqref{eq:ODB} + B(\gamma \lambda^2 L^2_{\L} \tilde L^2_{\hat f})\frac{1}{M}\sum_{m=1}^{M}(\eqref{eq:h_I_pq_rec}+\eqref{eq:h_I_1p_rec}+\eqref{eq:h_I_p1q_rec}) + \gamma A{(\lambda^2 \tilde L_{\hat f}^2 L_{\L}^2)}\frac{1}{M^2}\sum_{m=1}^{M}
\l( p(1-q) \eqref{eq:tilde_h_rec} + \eqref{eq:h_I_pq_rec} \r)
\big]$:

\begin{eqnarray}\label{eq:krakadil}
    &&\E\bigg[ \frac{\gamma}{2} \|\nabla F(x^k)\|^2 +F(x^{k+1}) - F(x^k) 
    + \gamma A\l\|\hat g^{k+1} - \nabla_{x}\L\l(\overline{f}(x^{k+1}) \r) \r\|^2 \notag\\
    &&~~~~~~+~ B(\gamma \lambda^2 L^2_{\L} \tilde L^2_{\hat f})
    \frac{1}{MN}\sum_{i=1}^{N}\sum_{m=1}^{M}\| h^{k+1}_{i,m} - \hat f_i(x^{k+1}_m)\|^2
    \bigg]
    \notag\\
    &&\leq
    \E \Bigg[
    \gamma \l( A-\frac{Ap}{2} + \frac{1}{2}\r) \l\| \hat g^k -\nabla\L\l(\overline f (x^{k})\r)\r\|^2 
    \notag \\
    &&~~~~~~+~ \Bigg( -\frac{1}{2\gamma} + \frac{L}{2}
    +\gamma A\bigg( \l( 1+\frac{2}{p} \r) (1-p) \lambda^2 L^2_{joint} + \frac{4{p(1-q)}\lambda^2 L_{\L}^2 \tilde L_{\hat f}^4}{M^2b} (1+c_1^{-1})\bigg) \notag \\
    &&~~~~~~+~ \gamma \frac{A}{M^2}\lambda^2 \tilde L_{\hat f}^4 L_{\L}^2
    \l[
    p (1-q) (1-\alpha_2)(1+c_6^{-1})
    + pq (1-\alpha_1)(1+c_2^{-1})
    \r] 
    \notag \\
    &&~~~~~~+~ \frac{B}{M}(\gamma \lambda^2 L^2_{\L} \tilde L^2_{\hat f})
     \bigg(
     {(1-\alpha_1)pq}(1+c_2^{-1}){\tilde{L}_{\hat{f}}^2}
     +{(1-p)}(1+c_3^{-1}){\tilde{L}_{\hat{f}}^2} \notag\\
    &&~~~~~~+~ 
    {p(1-q)}
    \bigg(\frac{N-b}{N}(1+c_5^{-1}){\tilde{L}_{\hat{f}}^2}
         + \frac{(1-\alpha_2)b}{N}(1+c_4^{-1}){\tilde{L}_{\hat{f}}^2}
    \bigg)
    \bigg)
    \Bigg) \| x^k - x^{k+1} \|^2 \notag\\
    &&~~~~~~+~ 
     \Bigg(\gamma A\frac{4{p(1-q)}\lambda^2 \tilde L_{\hat f}^2 L_{\L}^2}{M^2bN} (1+c_1)
     \notag \\
     &&~~~~~~+~ \gamma A\frac{\lambda^2 \tilde L_{\hat f}^2 L_{\L}^2}{M^2N}
     \l[
    p (1-q) (1-\alpha_2)(1+c_6^{})
    + pq (1-\alpha_1)(1+c_2^{})
    \r] 
     \notag \\
     &&~~~~~~+~ \frac{B}{M}(\gamma \lambda^2 L^2_{\L} \tilde L^2_{\hat f})
     \bigg(
     \frac{(1-\alpha_1)pq}{N} (1+c_2) 
     +
    \frac{(1-p)}{N} (1+c_3)
    +
    \frac{p(1-q)}{N}
    \bigg(\frac{N-b}{N}
        (1+c_5) 
        \notag\\
        &&~~~~~~+~
        \frac{(1-\alpha_2)b}{N}
            (1+c_4)
     \bigg)
     \bigg)
     \Bigg)
     \sum_{m=1}^M \sum_{i=1}^N \l\| 
      \hat{f}_i(x_m^{k}) - h_{i,m}^{k}\r\|^2
    \Bigg].
\end{eqnarray}

Considering terms $\l\|\hat g^{k+1} - \nabla_{x}\L\l(\overline{f}(x^{k+1}) \r) \r\|^2$
we choose $A = \frac{1}{p}$. To provide the recursion on $\| h^{k+1}_{i,m} - \hat f_i(x^{k+1}_m)\|^2$ we pick $c_1=c_6 = 1$, $c_2=c_3=c_4=c_5 = \frac{p}{2}\l(\alpha_1q+\frac{\alpha_2b}{N}(1-q)\r)$ and $B = \frac{32}{Mp\l(\alpha_1 q + \frac{\alpha_2 b}{N}(1-q)\r)}$.
To omit the $\|x^{k+1}-x^k\|$ term we bound 
\begin{eqnarray*}
\gamma \leq \min\l\{\frac{1}{4L}; \frac{p}{2\sqrt{6} \lambda L_{joint} }; \frac{pM\l[ \alpha_1q+\frac{\alpha_2b}{N}(1-q) \r]}{30\lambda L_{\L}\tilde{L}_{\hat f}^2 } \r\}.
\end{eqnarray*}
Hence, \eqref{eq:krakadil} transforms into 
\noindent\begin{eqnarray}%
    &&\hspace{-3em} \frac{\gamma}{2}\E\|\nabla F(x^k)\|^2 
    \notag\\
    &&\hspace{-3em}\leq
    \E \Bigg[
    F(x^k) - F(x^{k+1}) +
    \frac{\gamma}{p}
    \bigg( 
    \l\| \hat g^k -\nabla\L\l(\overline f (x^{k})\r)\r\|^2 
    - \l\|\hat g^{k+1} - \nabla_{x}\L\l(\overline{f}(x^{k+1}) \r) \r\|^2
    \bigg)
    \notag \\
    &&\hspace{-3em}~~~~~~+~ 
     \frac{32\gamma \lambda^2 L^2_{\L} \tilde L^2_{\hat f}}{Mp\l(\alpha_1 q + \frac{\alpha_2 b}{N}(1-q)\r)}
    \frac{1}{MN} \sum_{m=1}^M \sum_{i=1}^N 
    \bigg(
    \l\| h_{i,m}^{k} - \hat{f}_i(x_m^{k})\r\|^2 -
      \| h^{k+1}_{i,m} - \hat f_i(x^{k+1}_m)\|^2
    \bigg)
    \Bigg].
\end{eqnarray}

\end{proof}

\subsection{Guarantees for JEF21 and CJSAGA}\label{sec:CJS_appendix}

Given Theorem \ref{th:main_iteration} we obtain bounds for \texttt{JEF21} (Algorithm \ref{alg:JEF21}) and \texttt{CJSAGA} (Algorithm \ref{alg:CJSAGA}) by the substitution of $q=1$ and $q=0$ respectively. 

\begin{corollary}\label{cor:JEF21_bound}
    In setting of Theorem \ref{th:main_iteration}. After $K$ iterations of Algorithm \ref{alg:JEF21} $(q=1)$ and Algorithm \ref{alg:CJSAGA} $(q = 0)$ the following bound holds:
    \begin{eqnarray}\label{eq:ne_kracodil_JEF1}
    \E\|\nabla F(\overline x^K)\|^2 
    &\leq&
    \frac{2}{K\gamma}(F(x^0) - F^*),
\end{eqnarray}
Where $\overline{x}^K\sim U\{x^0,x^1,\dots,x^{K-1}\}$.
\end{corollary}
\begin{proof}
    We proceed by summing the result of Theorem \ref{th:main_iteration} - inequality \eqref{eq:ne_kracodil} over $k$ from $0$ to $K-1$:

\begin{eqnarray}\label{eq:ne_kracodil_JEF1_inside}
    \frac{\gamma}{2} \sum_{k=0}^{K-1}\E\|\nabla F(x^k)\|^2 
    &\leq&
    F(x^0) - F(x^{K-1}) + 
    \frac{\gamma}{p}
    \l\| \hat g^0 -\nabla\L\l(\overline f (x^{0})\r)\r\|^2 
    \notag \\
    &&+~ 
     \frac{32\gamma \lambda^2 L^2_{\L} \tilde L^2_{\hat f}}{Mp\l(\alpha_1 q + \frac{\alpha_2 b}{N}(1-q)\r)}
    \frac{1}{MN} \sum_{m=1}^M \sum_{i=1}^N 
    \l\| h_{i,m}^{0} - \hat{f}_i(x_m^{0})\r\|^2 .
\end{eqnarray}
Division by $\frac{\gamma K}{2}$, using assumption \ref{ass:minimizer} and accounting $\l\| \hat g^0 -\nabla\L\l(\overline  f (x^{0})\r)\r\| = \l\| h_{i,m}^{0} - \hat{f}_i(x_m^{0})\r\| = 0$ finishes the proof.
\end{proof}

Finally, we present the final bounds for \texttt{JEF21} and \texttt{CJSAGA} in Corollaries \ref{cor:jef21_complexity} and \ref{cor:CJSAGA_complexity} respectively.

\noindent\begin{restatement}{Corollary}{cor:jef21_complexity}
    Let Assumptions \ref{ass:lip_con}- \ref{ass:minimizer} hold  $\gamma = \min\l\{\frac{1}{4L}; \frac{p}{2\sqrt{6} \lambda L_{joint} }; \frac{Mp \alpha_1}{30\lambda L_{\L}\tilde{L}_{\hat f}^2 } \r\}$. Then Algorithm \ref{alg:JEF21} requires
    \begin{eqnarray*}
        \mathcal{O}\l(\frac{1}{\varepsilon}
        \l[L  +
        \frac{\lambda L_{joint}}{p}
        +
        \frac{\lambda L_{\L}\tilde{L}^2_{\hat f}}{M p \alpha_1} \r]\r)
    \end{eqnarray*}
    iterations and 
    \begin{eqnarray*}
        \mathcal{O}\l(\frac{1}{\varepsilon}
        \cdot N
        \l[p\alpha_1L
        +
        \alpha_1 \lambda L_{joint} 
        +
        \frac{\lambda L_{\L}\tilde{L}^2_{\hat f}}{M} \r]\r)
    \end{eqnarray*}
    bits communicated from nodes to the server to reach $\varepsilon$ accuracy with respect to $\E\|\nabla F(\overline x^K)\|^2$. 
\end{restatement}

\begin{proof}
    The result of Corollary \ref{cor:JEF21_bound} directly provides the first bound. 
    Then, we note that the design of \texttt{JEF21} leads to transmission of $a$ logits (states) compressed via operator with compression rate $\alpha_1$ for joint dataset of the size $N$ with probability $p$, and no communications otherwise. Additionally, for practically relevant compressors \citep{beznosikov2023biased} it holds $q_\alpha \leq \alpha$. Therefore, the second bound can be obtained from the first one by multiplying on additional factor of $apN\alpha_1$. We omit a constant $a$ under the $\mathcal{O}$ notation.
\end{proof}

\noindent\begin{restatement}{Corollary}{cor:CJSAGA_complexity}
    Let Assumptions \ref{ass:lip_con}- \ref{ass:minimizer} hold and $\gamma = \min\l\{\frac{1}{4L}; \frac{p}{2\sqrt{6} \lambda L_{joint} }; \frac{Mp\frac{\alpha_2b}{N}}{30\lambda L_{\L}\tilde{L}_{\hat f}^2 } \r\}$. Then Algorithm \ref{alg:CJSAGA} requires
    \begin{eqnarray*}
        \mathcal{O}\l(\frac{1}{\varepsilon} \l[L 
        +
        \frac{\lambda L_{joint}}{p}
        +
        \frac{\lambda L_{\L}\tilde{L}^2_{\hat f}}{M p \frac{\alpha_2b}{N}} \r]\r)
    \end{eqnarray*}
    iterations,
    {\begin{eqnarray*}
        \mathcal{O}\l(\frac{1}{\varepsilon}\cdot pN
        \l[L+
        \frac{\lambda L_{joint}}{p}+
        \frac{\lambda L_{\L}\tilde{L}^2_{\hat f}}{M p \frac{\alpha_2b}{N}} \r]\r)
    \end{eqnarray*}}
    joint objective oracle calls, and
    \begin{eqnarray*}
        \mathcal{O}\l(\frac{1}{\varepsilon} 
        \cdot N
        \l[p\frac{\alpha_2b}{N}L 
        +
        \frac{\alpha_2b}{N}\lambda L_{joint}
        +
        \frac{\lambda L_{\L}\tilde{L}^2_{\hat f}}{M} \r]\r)
    \end{eqnarray*}
    bits communicated from nodes to the server to reach $\varepsilon$ accuracy with respect to $\E\|\nabla F(\overline x^K)\|^2$. 
\end{restatement}

\subsection{Guarantees for JPAGE}\label{sec:analysis_jpage}

In this section, we present the analysis of the \texttt{JPAGE} (Algorithm \ref{alg:JPAGE}). On the one hand, it follows the high-level logic of Section \ref{sec:gen_iter_analysisi}, with compression effects absent. On the other hand, it mirrors the analysis of \texttt{PAGE} \citep{li2021page}, while additionally accounting for the effects of local steps.

\begin{theorem}\label{th:jp}
    Let Assumptions \ref{ass:lip_con}, \ref{ass:joint_lip_con} and \ref{ass:minimizer} be satisfied. Then after $K$ iterations of Algorithm \ref{alg:JPAGE} with $\gamma \leq \min\l\{ \frac{1}{2L};\frac{pq}{4\lambda L_{joint} }\r\}$ the following bound holds:
    \begin{eqnarray}\label{eq:ne_kracodil_JEF1_1}
    \E\|\nabla F(\overline x^K)\|^2 
    &\leq&
    \frac{2}{K\gamma}(F(x^0) - F^*),
\end{eqnarray}
Where $\overline{x}^K\sim U\{x^0,x^1,\dots,x^{K-1}\}$.
\end{theorem}
\begin{proof}
    We proceed with the oracle distortion bound - an analogue of the Theorem \ref{th:ODB}. Equation \eqref{eq:trible_decomposition} under the update rules of Algorithm \ref{alg:JPAGE} transforms into 
\begin{eqnarray} \label{eq:jpage_trible_decomposition}
    &&\E\l[   \l\|\hat g^{k+1} - \nabla\L\l(\overline{f}(x^{k+1}) \r) \r\|^2 \r] \notag \\
    &&= \E \l[\mathbb{I}^{k+1}_{1-p}\l\| \hat g^k -\nabla\L\l(\overline f (x^{k+1})\r)\r\|^2\r]  \notag \\
    &&~~~~~~+~ 
     \E \Bigg[\mathbb{I}^{k+1}_{p(1-q)} \Bigg\| \hat{g}^{k} 
            + \frac{\lambda}{b}
            \sum_{i\in I_{k+1}}\nabla_{x_m}\Bigg(\L\l(\frac{1}{M}\sum_{m=1}^M\hat f_i(x_m^{k+1})\r)
    - \L\l(\frac{1}{M}\sum_{m=1}^M \hat f_i(x^{k}_m)\r) \Bigg) \notag\\
    &&~~~~~~~~~~~~~~~~~~~~~~~~~~~~~~~-~ 
    \frac{\lambda}{N}\sum_{i=1}^N \nabla\L\l(\frac{1}{M}\sum_{m=1}^M\hat{f}_i(x_m^{k+1})\r)
     \Bigg\|^2 \Bigg]
     \notag \\
    &&= (1-p)\E\l\| \hat g^k -\nabla\L\l(\overline f (x^{k+1})\r)\r\|^2  \notag \\
    &&~~~~~~+~ 
     p(1-q) \E \Bigg\| \hat{g}^{k}
            + \frac{\lambda}{b}
            \sum_{i\in I_{k+1}}\nabla_{x_m}\Bigg(\L\l(\frac{1}{M}\sum_{m=1}^M\hat f_i(x_m^{k+1})\r)
    - \L\l(\frac{1}{M}\sum_{m=1}^M \hat f_i(x^{k}_m)\r) \Bigg) \notag\\
    &&~~~~~~~~~~~~~~~~~~~~~~~~~~~~~~~-~ 
    \frac{\lambda}{N}\sum_{i=1}^N \nabla\L\l(\frac{1}{M}\sum_{m=1}^M\hat{f}_i(x_m^{k+1})\r)
     \Bigg\|^2 .
\end{eqnarray}

Estimation \eqref{eq:reible_decomposition_first_bound} for the first term of \eqref{eq:jpage_trible_decomposition} stays valid and the last term of \eqref{eq:jpage_trible_decomposition} can be evaluated in the classic \texttt{PAGE} \citep{li2021page} spirit.

\begin{eqnarray}\label{eq:page_classic}
    &&\E_{I_{k+1}}\Bigg\| \hat{g}^{k} 
            + \frac{\lambda}{b}
            \sum_{i\in I_{k+1}}\nabla\Bigg(\L\l(\frac{1}{M}\sum_{m=1}^M\hat f_i(x_m^{k+1})\r)
    - \L\l(\frac{1}{M}\sum_{m=1}^M \hat f_i(x^{k}_m)\r) \Bigg)
    \notag\\
    &&~~~~~~-~
    \frac{\lambda}{N}\sum_{i=1}^N \nabla\L\l(\frac{1}{M}\sum_{m=1}^M\hat{f}_i(x_m^{k+1})\r)
     \Bigg\|^2 \notag \\
     &&=\E_{I_{k+1}}\Bigg\| \hat{g}^{k} 
    -
    \frac{\lambda}{N}\sum_{i=1}^N \nabla\L\l(\frac{1}{M}\sum_{m=1}^M\hat{f}_i(x_m^{k})\r) \notag \\
    &&~~~~~~+~ \frac{\lambda}{b}
            \sum_{i\in I_{k+1}}\nabla\Bigg(\L\l(\frac{1}{M}\sum_{m=1}^M\hat f_i(x_m^{k+1})\r)
    - 
    \L\l(\frac{1}{M}\sum_{m=1}^M \hat f_i(x^{k}_m)\r) \Bigg) \notag \\
    &&~~~~~~+~
    \frac{\lambda}{N}\sum_{i=1}^N \nabla\L\l(\frac{1}{M}\sum_{m=1}^M\hat{f}_i(x_m^{k})\r)
    -
    \frac{\lambda}{N}\sum_{i=1}^N \nabla\L\l(\frac{1}{M}\sum_{m=1}^M\hat{f}_i(x_m^{k+1})\r)
     \Bigg\|^2 \notag \\
     &&=\Bigg\| \hat{g}^{k} 
    -
    \frac{\lambda}{N}\sum_{i=1}^N \nabla\L\l(\frac{1}{M}\sum_{m=1}^M\hat{f}_i(x_m^{k})\r)\Bigg\|^2 \notag \\
    &&~~~~~~+~ \E_{I_{k+1}}\Bigg\|\frac{\lambda}{b}
            \sum_{i\in I_{k+1}}\nabla\Bigg(\L\l(\frac{1}{M}\sum_{m=1}^M\hat f_i(x_m^{k+1})\r)
    - 
    \L\l(\frac{1}{M}\sum_{m=1}^M \hat f_i(x^{k}_m)\r) \Bigg) \notag \\
    &&~~~~~~+~
    \frac{\lambda}{N}\sum_{i=1}^N \nabla\L\l(\frac{1}{M}\sum_{m=1}^M\hat{f}_i(x_m^{k})\r)
    -
    \frac{\lambda}{N}\sum_{i=1}^N \nabla\L\l(\frac{1}{M}\sum_{m=1}^M\hat{f}_i(x_m^{k+1})\r)
     \Bigg\|^2 \notag \\
     &&\leq\Bigg\| \hat{g}^{k}
    -
    \frac{\lambda}{N}\sum_{i=1}^N \nabla\L\l(\frac{1}{M}\sum_{m=1}^M\hat{f}_i(x_m^{k})\r)\Bigg\|^2 
    \notag\\
    &&~~~~~~+~ \frac{\lambda^2}{b}\E_i\Bigg\|\nabla_x\L(\overline f_i(x^{k+1}))
    - \nabla_x\L(\overline f_i(x^k))\Bigg\|^2 \notag \\
     &&\overset{\ref{ass:joint_lip_con}}{\leq}\Bigg\| \hat{g}^{k} 
    -
    \frac{\lambda}{N}\sum_{i=1}^N \nabla\L\l(\frac{1}{M}\sum_{m=1}^M\hat{f}_i(x_m^{k})\r)\Bigg\|^2 
    + \frac{\lambda^2 L_{joint}^2}{b}\|x^{k+1}
    - 
    x^k
     \|^2.
\end{eqnarray}

Using \eqref{eq:reible_decomposition_first_bound} with $c_0 = \frac{pq}{2}$ and \eqref{eq:page_classic} by taking full expectation we continue \eqref{eq:jpage_trible_decomposition}. 

\begin{eqnarray} \label{eq:jpage_ODB}
    &&\E\l[   \l\|\hat g^{k+1} - \nabla\L\l(\overline{f}(x^{k+1}) \r) \r\|^2   \r] \notag \\
    &&\leq \l[ \l( 1+\frac{pq}{2} \r) (1-p)
    + p(1-q)\r]
    \E\l\| \hat g^k -\nabla\L\l(\overline f (x^{k})\r)\r\|^2 
    \notag\\
    &&~~~~~~+~
    \l[\l( 1+\frac{2}{pq} \r) (1-p) \lambda^2 L^2_{joint} 
    +\frac{\lambda^2 L_{joint}^2}{b}
    \r]
    \E\l\| x^{k+1} - x^{k}\r\|^2  \notag \\
    &&\leq (1 - \frac{pq}{2})
    \E\l\| \hat g^k -\nabla\L\l(\overline f (x^{k})\r)\r\|^2 
    \notag\\
    &&~~~~~~+~
    \l[\frac{4}{pq} \lambda^2 L^2_{joint} 
    \r]
    \E\l\| x^{k+1} - x^{k}\r\|^2  
    .
\end{eqnarray}

Then we consider the sum $\E\eqref{eq:des_for_rec} + A\gamma \eqref{eq:jpage_ODB}$:

\begin{eqnarray}\label{eq:jpage_rec}
    &&\frac{\gamma}{2} \E\|\nabla F(x^k)\|^2
    +A\gamma \E  \l\|\hat g^{k+1} - \nabla\L\l(\overline{f}(x^{k+1}) \r) \r\|^2 
    \leq \E(F(x^k) - F(x^{k+1})) \notag \\
    &&~~~~~~~-
    \left( \frac{1}{2\gamma} - \frac{L}{2} - \frac{4A\gamma}{pq} \lambda^2 L^2_{joint}
    \right) 
    \E\| x^k - x^{k+1} \|^2 \notag \\
    &&~~~~~~+~
    \l(\frac{\gamma}{2} + A\gamma(1-\frac{pq}{2})\r) \E\l\|\hat g^{k} - \nabla\L\l(\overline{f}(x^{k}) \r) \r\|^2.
\end{eqnarray}

We pick $A = \frac{1}{pq}$. Then, the choice $\gamma \leq \min\l\{ \frac{1}{2L};\frac{pq}{4\lambda L_{joint} }\r\}$ justifies elimination of the $\|x^{k+1}-x^k \|$ term. Summing \eqref{eq:jpage_rec} over $k = 0,1,\dots,K-1$ and rearranging the terms we get:

\begin{eqnarray}\label{eq:jpage_sum}
    \sum_{k=0}^{K-1}\E\|\nabla F(x^k)\|^2
    &\leq&
    \frac{2}{\gamma }\l(F(x^0) - \E F(x^{K})\r) \notag\\
    &&+~
    \frac{2}{\gamma }\l(\frac{\gamma}{2} + \frac{\gamma(1-pq/2)}{pq}\r) \E\l\|\hat g^{0} - \nabla\L\l(\overline{f}(x^{0}) \r) \r\|^2.
\end{eqnarray}
Division by $K$ and accounting $g^{0} = \nabla\L\l(\overline{f}(x^{0}) \r)$ finishes the proof.
\end{proof}

Combining the results of Theorem \ref{th:jp} with the design of the \texttt{JPAGE} algorithm directly yields Corollary \ref{cor:cjp}.

\noindent\begin{restatement}{Corollary}{cor:cjp}
    Let Assumptions \ref{ass:lip_con}, \ref{ass:joint_lip_con} and \ref{ass:minimizer} hold. Then Algorithm \ref{alg:JPAGE} with $\gamma = \min\l\{ \frac{1}{2L};\frac{pq}{4\lambda L_{joint} }\r\}$ requires
    \begin{eqnarray*}
        \mathcal{O}\l(\frac{1}{\varepsilon}
        \l[L 
        +
        \frac{\lambda L_{joint}}{pq}
        \r]\r)
    \end{eqnarray*}
    iterations and 
    \begin{eqnarray*}
        \mathcal{O}\l(\frac{1}{\varepsilon}
        \cdot
        p\l(qN+(1-q)b\r)
        \l[L 
        +
        \frac{\lambda L_{joint}}{pq}
        \r]\r)
    \end{eqnarray*}
    joint objective oracle calls and bits communicated from nodes to the server to reach $\varepsilon$ accuracy with respect to $\E\|\nabla F(\overline x^K)\|^2$. 
\end{restatement}

\subsection{Analysis extension to CJPAGE}\label{sec:CJP_apendix}

The substantial similarity between the design of \texttt{CJPAGE} and the generalized Algorithm \ref{alg:jc_framework} allows us to extend the result of Section \ref{sec:gen_iter_analysisi} to \texttt{CJPAGE} setup. More specifically, it suffices to revisit the oracle distortion bound due to the change in the oracle.

\begin{theorem} \label{th:CJP}
    Let Assumptions \ref{ass:lip_con}--\ref{ass:minimizer} be satisfied. Then after $K$ iterations of Algorithm \ref{alg:CJPAGE} with $\gamma \leq \min\l\{\frac{1}{4L}; \frac{pq}{10 \lambda L_{joint} }; \frac{pqM\l[ \alpha_1q+\frac{\alpha_2b}{N}(1-q) \r]}{50\lambda L_{\L}\tilde{L}_{\hat f}^2 } \r\}$ the following bound holds:
    \begin{eqnarray}\label{eq:ne_kracodil_JEF1_2}
    \E\|\nabla F(\overline x^K)\|^2 
    &\leq&
    \frac{2}{K\gamma}(F(x^0) - F^*),
\end{eqnarray}
Where $\overline{x}^K\sim U\{x^0,x^1,\dots,x^{K-1}\}$.
\end{theorem}
\begin{proof}
    Algorithms \ref{alg:CJPAGE} and \ref{alg:jc_framework} exhibit substantial similarity. In particular, they differ only in Lines \ref{line:cjp_pq_oracle} and \ref{line:cjp_pq_oracle} respectively. Consequently, the first part of the proof - deriving the oracle distortion bound - closely follows the proof of Theorem \ref{th:main_iteration} and requires only a modification of the analysis of the perturbation term, which arises with probability $pq$, corresponding to the last term in the analogue of \eqref{eq:trible_decomposition}:
\begin{eqnarray} \label{eq:cjp_trible_decomposition}
    &&\hspace{-2em}\E\l[   \l\|\hat g^{k+1} - \nabla\L\l(\overline{f}(x^{k+1}) \r) \r\|^2  \Big|\mathcal{F}^{k+1} \r] \notag \\
    &&\hspace{-2em}= \E \l[\mathbb{I}^{k+1}_{1-p}\l\| \hat g^k -\nabla\L\l(\overline f (x^{k+1})\r)\r\|^2 \big| \mathcal{F}^{k+1}\r]  \notag \\
    &&\hspace{-2em}~~~~~~+~  \E \Bigg[\mathbb{I}^{k+1}_{pq} \l\| \frac{\lambda}{N}\sum_{i=1}^N \nabla\L\l(\frac{1}{M}\sum_{m=1}^M h^{k+1}_{i,m},x^{k+1}\r) 
    - 
    \frac{\lambda}{N}\sum_{i=1}^N \nabla\L\l(\frac{1}{M}\sum_{m=1}^M\hat{f}_i(x_m^{k+1})\r) \r\|^2 \bigg| \mathcal{F}^{k+1} \Bigg] \notag \\ &&\hspace{-2em}~~~~~~+~ 
     \E \Bigg[\mathbb{I}^{k+1}_{p(1-q)} \Bigg\| \hat{g}^k + \frac{\lambda}{b}\sum_{i\in I_{k+1}} \nabla\L\l(\frac{1}{M}\sum_{m=1}^M h^{k+1}_{i,m},x^{k+1}\r) 
    \notag\\
    &&\hspace{-2em}~~~~~~-~\frac{\lambda}{b}\sum_{i\in I_{k+1}} \nabla\L\l(\frac{1}{M}\sum_{m=1}^M h^{k}_{i,m},x^{k}\r) - 
    \frac{\lambda}{N}\sum_{i=1}^N \nabla\L\l(\frac{1}{M}\sum_{m=1}^M\hat{f}_i(x_m^{k+1})\r)
     \Bigg\|^2 \bigg| \mathcal{F}^{k+1} \Bigg].
\end{eqnarray}

We concentrate on the last term of \eqref{eq:cjp_trible_decomposition} and begin with addition and subtraction of $\frac{\lambda}{b}\sum_{i\in I_{k+1}}\bigl[\nabla_x\L(\overline f_i(x^{k+1}))-\nabla_x\L(\overline f_i(x^k))\bigr]$ along with utilization of \eqref{bi:CS}:

\begin{eqnarray}\label{eq:cjp_decomposition}
    &&\E \Bigg[\mathbb{I}^{k+1}_{p(1-q)} \Bigg\| \hat{g}^k + \frac{\lambda}{b}\sum_{i\in I_{k+1}} \nabla\L\l(\frac{1}{M}\sum_{m=1}^M h^{k+1}_{i,m},x^{k+1}\r) 
    \notag\\
    &&~~~~~~-~\frac{\lambda}{b}\sum_{i\in I_{k+1}} \nabla\L\l(\frac{1}{M}\sum_{m=1}^M h^{k}_{i,m},x^{k}\r) - 
    \frac{\lambda}{N}\sum_{i=1}^N \nabla\L\l(\frac{1}{M}\sum_{m=1}^M\hat{f}_i(x_m^{k+1})\r)
     \Bigg\|^2 \bigg| \mathcal{F}^{k+1} \Bigg] \notag \\
    &&\leq (1+c_8)p(1-q)\E \Bigg[ \Bigg\| \hat{g}^{k} 
            + \frac{\lambda}{b}
            \sum_{i\in I_{k+1}}\nabla\Bigg(\L\l(\frac{1}{M}\sum_{m=1}^M\hat f_i(x_m^{k+1})\r)
    - \L\l(\frac{1}{M}\sum_{m=1}^M \hat f_i(x^{k}_m)\r) \Bigg)  \notag\\
    &&~~~~~~~~~~~~-~
    \frac{\lambda}{N}\sum_{i=1}^N \nabla\L\l(\frac{1}{M}\sum_{m=1}^M\hat{f}_i(x_m^{k+1})\r)
     \Bigg\|^2 \bigg| \mathcal{F}^{k+1} \Bigg] \notag \\
    &&~~~~~~+~ 
    (1+c_8^{-1})  \E \Bigg[\mathbb{I}^{k+1}_{p(1-q)} \frac{\lambda^2}{b^2} \Bigg\|
            \sum_{i\in I_{k+1}}\nabla\Bigg(\L\l(\frac{1}{M}\sum_{m=1}^M\hat f_i(x_m^{k+1})\r)
    - \L\l(\frac{1}{M}\sum_{m=1}^M h^{k+1}_{i,m},x^{k+1}\r) \notag \\
    &&~~~~~~~~~~~~+~\L\l(\frac{1}{M}\sum_{m=1}^M h^{k}_{i,m},x^{k}\r) 
    - \L\l(\frac{1}{M}\sum_{m=1}^M \hat f_i(x^{k}_m)\r)
    \Bigg)
    \Bigg\|^2 \bigg| \mathcal{F}^{k+1} \Bigg] .
\end{eqnarray}

We note that the first term was analyzed in Theorem \ref{th:jp} and corresponds to the classic distortion term for \texttt{PAGE}-type \citep{li2021page} algorithms. While the second term arises due to compression. We concentrate on it and note that most of the necessary analysis has already been conducted in Theorem \ref{th:ODB}.

\begin{eqnarray}\label{eq:cjp_11}
    &&\E \Bigg[\mathbb{I}^{k+1}_{p(1-q)} \frac{\lambda^2}{b^2} \Bigg\|
            \sum_{i\in I_{k+1}}\nabla\Bigg(\L\l(\frac{1}{M}\sum_{m=1}^M\hat f_i(x_m^{k+1})\r)
    - \L\l(\frac{1}{M}\sum_{m=1}^M h^{k+1}_{i,m},x^{k+1}\r) \notag\\
    &&~~~~~~+~\L\l(\frac{1}{M}\sum_{m=1}^M h^{k}_{i,m},x^{k}\r) 
    - \L\l(\frac{1}{M}\sum_{m=1}^M \hat f_i(x^{k}_m)\r)
    \Bigg)
    \Bigg\|^2 \bigg| \mathcal{F}^{k+1} \Bigg] \notag \\
    &&\overset{\eqref{bi:CS}}{\leq}
    2 \E \Bigg[\mathbb{I}^{k+1}_{p(1-q)} \frac{\lambda^2}{b^2} \Bigg\|
            \sum_{i\in I_{k+1}}\nabla\Bigg(\L\l(\frac{1}{M}\sum_{m=1}^M\hat f_i(x_m^{k+1})\r)
    - \L\l(\frac{1}{M}\sum_{m=1}^M h^{k+1}_{i,m},x^{k+1}\r) \Bigg) \Bigg\|^2 \bigg| \mathcal{F}^{k+1} \Bigg] \notag \\
    &&~~~~~~+~ 2p(1-q) \E_{I_{k+1}}\Bigg[ \frac{\lambda^2}{b^2} \Bigg \|
    \sum_{i\in I_{k+1}}\nabla\Bigg(
    \L\l(\frac{1}{M}\sum_{m=1}^M h^{k}_{i,m},x^{k}\r) 
    - \L\l(\frac{1}{M}\sum_{m=1}^M \hat f_i(x^{k}_m)\r)
    \Bigg)
    \Bigg\|^2 \Bigg] \notag\\
    &&\overset{\eqref{eq:trible_decomposition_second_bound}}{\leq} 
    2 \E \Bigg[
    \frac{\mathbb{I}^{k+1}_{p(1-q)}\lambda^2 \tilde L_{\hat f}^2 L_{\L}^2}{M^2b}\sum_{i \in I_{k+1}} \sum_{m=1}^M
     \l\| h^{k+1}_{i,m} - 
    \hat{f}_i(x_m^{k+1}) \r\|^2 \bigg| \mathcal{F}^{k+1} \Bigg] \notag \\
    &&~~~~~~+~
    2p(1-q) \E_{I_{k+1}}\Bigg[ \frac{\lambda^2 \tilde L_{\hat f}^2 L_{\L}^2}{M^2b}\sum_{i \in I_{k+1}} \sum_{m=1}^M
     \l\| h^{k}_{i,m} - 
    \hat{f}_i(x_m^{k}) \r\|^2\Bigg].
\end{eqnarray}

Then, we note $\E_{I_{k+1}} \l[ \frac{1}{b} \sum_{i \in I_{k+1}}
     \l\| h^{k}_{i,m} - 
    \hat{f}_i(x_m^{k}) \r\|^2\r] = \frac{1}{N} \sum_{i = 1}^N
     \l\| h^{k}_{i,m} - 
    \hat{f}_i(x_m^{k}) \r\|^2$. Similarly, recalling the definition of the virtual sequence $\tilde{h}^k_{i,m} = {h}^{k-1}_{i,m} + \Q_2\l( \hat f_i(x^k_m) - h^{k-1}_{i,m}\r)$, we conclude $\E_{I_{k+1}} \l[ \frac{\mathbb{I}^{k+1}_{p(1-q)}}{b} \sum_{i \in I_{k+1}}
     \l\| h^{k+1}_{i,m} - 
    \hat{f}_i(x_m^{k+1}) \r\|^2\r] = \frac{p(1-q)}{N} \sum_{i = 1}^N
     \l\| \tilde h^{k+1}_{i,m} - 
    \hat{f}_i(x_m^{k+1}) \r\|^2$. Utilizing it and taking full expectation over \eqref{eq:cjp_11} we derive:

    \begin{eqnarray}\label{eq:cjp_page_term}
    &&\E \Bigg[\mathbb{I}^{k+1}_{p(1-q)} \frac{\lambda^2}{b^2} \Bigg\|
            \sum_{i\in I_{k+1}}\nabla\Bigg(\L\l(\frac{1}{M}\sum_{m=1}^M\hat f_i(x_m^{k+1})\r)
    - \L\l(\frac{1}{M}\sum_{m=1}^M h^{k+1}_{i,m},x^{k+1}\r) \notag\\
    &&~~~~~~+~\L\l(\frac{1}{M}\sum_{m=1}^M h^{k}_{i,m},x^{k}\r) 
    - \L\l(\frac{1}{M}\sum_{m=1}^M \hat f_i(x^{k}_m)\r)
    \Bigg)
    \Bigg\|^2  \Bigg] \notag \\
    &&\leq 
    \frac{2p(1-q)\lambda^2 \tilde L_{\hat f}^2 L_{\L}^2}{M^2N}\sum_{i = 1}^N \sum_{m=1}^M
    \E \Bigg[
     \l\| \tilde h^{k+1}_{i,m} - 
    \hat{f}_i(x_m^{k+1}) \r\|^2  
    +
     \l\| h^{k}_{i,m} - 
    \hat{f}_i(x_m^{k}) \r\|^2 \Bigg].
    \end{eqnarray}

Using \eqref{eq:page_classic} and \eqref{eq:cjp_page_term} we transform \eqref{eq:cjp_decomposition} into:
\begin{eqnarray}\label{eq:cjp_page_term_final}
    &&\hspace{-2em}\E \Bigg[\mathbb{I}^{k+1}_{p(1-q)} \Bigg\| \hat{g}^k + \frac{\lambda}{b}\sum_{i\in I_{k+1}} \nabla\L\l(\frac{1}{M}\sum_{m=1}^M h^{k+1}_{i,m},x^{k+1}\r) 
    \notag\\
    &&\hspace{-2.5em}~~~-~\frac{\lambda}{b}\sum_{i\in I_{k+1}} \nabla\L\l(\frac{1}{M}\sum_{m=1}^M h^{k}_{i,m},x^{k}\r) - 
    \frac{\lambda}{N}\sum_{i=1}^N \nabla\L\l(\frac{1}{M}\sum_{m=1}^M\hat{f}_i(x_m^{k+1})\r)
     \Bigg\|^2  \Bigg] \notag \\
    &&\hspace{-2em}\leq
    (1+c_8)p(1-q)\E
    \l[ 
    \Bigg\| \hat{g}^{k} 
    -
    \frac{\lambda}{N}\sum_{i=1}^N \nabla\L\l(\frac{1}{M}\sum_{m=1}^M\hat{f}_i(x_m^{k})\r)\Bigg\|^2 
    + \frac{\lambda^2 L_{joint}^2}{b}\|x^{k+1}
    - 
    x^k
     \|^2
    \r]
         \notag\\
     &&\hspace{-2.5em}~~~+~ (1+c_8^{-1})
    \frac{2p(1-q)\lambda^2 \tilde L_{\hat f}^2 L_{\L}^2}{M^2N}\sum_{i = 1}^N \sum_{m=1}^M
    \E \Bigg[
     \l\| \tilde h^{k+1}_{i,m} - 
    \hat{f}_i(x_m^{k+1}) \r\|^2  
    +
     \l\| h^{k}_{i,m} - 
    \hat{f}_i(x_m^{k}) \r\|^2 \Bigg].
\end{eqnarray}

In order to obtain oracle distortion bound we substitute \eqref{eq:reible_decomposition_first_bound} with $c_0 = pq/4$, \eqref{eq:trible_decomposition_second_bound} and \eqref{eq:cjp_page_term_final} with $c_8 = \frac{q}{2}$ into \eqref{eq:cjp_trible_decomposition} and rearrange the terms.

\begin{eqnarray} \label{eq:cjp_odb}
    &&\E\l[   \l\|\hat g^{k+1} - \nabla\L\l(\overline{f}(x^{k+1}) \r) \r\|^2  \r] \notag \\
    &&\leq
    \l[\l( 1 + \frac{pq}{4} \r)(1-p)
    + 
    \l(1+\frac{q}{2}\r)p(1-q)
    \r]
    \E\l\| \hat g^k -\nabla\L\l(\overline f (x^{k})\r)\r\|^2 
    \notag \\
    &&~~~~~~+~
    \l[\l( 1+\frac{4}{pq} \r) (1-p) \lambda^2 L_{joint}^2
    +
    \l(1+\frac{q}{2}\r)p(1-q)
    \frac{\lambda^2 L_{joint}^2}{b}
    \r]
    \E\l\| x^{k+1} - x^{k}\r\|^2  \notag \\
    &&~~~~~~+~ \frac{\lambda^2 \tilde L_{\hat f}^2 L_{\L}^2}{M^2N}\sum_{i=1}^{N} \sum_{m=1}^M
     \E\l[\mathbb{I}^{k+1}_{pq}\l\| h^{k+1}_{i,m} - 
    \hat{f}_i(x_m^{k+1}) \r\|^2\r] \notag\\
    &&~~~~~~+~ \l(1+\frac{2}{q}\r)
    \frac{2p(1-q)\lambda^2 \tilde L_{\hat f}^2 L_{\L}^2}{M^2N}\sum_{i = 1}^N \sum_{m=1}^M
    \E \Bigg[
     \l\| \tilde h^{k+1}_{i,m} - 
    \hat{f}_i(x_m^{k+1}) \r\|^2  
    +
     \l\| h^{k}_{i,m} - 
    \hat{f}_i(x_m^{k}) \r\|^2 \Bigg] \notag\\
    &&\leq
    \l(1-\frac{pq}{4} \r)
    \E\l\| \hat g^k -\nabla\L\l(\overline f (x^{k})\r)\r\|^2 
    +
    \frac{5}{pq} \lambda^2 L_{joint}^2
    \E\l\| x^{k+1} - x^{k}\r\|^2  \notag \\
    &&~~~~~~+~ \frac{\lambda^2 \tilde L_{\hat f}^2 L_{\L}^2}{M^2N}\sum_{i=1}^{N} \sum_{m=1}^M
     \E\l[\mathbb{I}^{k+1}_{pq}\l\| h^{k+1}_{i,m} - 
    \hat{f}_i(x_m^{k+1}) \r\|^2\r] \notag\\
    &&~~~~~~+~ \frac{6p}{q}
    \frac{\lambda^2 \tilde L_{\hat f}^2 L_{\L}^2}{M^2N}\sum_{i = 1}^N \sum_{m=1}^M
    \E \Bigg[
     \l\| \tilde h^{k+1}_{i,m} - 
    \hat{f}_i(x_m^{k+1}) \r\|^2  
    +
     \l\| h^{k}_{i,m} - 
    \hat{f}_i(x_m^{k}) \r\|^2 \Bigg] .
\end{eqnarray}

Once the oracle distortion bound established we note, that inequalities \eqref{eq:des_for_rec}, \eqref{eq:h_I_pq_rec}, \eqref{eq:h_I_1p_rec}, \eqref{eq:h_I_p1q_rec} and \eqref{eq:tilde_h_rec} remain valid. Finally, we consider the following sum 
$\E\big[\eqref{eq:des_for_rec} + \gamma A\eqref{eq:cjp_odb} + B(\gamma \lambda^2 L^2_{\L} \tilde L^2_{\hat f})\frac{1}{M}\sum_{m=1}^{M}(\eqref{eq:h_I_pq_rec}+\eqref{eq:h_I_1p_rec}+\eqref{eq:h_I_p1q_rec}) + \gamma A{(\lambda^2 \tilde L_{\hat f}^2 L_{\L}^2)}\frac{1}{M^2}\sum_{m=1}^{M}
\l( \frac{6p}{q}\eqref{eq:tilde_h_rec} + \eqref{eq:h_I_pq_rec}' \r)
\big]$, where $\eqref{eq:h_I_pq_rec}'$ denotes $\eqref{eq:h_I_pq_rec}$ with $c_2$ replaced by independent constant $c_7$.
\begin{eqnarray}\label{eq:cjpage_krokodil}
    &&\hspace{-3em}\E\bigg[ \frac{\gamma}{2} \|\nabla F(x^k)\|^2 +F(x^{k+1}) - F(x^k) 
    + \gamma A\l\|\hat g^{k+1} - \nabla_{x}\L\l(\overline{f}(x^{k+1}) \r) \r\|^2 \notag\\
    &&\hspace{-3em}~~~~~+~ B(\gamma \lambda^2 L^2_{\L} \tilde L^2_{\hat f})
    \frac{1}{MN}\sum_{i=1}^{N}\sum_{m=1}^{M}\| h^{k+1}_{i,m} - \hat f_i(x^{k+1}_m)\|^2
    \bigg]
    \notag\\
    &&\hspace{-3em}\leq
     \E \Bigg[
     \gamma \l( \frac{1}{2} + A - A\frac{pq}{4} \r)
     \l\| \hat g^k -\nabla\L\l(\overline f (x^{k})\r)\r\|^2 
    \notag \\
    &&\hspace{-3em}~~~~~+~ \Bigg( -\frac{1}{2\gamma} + \frac{L}{2}
    +\gamma A \frac{5}{pq} \lambda^2 L_{joint}^2 \notag \\
    &&\hspace{-3em}~~~~~~~~~+~ \gamma \frac{A}{M^2}\lambda^2 L_{\L}^2 \tilde L_{\hat f}^4
    \l[
    \frac{6p}{q}(1-\alpha_2)(1+c_6^{-1})
    + pq (1-\alpha_1)(1+c_2^{-1})
    \r] 
    \notag \\
    &&\hspace{-3em}~~~~~~~~~+~ \gamma \frac{B}{M} \lambda^2 L^2_{\L} \tilde L^4_{\hat f}
     \bigg(
     {(1-\alpha_1)pq}(1+c_2^{-1})
     +{(1-p)}(1+c_3^{-1}) \notag\\
    &&\hspace{-3em}~~~~~~~~~+~ 
    {p(1-q)}
    \bigg(\frac{N-b}{N}(1+c_5^{-1})
         + \frac{(1-\alpha_2)b}{N}(1+c_4^{-1})
    \bigg)
    \bigg)
    \Bigg) \| x^k - x^{k+1} \|^2 \notag\\
    &&\hspace{-3em}~~~~~+~ 
     \Bigg(\gamma A \frac{6p}{q}
    \frac{\lambda^2  L_{\L}^2 \tilde L_{\hat f}^2}{M^2N}
     + \gamma \frac{A}{M^2N}\lambda^2 L_{\L}^2 \tilde L_{\hat f}^2
    \l[
    \frac{6p}{q}(1-\alpha_2)(1+c_6)
    + pq (1-\alpha_1)(1+c_2)
    \r] 
     \notag \\
     &&\hspace{-3em}~~~~~~~~+~ \gamma \frac{B}{M} \lambda^2 L^2_{\L} \tilde L^2_{\hat f}
     \bigg(
     \frac{(1-\alpha_1)pq}{N} (1+c_2) 
     +
    \frac{(1-p)}{N} (1+c_3) \notag \\
    &&\hspace{-3em}~~~~~~~~~+~
    \frac{p(1-q)}{N}
    \bigg(\frac{N-b}{N}
        (1+c_5)
        + \frac{(1-\alpha_2)b}{N}
            (1+c_4)
     \bigg)
     \bigg)
     \Bigg)
     \sum_{m=1}^M \sum_{i=1}^N \l\| 
      \hat{f}_i(x_m^{k}) - h_{i,m}^{k}\r\|^2
    \Bigg].
\end{eqnarray}

Considering terms $\l\|\hat g^{k+1} - \nabla_{x}\L\l(\overline{f}(x^{k+1}) \r) \r\|^2$
we choose $A = \frac{2}{pq}$. To provide the recursion on $\| h^{k+1}_{i,m} - \hat f_i(x^{k+1}_m)\|^2$ we pick $c_6=c_7 = 1$, $c_2=c_3=c_4=c_5 = \frac{p}{2}\l(\alpha_1q+\frac{\alpha_2b}{N}(1-q)\r)$ and $B = \frac{128}{Mpq^2\l(\alpha_1 q + \frac{\alpha_2 b}{N}(1-q)\r)}$.
To omit the $\|x^{k+1}-x^k\|$ term we bound 
\begin{eqnarray*}
\gamma \leq \min\l\{\frac{1}{4L}; \frac{pq}{10 \lambda L_{joint} }; \frac{pqM\l[ \alpha_1q+\frac{\alpha_2b}{N}(1-q) \r]}{50\lambda L_{\L}\tilde{L}_{\hat f}^2 } \r\}.
\end{eqnarray*}
Hence, \eqref{eq:cjpage_krokodil} transforms into 
\begin{eqnarray}\label{eq:cjp_ne_kracodil}
    &&\hspace{-4em}\frac{\gamma}{2} \E\|\nabla F(x^k)\|^2 
    \leq
    \E \Bigg[
    F(x^k) - F(x^{k+1}) +
    \frac{2\gamma}{pq}
    \bigg( 
    \l\| \hat g^k -\nabla\L\l(\overline f (x^{k})\r)\r\|^2 \notag\\
    &&\hspace{18em}- \l\|\hat g^{k+1} - \nabla_{x}\L\l(\overline{f}(x^{k+1}) \r) \r\|^2
    \bigg)
    \notag \\
    &&\hspace{-3.2em}~+~ 
     \frac{128\gamma \lambda^2 L^2_{\L} \tilde L^2_{\hat f}}{Mpq^2\l(\alpha_1 q + \frac{\alpha_2 b}{N}(1-q)\r)}
    \frac{1}{MN} \sum_{m=1}^M \sum_{i=1}^N 
    \bigg(
    \l\| h_{i,m}^{k} - \hat{f}_i(x_m^{k})\r\|^2
      -
      \| h^{k+1}_{i,m} - \hat f_i(x^{k+1}_m)\|^2
    \bigg)
    \Bigg].
\end{eqnarray}

Summing \eqref{eq:cjp_ne_kracodil} over $k = 0,1,\dots,K-1$ and using $\l\| \hat g^0 -\nabla\L\l(\overline f (x^{0})\r)\r\| = \l\| h_{i,m}^{0} - \hat{f}_i(x_m^{0})\r\| = 0$ yields:

\begin{eqnarray*}
    \frac{\gamma}{2} \E \sum_{k=0}^{K-1} \|\nabla F(x^k)\|^2
    &\leq& \E \Bigg[
    F(x^0) - F(x^{K-1})
    -\frac{2\gamma}{pq}
    \l\| \hat g^K -\nabla\L\l(\overline f (x^{K})\r)\r\|^2 
    \notag\\
    &&~~~~~~-~ \frac{128\gamma \lambda^2 L^2_{\L} \tilde L^2_{\hat f}}{Mpq^2\l(\alpha_1 q + \frac{\alpha_2 b}{N}(1-q)\r)}
    \frac{1}{MN} \sum_{m=1}^M \sum_{i=1}^N 
    \l\| h_{i,m}^{K} - \hat{f}_i(x_m^{K})\r\|^2
    \Bigg] \\
    &\overset{\ref{ass:minimizer}}{\leq}&
     F(x^0) - F^*.
\end{eqnarray*}

Division by $\frac{\gamma K}{2}$
finishes the proof.
\end{proof}

\noindent\begin{restatement}{Corollary}{cor:cjp_complexity}
    Let Assumptions \ref{ass:lip_con}- \ref{ass:minimizer} hold and $\gamma = \min\l\{\frac{1}{4L}; \frac{pq}{10 \lambda L_{joint} }; \frac{pqM\l[ \alpha_1q+\frac{\alpha_2b}{N}(1-q) \r]}{50\lambda L_{\L}\tilde{L}_{\hat f}^2 } \r\}$. Then Algorithm \ref{alg:CJPAGE} requires
    \begin{eqnarray*}
        \mathcal{O}\l(\frac{1}{\varepsilon}
        \l[L 
        +
        \frac{\lambda L_{joint}}{pq}
        +
        \frac{\lambda L_{\L}\tilde{L}^2_{\hat f}}{pqM \l[ \alpha_1q+\frac{\alpha_2b}{N}(1-q) \r]} \r]\r)
    \end{eqnarray*}
    iterations, 
    \begin{eqnarray*}
        \mathcal{O}
        \l(
        \frac{1}{\varepsilon} \cdot 
        p\l(qN+(1-q)b\r)
        \l[L 
        +
        \frac{\lambda L_{joint}}{pq}
        +
        \frac{\lambda L_{\L}\tilde{L}^2_{\hat f}}{pqM \l[ \alpha_1q+\frac{\alpha_2b}{N}(1-q) \r]} \r]\r)
    \end{eqnarray*}
    joint objective oracle calls, and 
    \begin{eqnarray*}
        \mathcal{O}\l(\frac{1}{\varepsilon}
        \cdot p\l( \alpha_1qN+\alpha_2(1-q)b \r)
        \l[L 
        +
        \frac{\lambda L_{joint}}{pq}
        +
        \frac{\lambda L_{\L}\tilde{L}^2_{\hat f}}{pqM \l[ \alpha_1q+\frac{\alpha_2b}{N}(1-q) \r]} \r]\r)
    \end{eqnarray*}
    bits communicated from nodes to the server to reach $\varepsilon$ accuracy with respect to $\E\|\nabla F(\overline x^K)\|^2$. 
\end{restatement}

\begin{proof}
    The first bound follows directly from Theorem \ref{th:CJP}. The second estimation is obtained by accounting for the probability $p$ of computing and communicating the joint component, where the full dataset is evaluated with additional probability $q$ and a mini-batch of size $b$ with probability $1-q$. Finally, observing that we employ a compression operator with rate $\alpha_1$ when transmitting all logits (states) and rate $\alpha_2$ for partial transmissions yields the final bit rate.
\end{proof}

\clearpage
\section{Recovering PAGE-Style Oracle Complexity with Local Steps}\label{sec:jpage_star}

Section~\ref{sec:novel_perspective} introduced \texttt{JPAGE} (Algorithm~\ref{alg:JPAGE}), which combines \texttt{PAGE} updates with local steps. Its oracle complexity in Corollary~\ref{cor:cjp} contains a term linear in $N$. By contrast, in standard \texttt{PAGE}, the choice $b\sim\sqrt N$ and $q\sim\frac{1}{\sqrt N}$ yields the optimal $\sqrt N$ dependence~\citep{li2021page}.

The obstruction is visible in \eqref{eq:jpage_ODB}: applying Young's inequality with $c_0=\frac{pq}{2}$ to the drift accumulated during steps without a joint update contributes $\frac{4\lambda^2L_{joint}^2}{pq}$ to the coefficient of $\E\|x^{k+1}-x^k\|^2$, independently of $b$. This extra step is absent from the original \texttt{PAGE} analysis. It forces $\gamma=O\!\left(\frac{pq}{\lambda L_{joint}}\right)$, so increasing the mini-batch does not restore the \texttt{PAGE} rate.

To see this lag directly, suppose that iteration $k$ takes a local step. The joint estimator remains $\hat g_m^k=\hat g_m^{k-1}$. If the mini-batch event (2) on Line~\ref{line:jpage_minibatch} of Algorithm~\ref{alg:JPAGE} occurs at $k+1$, its update is
\begin{equation*}
\hat g_m^{k+1}=\hat g_m^k+\frac{\lambda}{b}\sum_{i\in I_{k+1}}
\bigl[\nabla_{x_m}\L(\overline f_i(x^{k+1}))-\nabla_{x_m}\L(\overline f_i(x^k))\bigr].
\end{equation*}
If $\hat g_m^{k-1}$ was last refreshed at $x^{k-1}$, the subtraction at $x^k$ misses the intervening local step. In this one-step case, the correction should change
\begin{equation*}
\frac{\lambda}{b}\!\sum_{i\in I_{k+1}}\!\bigl[\nabla_{x_m}\L(\overline f_i(x^{k+1}))-\nabla_{x_m}\L(\overline f_i(x^k))\bigr]
\!\longrightarrow\!
\frac{\lambda}{b}\!\sum_{i\in I_{k+1}}\!\bigl[\nabla_{x_m}\L(\overline f_i(x^{k+1}))-\nabla_{x_m}\L(\overline f_i(\crgreen{x^{k-1}}))\bigr].
\end{equation*}
For any number of consecutive local steps, the relevant reference is the state $\omega^k$ of the most recent joint update. We therefore modify the reference state in the mini-batch correction on Line~\ref{line:jpage_page_oracle} of Algorithm~\ref{alg:JPAGE}, corresponding to Line~\ref{line:jpage_star_oracle} of Algorithm~\ref{alg:JPAGE_star}. The changes relative to Algorithm~\ref{alg:JPAGE} are shown in green. As in \texttt{JPAGE}, initialize $\hat g_m^0=\frac{\lambda}{N}\sum_{i=1}^N\nabla_{x_m}\L(\overline f_i(x^0))$, compute $g_m^0$ on the local data, and set $x_m^1=x_m^0-\gamma(\hat g_m^0+g_m^0)$. Additionally, we set $\omega^0=x^0$.

\begin{algorithm}[H]
   \caption{JPAGE$^\star$}
   \label{alg:JPAGE_star}
\begin{algorithmic}[1]
   \STATE{\bfseries For $k = 1,2,\dots,K$ do:}
   \STATE\hspace{0.5em}{\bfseries With probability $\mathbf{p}$:}
   \STATE\hspace{1em}{\bfseries With probability $\mathbf{q}$:}
   \STATE\hspace{1.5em}(1) $I_k = I$ 
   \STATE\hspace{1em}{\bfseries With probability $\mathbf{1-q}$:}
   \STATE\hspace{1.5em}(2) $I_k \subset I$, $|I_k| = b$
   \STATE\hspace{1em}{\bfseries For $m = 1,2,\dots,M$ in parallel do:}
   \STATE\hspace{1.5em}Compute $\hat f_i(x^k_m)$ and, in case (2), $\hat f_i(\crgreen{\omega^{k-1}_m})$ for $ i\in I_k$ and send it to the server
   \STATE\hspace{1em}{\bfseries For $i\in I_k$ server do:} 
   \STATE\hspace{1.5em}$\overline f_i(x^k) = \frac{1}{M}\sum_{m=1}^{M}\hat f_i(x^k_m)$
   \STATE\hspace{1.5em}(2) $\overline f_i(\crgreen{\omega^{k-1}}) = \frac{1}{M}\sum_{m=1}^{M}\hat f_i(\crgreen{\omega^{k-1}_m})$
   \STATE\hspace{1.5em}Broadcast logits to nodes
   \STATE\hspace{1em}{\bfseries For $m = 1,2,\dots,M$ in parallel do:}
   \STATE\hspace{0em}$\left[\begin{array}{l}
            (1)\hat{g}^k_m = \lambda\frac{1}{N}\sum_{i = 1}^{N}\nabla_{x_m}\L(\overline f_i(x^k))\\
            (2)\hat{g}^k_m \!=\! \hat{g}^{k-1}_m \!+\! \frac{\lambda}{b}\!\sum_{i\in I_k}\!\Big[\nabla_{x_m}\L(\overline f_i(x^k))-\nabla_{\omega_m}\L(\overline f_i(\crgreen{\omega^{k-1}}))\Big]
        \end{array}\right.$\label{line:jpage_star_oracle}
   \STATE\hspace{1.5em}$\crgreen{\omega^k=x^k}$
   \STATE\hspace{0.5em}{\bfseries With probability $\mathbf{1-p}$:}
   \STATE\hspace{1em}{\bfseries For $m = 1,2,\dots,M$ in parallel do:}
   \STATE\hspace{1.5em}$\hat{g}^k_m = \hat g^{k-1}_m$
   \STATE\hspace{1.5em}$\crgreen{\omega^k=\omega^{k-1}}$

    \STATE\hspace{0.5em}{\bfseries For $m = 1,2,\dots,M$ in parallel do:}
   \STATE\hspace{1em}$g^k_m = \nabla_{x_m}\frac{1}{N_{m}}\sum_{i_m=1}^{N_{m}}\L_{i_m}\l(f_{i_m}(x^k_m)\r)$
   \STATE\hspace{1em}$x_m^{k+1} = x_m^{k} - \gamma(\hat g^k_m + g^k_m)$
\end{algorithmic}
\end{algorithm}

Theorem~\ref{th:jpage_star} establishes convergence of \texttt{JPAGE}$^\star$ and shows that the revised correction permits tighter control of the joint-oracle distortion.

\begin{theorem}\label{th:jpage_star}
Let Assumptions \ref{ass:lip_con}, \ref{ass:joint_lip_con}, and \ref{ass:minimizer} hold. For $p,q\in(0,1]$, $b\in\{1,\ldots,N\}$, and
\begin{equation}\label{eq:jpage_star_stepsize}
\gamma\leq\min\left\{\frac{1}{2L},\;
\frac{p}{2\sqrt{5}\lambda L_{joint}\sqrt{1+\frac{2(1-q)}{qb}}}\right\},
\end{equation}
Algorithm~\ref{alg:JPAGE_star} satisfies
\begin{equation}\label{eq:jpage_star_convergence}
\E\|\nabla F(\overline x^K)\|^2\leq\frac{2(F(x^0)-F^*)}{K\gamma},
\qquad \overline x^K\sim U\{x^0,\ldots,x^{K-1}\}.
\end{equation}
\end{theorem}
\begin{proof}
The descent inequality \eqref{eq:des_for_rec} applies with oracle error $\hat g^k-\lambda\nabla F_{joint}(x^k)$. Assumption~\ref{ass:joint_lip_con} gives
\begin{equation}\label{eq:jpage_star_error_split}
\|\hat g^k-\lambda\nabla F_{joint}(x^k)\|^2
\leq 2\|\hat g^k-\lambda\nabla F_{joint}(\omega^k)\|^2
+2\lambda^2L_{joint}^2\|x^k-\omega^k\|^2.
\end{equation}
Unlike the correction in \eqref{eq:page_classic}, the mini-batch correction in Algorithm~\ref{alg:JPAGE_star} compares $x^{k+1}$ with $\omega^k$. It is unbiased for $\lambda[\nabla F_{joint}(x^{k+1})-\nabla F_{joint}(\omega^k)]$. Applying the same sampling variance argument as in \eqref{eq:page_classic}, and using per-observation smoothness, yields
\begin{equation}\label{eq:jpage_star_oracle}
\begin{aligned}
\E\|\hat g^{k+1}-\lambda\nabla F_{joint}(\omega^{k+1})\|^2
&\leq(1-pq)\E\|\hat g^k-\lambda\nabla F_{joint}(\omega^k)\|^2\\
&\quad+\frac{p(1-q)\lambda^2L_{joint}^2}{b}
\E\|x^{k+1}-\omega^k\|^2.
\end{aligned}
\end{equation}
On a joint update, $\omega^{k+1}=x^{k+1}$, otherwise $\omega^{k+1}=\omega^k$. Thus the reference-point drift obeys
\begin{align}\label{eq:jpage_star_drift}
\E\|x^{k+1}-\omega^{k+1}\|^2
&=(1-p)\E\|x^{k+1}-\omega^k\|^2\notag\\
&\leq\left(1-\frac p2\right)\E\|x^k-\omega^k\|^2
+\frac{2}{p}\E\|x^{k+1}-x^k\|^2.
\end{align}
The decomposition in \eqref{eq:jpage_star_error_split} replaces the oracle error at $x^k$ by the error at $\omega^k$ and isolates $\|x^k-\omega^k\|^2$, to which we apply Young's inequality in \eqref{eq:jpage_star_drift} with $c=\frac{p}{2(1-p)}$ for $p<1$ (the case $p=1$ is immediate), rather than $c_0=\frac{pq}{2}$ used for the oracle error in \eqref{eq:reible_decomposition_first_bound}. This yields a contraction of $1-\frac p2$ for the reference-point drift, instead of the $1-\frac{pq}{2}$ contraction in \eqref{eq:jpage_ODB}.

As in the proof of Theorem~\ref{th:jp}, we combine the descent inequality with the oracle recursion \eqref{eq:jpage_star_oracle} and the drift recursion \eqref{eq:jpage_star_drift}. Weight the latter two by $A=\frac{\gamma}{pq}$ and $B=\frac{2\gamma\lambda^2L_{joint}^2}{p}\left(1+\frac{2(1-q)}{qb}\right)$, respectively. By \eqref{eq:jpage_star_error_split}, the coefficients of the oracle error and the reference-point drift then telescope. The remaining coefficient of $\E\|x^{k+1}-x^k\|^2$ is at most
\begin{equation*}
-\left(\frac{1}{2\gamma}-\frac L2\right)
+\frac{2\gamma\lambda^2L_{joint}^2(1-q)}{qb}
+\frac{2B}{p}
\leq-\frac{1}{4\gamma}
+\frac{5\gamma\lambda^2L_{joint}^2}{p^2}
\left(1+\frac{2(1-q)}{qb}\right)\leq0,
\end{equation*}
where the last inequality follows from \eqref{eq:jpage_star_stepsize}. Summing over $k$, using $\hat g^0=\lambda\nabla F_{joint}(x^0)$ and $\omega^0=x^0$, and applying Assumption~\ref{ass:minimizer} proves \eqref{eq:jpage_star_convergence}.
\end{proof}

Theorem~\ref{th:jpage_star} yields the following iteration, oracle, and communication bounds.

\begin{corollary}\label{cor:jpage_star_complexity}
Let Assumptions \ref{ass:lip_con}, \ref{ass:joint_lip_con}, and \ref{ass:minimizer} hold. Then Algorithm~\ref{alg:JPAGE_star} with $b=\lceil\sqrt N\rceil$, $q=\frac{b}{N}$, and $\gamma$ at the upper bound in \eqref{eq:jpage_star_stepsize} requires
\[
\mathcal O\!\left(\frac{1}{\varepsilon}\left(L+\frac{\lambda L_{joint}}{p}\right)\right)
\]
iterations and
\[
\mathcal O\!\left(\frac{1}{\varepsilon}\sqrt N\,(pL+\lambda L_{joint})\right)
\]
joint objective oracle calls and bits communicated from each client to the server to reach $\varepsilon$ accuracy with respect to $\E\|\nabla F(\overline x^K)\|^2$.
\end{corollary}

\begin{proof}
By \eqref{eq:jpage_star_convergence}, $K=\mathcal O\!\left(\frac{1}{\gamma\varepsilon}\right)$ iterations suffice. As in Corollary~\ref{cor:cjp}, we count joint-oracle calls and communication over these iterations. A full refresh evaluates $N$ shared samples and sends $N$ logit vectors with probability $pq$, a mini-batch correction evaluates its $b$ samples at two states and sends $2b$ logit vectors with probability $p(1-q)$. Hence both costs per client are bounded by
\begin{equation*}
\mathcal O\!\left(\frac{p\bigl(qN+2(1-q)b\bigr)}{\gamma\varepsilon}\right).
\end{equation*}
With $b=\lceil\sqrt N\rceil$ and $q=\frac bN$, the step size in \eqref{eq:jpage_star_stepsize} satisfies
\begin{equation*}
\frac{1}{\gamma}
=\max\left\{2L,\;\frac{2\sqrt{5}\lambda L_{joint}}{p}\sqrt{1+\frac{2(N-b)}{b^2}}\right\}
\leq 2L+\frac{2\sqrt{15}\lambda L_{joint}}{p}.
\end{equation*}
Since $qN=b$ and $b\leq2\sqrt N$, substituting these bounds gives the stated complexities.
\end{proof}

Compared with Corollary~\ref{cor:cjp}, both joint objective oracle calls and client-to-server communication recover a $\sqrt N$ dependence.

\section{Restoring Mini-Batch Gains in CJPAGE}\label{sec:cjpage_star}

The local-step obstruction identified for \texttt{JPAGE} also appears in \texttt{CJPAGE} (Algorithm~\ref{alg:CJPAGE}): its oracle distortion bound \eqref{eq:cjp_odb} contains a drift term proportional to $1/(pq)$, independently of $b$. Compression adds a second difficulty. In the mini-batch branch, only the states $h_i$ with $i\in I^k$ change, whereas the correction in Line~\ref{line:cjp_pq_oracle} weights their change by $1/b$. This leaves an additional compression-dependent error.

Let $\omega^k$ denote that reference point, as in Section~\ref{sec:jpage_star}. In the mini-batch branch, the revised estimator is
\begin{align*}
\hat g_m^k
&=\hat g_m^{k-1}
+\frac{\lambda}{N}\sum_{i\in I^k}\Big[\nabla_{x_m}\L(h_i^k,x^k)-\nabla_{x_m}\L(h_i^{k-1},x^k)\Big]\\
&\quad+\frac{\lambda}{b}\sum_{i\in I^k}\Big[\nabla_{x_m}\L(h_i^{k-1},x^k)-\nabla_{\omega_m}\L(h_i^{k-1},\omega^{k-1})\Big].
\end{align*}
The first sum is the exact change in the full gradient induced by the updated compressed states (since $h_i^k=h_i^{k-1}$ for $i\notin I^k$, $\sum_{i\in I^k}\nabla_{x_m}[\L(h_i^k,x^k)-\L(h_i^{k-1},x^k)]=\sum_{i=1}^N\nabla_{x_m}[\L(h_i^k,x^k)-\L(h_i^{k-1},x^k)]$). The second is an unbiased estimate of the change caused by moving the model from $\omega^{k-1}$ to $x^k$. Their distinct weights, $1/N$ and $1/b$, preclude combining the corrections into a single term. Relative to \texttt{CJPAGE}, this requires one additional computation on the sampled mini-batch ($\nabla_{x_m}\L(h_i^{k-1},x^k)$ for $i\in I^k$) but no additional client-to-server messages. As in \texttt{CJPAGE}, we initialize $h_{i,m}^0=\hat f_i(x_m^0)$ and $\hat g_m^0=\frac{\lambda}{N}\sum_{i=1}^N\nabla_{x_m}\L(h_i^0,x^0)$, and set $\omega^0=x^0$. Algorithm~\ref{alg:CJPAGE_star} shows the complete update, with changes relative to Algorithm~\ref{alg:CJPAGE} in green.

\begin{algorithm}[H]
   \caption{CJPAGE$^\star$}
   \label{alg:CJPAGE_star}
\begin{algorithmic}[1]
   \STATE{\bfseries For $k=1,2,\dots,K$ do:}
   \STATE\hspace{0.5em}{\bfseries With probability $\mathbf{p}$:}
   \STATE\hspace{1em}{\bfseries With probability $\mathbf{q}$:}
   \STATE\hspace{1.5em}(1) $I^k = I$
   \STATE\hspace{1em}{\bfseries With probability $\mathbf{1-q}$:}
   \STATE\hspace{1.5em}(2) $I^k \subset I$, $|I^k| = b$
   \STATE\hspace{1em}{\bfseries For $m = 1,2,\dots,M$ in parallel do:}
   \STATE\hspace{1.5em}${\Delta}_{i,m}^k = \Q_{(\cdot)}\l(\hat{f}_i(x_m^k) - h_{i,m}^{k-1}\r),i\in I^k$
   \STATE\hspace{1.5em}$h_{i,m}^k = h_{i,m}^{k-1} + {\Delta}_{i,m}^k, ~i\in I^k$
   \STATE\hspace{1.5em}$h_{i,m}^k = h_{i,m}^{k-1}, ~i\in I \setminus I^k$
   \STATE\hspace{1.5em}Send $\Delta^k_{i,m}$ to the server
   \STATE\hspace{1em}{\bfseries For $i\in I^k$ server do:}
   \STATE\hspace{1.5em}$h_{i}^k = h_{i}^{k-1} + \frac{1}{M}\sum_{m=1}^M\Delta_{i,m}^k$
   \STATE\hspace{1.5em}Broadcast $h_{i}^k$ to nodes

   \STATE\hspace{1em}{\bfseries For $m = 1,2,\dots,M$ in parallel do:}
   \STATE\hspace{0.2em}$\left[\begin{array}{l}
            (1)\hat{g}^k_m = \lambda\frac{1}{N}\sum_{i = 1}^{N}\nabla_{x_m}\L(h^k_i,x^{k})\\
            (2)\hat{g}^k_m = \hat{g}^{k-1}_m\!\crgreen{+\frac{\lambda}{N}\sum_{i\in I^k}\!\Big[\nabla_{x_m}\L(h_i^k,x^k)-\nabla_{x_m}\L(h_i^{k-1},x^k)\Big]}\\
            \quad+\frac{\lambda}{b}\sum_{i\in I^k}\!\Big[\crgreen{\nabla_{x_m}\L(h_i^{k-1},x^k)}-\nabla_{\omega_m}\L(h_i^{k-1},\crgreen{\omega^{k-1}})\Big]
        \end{array}\right.$
   \STATE\hspace{1.5em}$\crgreen{\omega^k=x^k}$

   \STATE\hspace{0.5em}{\bfseries With probability $\mathbf{1-p}$:}
   \STATE\hspace{1em}{\bfseries For $m = 1,2,\dots,M$ in parallel do:}
   \STATE\hspace{1.5em}$\hat{g}^k_m = \hat g^{k-1}_m$
   \STATE\hspace{1.5em}$h_{i,m}^k = h_{i,m}^{k-1}$
   \STATE\hspace{1.5em}$\crgreen{\omega^k=\omega^{k-1}}$

   \STATE\hspace{0.5em}{\bfseries For $m = 1,2,\dots,M$ in parallel do:}
   \STATE\hspace{1em}$g^k_m = \nabla_{x_m}\frac{1}{N_{m}}\sum_{i_m=1}^{N_{m}}\L_{i_m}\l(f_{i_m}(x^k_m)\r)$
   \STATE\hspace{1em}$x_m^{k+1} = x_m^{k} - \gamma(\hat g^k_m + g^k_m)$
\end{algorithmic}
\end{algorithm}

The following result shows that the revised correction controls both reference-point drift and compression error, with mini-batch variance governed by $qb$ rather than an isolated $q$ factor.

\begin{theorem}\label{th:cjpage_star}
Let Assumptions~\ref{ass:lip_con}--\ref{ass:minimizer} hold. For $p,q\in(0,1]$ and $b\in\{1,\ldots,N\}$, suppose the step size satisfies
\begin{equation}\label{eq:cjpage_star_stepsize}
\resizebox{.9\linewidth}{!}{$\displaystyle
\gamma\leq\min\!\left\{\frac{1}{2L},\;
\frac{p}{2\sqrt5\lambda}\!\left[
\left(\frac32+\frac{9(1-q)}{qb}\right)L_{joint}^2
+\frac{L_{\L}^2\tilde L_{\hat f}^4}{M^2}
\left(\frac{18(1-q)}{qb}
+\frac{12\left(1+\frac{9(1-q)}{qb}\right)}{\left(q\alpha_1+(1-q)\frac bN\alpha_2\right)^2}\right)
\right]^{-1/2}\!\right\}.
$}
\end{equation}
Then for Algorithm~\ref{alg:CJPAGE_star} holds
\begin{equation}\label{eq:cjpage_star_convergence}
\E\|\nabla F(\overline x^K)\|^2\leq\frac{2(F(x^0)-F^*)}{K\gamma},
\qquad \overline x^K\sim U\{x^0,\ldots,x^{K-1}\}.
\end{equation}
\end{theorem}

\begin{proof}
To obtain an oracle distortion bound analogous to \eqref{eq:cjp_odb} we add and subtract the full compressed-state gradient at $\omega^{k+1}$ and the exact joint gradient at $\omega^{k+1}$:
\begin{equation}\label{eq:cjpage_star_error_split}
\begin{aligned}
\hat g^{k+1}-\lambda\nabla F_{joint}(x^{k+1})
&=\left[\hat g^{k+1}-\frac{\lambda}{N}\sum_{i=1}^N\nabla\L(h_i^{k+1},\omega^{k+1})\right]\\
&\quad+\frac{\lambda}{N}\sum_{i=1}^N\left[\nabla\L(h_i^{k+1},\omega^{k+1})-\nabla\L(\overline f_i(\omega^{k+1}),\omega^{k+1})\right]\\
&\quad+\lambda\left[\nabla F_{joint}(\omega^{k+1})-\nabla F_{joint}(x^{k+1})\right].
\end{aligned}
\end{equation}
Squaring this three-term sum with Cauchy--Schwarz, then bounding its second term by Lemma~\ref{lem:L_1lip} and its third by Assumption~\ref{ass:joint_lip_con}, gives
\begin{align*}
\|\hat g^{k+1}-\lambda\nabla F_{joint}(x^{k+1})\|^2
&\leq3\left\|\hat g^{k+1}-\frac{\lambda}{N}\sum_{i=1}^N\nabla\L(h_i^{k+1},\omega^{k+1})\right\|^2\\
&\quad+\frac{3\lambda^2L_{\L}^2\tilde L_{\hat f}^2}{M^2N}
\sum_{i=1}^N\sum_{m=1}^M\|h_{i,m}^{k+1}-\hat f_i(\omega_m^{k+1})\|^2\\
&\quad+3\lambda^2L_{joint}^2\|x^{k+1}-\omega^{k+1}\|^2.
\end{align*}
The reference-point drift $\E\|x^{k+1}-\omega^{k+1}\|^2$ is controlled exactly as in \eqref{eq:jpage_star_drift}. We now analyze the first term in \eqref{eq:cjpage_star_error_split}. On the mini-batch branch, substituting the update of $\hat g^{k+1}$ from Algorithm~\ref{alg:CJPAGE_star}, this term equals
\begin{equation*}
\begin{aligned}
&\hat g^k+\frac{\lambda}{N}\sum_{i\in I^{k+1}}
\left[\nabla\L(h_i^{k+1},x^{k+1})-\nabla\L(h_i^k,x^{k+1})\right]\\
&\quad+\frac{\lambda}{b}\sum_{i\in I^{k+1}}
\left[\nabla\L(h_i^k,x^{k+1})-\nabla\L(h_i^k,\omega^k)\right]
-\frac{\lambda}{N}\sum_{i=1}^N\nabla\L(h_i^{k+1},x^{k+1}).
\end{aligned}
\end{equation*}
Since $h_i^{k+1}=h_i^k$ for $i\notin I^{k+1}$, the second and fourth terms combine into $-\frac{\lambda}{N}\sum_{i=1}^N\nabla\L(h_i^k,x^{k+1})$. Adding and subtracting the full compressed-state gradient at $\omega^k$ gives
\begin{equation}\label{eq:cjpage_star_centered}
\begin{aligned}
\hat g^{k+1}-\frac{\lambda}{N}\sum_{i=1}^N\nabla\L(h_i^{k+1},\omega^{k+1})
&=\hat g^k-\frac{\lambda}{N}\sum_{i=1}^N\nabla\L(h_i^k,\omega^k)\\
&\quad+\left(\frac{\lambda}{b}\sum_{i\in I^{k+1}}-\frac{\lambda}{N}\sum_{i=1}^N\right)
\left[\nabla\L(h_i^k,x^{k+1})-\nabla\L(h_i^k,\omega^k)\right].
\end{aligned}
\end{equation}
On a full refresh (probability $pq$), the first term in \eqref{eq:cjpage_star_error_split} vanishes, a local step leaves it unchanged, on a mini-batch update, applying the \texttt{PAGE} variance argument of \eqref{eq:page_classic} and \eqref{eq:jpage_star_oracle} to \eqref{eq:cjpage_star_centered} yields
\begin{equation}\label{eq:cjpage_star_oracle}
\resizebox{.9\linewidth}{!}{$\displaystyle\begin{aligned}
\E\left\|\hat g^{k+1}-\frac{\lambda}{N}\sum_{i=1}^N\nabla\L(h_i^{k+1},\omega^{k+1})\right\|^2
&\leq(1-pq)\E\left\|\hat g^k-\frac{\lambda}{N}\sum_{i=1}^N\nabla\L(h_i^k,\omega^k)\right\|^2\\
&\quad+\frac{9p(1-q)\lambda^2L_{\L}^2\tilde L_{\hat f}^2}{M^2Nb}
\sum_{i=1}^N\sum_{m=1}^M\E\|h_{i,m}^k-\hat f_i(\omega_m^k)\|^2\\
&\quad+\frac{3p(1-q)\lambda^2}{b}
\left(L_{joint}^2+\frac{2L_{\L}^2\tilde L_{\hat f}^4}{M^2}\right)
\E\|x^{k+1}-\omega^k\|^2.
\end{aligned}$}
\end{equation}
The compressed-logit states follow the contractive-update arguments of \eqref{eq:h_I_pq_rec} and \eqref{eq:h_I_p1q_rec}, using $\omega^k$ as the reference point. On a local step, both $h$ and $\omega$ stay fixed. Young's inequality and Assumption~\ref{ass:f_mean_L_lip} then give
\begin{equation}\label{eq:cjpage_star_state}
\begin{aligned}
&\frac{1}{MN}\sum_{i=1}^N\sum_{m=1}^M
\E\|h_{i,m}^{k+1}-\hat f_i(\omega_m^{k+1})\|^2\\
&\leq\left[1-\frac p2\left(q\alpha_1+(1-q)\frac bN\alpha_2\right)\right]
\frac{1}{MN}\sum_{i=1}^N\sum_{m=1}^M
\E\|h_{i,m}^k-\hat f_i(\omega_m^k)\|^2\\
&\quad+\frac{2p\tilde L_{\hat f}^2}{M\left(q\alpha_1+(1-q)\frac bN\alpha_2\right)}
\E\|x^{k+1}-\omega^k\|^2.
\end{aligned}
\end{equation}
All required recursions are now in place. In the weighted sum we use
\begin{equation*}
\begin{aligned}
\eqref{eq:des_for_rec}&:\quad 1,\\
\eqref{eq:cjpage_star_oracle}&:\quad\frac{3\gamma}{2pq},\\
\eqref{eq:cjpage_star_state}&:\quad
\frac{3\gamma\lambda^2L_{\L}^2\tilde L_{\hat f}^2}{Mp\left(q\alpha_1+(1-q)\frac bN\alpha_2\right)}
\left(1+\frac{9(1-q)}{qb}\right),\\
\eqref{eq:jpage_star_drift}&:\quad\resizebox{.87\linewidth}{!}{$\displaystyle
\frac{2\gamma\lambda^2}{p}\left[
\left(\frac32+\frac{9(1-q)}{qb}\right)L_{joint}^2
+\frac{L_{\L}^2\tilde L_{\hat f}^4}{M^2}
\left(\frac{18(1-q)}{qb}
+\frac{12\left(1+\frac{9(1-q)}{qb}\right)}{\left(q\alpha_1+(1-q)\frac bN\alpha_2\right)^2}\right)
\right]$}.
\end{aligned}
\end{equation*}
With the step size in \eqref{eq:cjpage_star_stepsize}, this sum cancels the oracle, compressed-logit, and reference-point errors and leaves a nonpositive coefficient of $\E\|x^{k+1}-x^k\|^2$. The initial errors vanish by $h_{i,m}^0=\hat f_i(x_m^0)$, $\omega^0=x^0$, and $\hat g^0=\lambda\nabla F_{joint}(x^0)$. Summing over $k$ and applying Assumption~\ref{ass:minimizer} proves \eqref{eq:cjpage_star_convergence}.
\end{proof}

The theorem yields the following bounds under the same per-iteration accounting as Corollary~\ref{cor:cjp_complexity}.

\begin{corollary}\label{cor:cjpage_star_complexity}
Let Assumptions~\ref{ass:lip_con}--\ref{ass:minimizer} hold with $N\geq3$. Set $b=\lceil\sqrt N\rceil$, $q=\frac bN$, and choose $\gamma$ at the upper bound in \eqref{eq:cjpage_star_stepsize}. Then Algorithm~\ref{alg:CJPAGE_star} reaches $\varepsilon$ accuracy with respect to $\E\|\nabla F(\overline x^K)\|^2$ in
\begin{equation*}
\mathcal O\!\left(\frac{1}{\varepsilon}\left[L+\frac{\lambda L_{joint}}{p}+\frac{\sqrt N\lambda L_{\L}\tilde L_{\hat f}^2}{Mp(\alpha_1+\alpha_2)}\right]\right)
\end{equation*}
iterations, using
\begin{equation*}
\mathcal O\!\left(\frac{1}{\varepsilon}\left[\sqrt N(pL+\lambda L_{joint})+\frac{N\lambda L_{\L}\tilde L_{\hat f}^2}{M(\alpha_1+\alpha_2)}\right]\right)
\end{equation*}
joint objective oracle calls per client and
\begin{equation*}
\mathcal O\!\left(\frac{1}{\varepsilon}\left[\sqrt N(\alpha_1+\alpha_2)(pL+\lambda L_{joint})+\frac{N\lambda L_{\L}\tilde L_{\hat f}^2}{M}\right]\right)
\end{equation*}
bits communicated from each client to the server.
\end{corollary}

\begin{proof}
By \eqref{eq:cjpage_star_convergence}, $K=\mathcal O(\frac{1}{\gamma\varepsilon})$. A full refresh uses $N$ joint-sample evaluations and sends $N$ compressed states, and a mini-batch correction evaluates three joint-objective gradients per selected observation and sends one compressed state. Thus the oracle and uplink costs over $K$ iterations are, respectively,
\begin{equation*}
\mathcal O\!\left(\frac{p(qN+3(1-q)b)}{\gamma\varepsilon}\right),
\qquad
\mathcal O\!\left(\frac{p(\alpha_1qN+\alpha_2(1-q)b)}{\gamma\varepsilon}\right).
\end{equation*}
For the stated $b$ and $q$, we have $qb\geq1$. The bracketed expression in \eqref{eq:cjpage_star_stepsize} is at most $\frac{21}{2}L_{joint}^2+\frac{138N^2L_{\L}^2\tilde L_{\hat f}^4}{M^2b^2[\alpha_1+(1-\frac bN)\alpha_2]^2}$. Hence the step-size condition gives $\gamma^{-1}=\mathcal O\!\left(L+\frac{\lambda L_{joint}}p+\frac{N\lambda L_{\L}\tilde L_{\hat f}^2}{Mpb[\alpha_1+(1-\frac bN)\alpha_2]}\right)$. Substituting $qN=b\leq2\sqrt N$ and $\alpha_1qN+\alpha_2(1-q)b=b[\alpha_1+(1-\frac bN)\alpha_2]$ and applying $1-b/N\geq1/3$ for $N\geq3$ gives the three bounds.
\end{proof}

Compared with Corollary~\ref{cor:cjp_complexity}, the $L$- and $L_{joint}$-dependent terms in both the joint-oracle and uplink bounds scale as $\sqrt N$. In contrast, the compression-induced terms retain a linear dependence on $N$. The reason is additional $\sqrt N$ term induced by effective compression rate. Indeed, for $b \sim q^{-1} \sim \sqrt N$ and fixed $\alpha_1,\alpha_2$, the effective compression rate $q\alpha_1+(1-q)b\alpha_2/N$ scales as $N^{-\nicefrac{1}{2}}$.

\section{Comparing Iteration and Communication Complexity}\label{sec:complexity_comparison}

For a concise comparison, let $A=pL+\lambda L_{joint}$, $D=\lambda L_{\L}\tilde L_{\hat f}^2/M$, and $\alpha_{\mathrm{eff}}=q\alpha_1+(1-q)b\alpha_2/N$. Table~\ref{tab:complexity_comparison} compares iteration and uplink bounds for all six methods. The displayed terms follow Corollaries~\ref{cor:jef21_complexity}, \ref{cor:cjp}, \ref{cor:CJSAGA_complexity}, \ref{cor:cjp_complexity}, \ref{cor:jpage_star_complexity}, and \ref{cor:cjpage_star_complexity}.
For \texttt{JPAGE}$^\star$ and \texttt{CJPAGE}$^\star$, we set $b=\lceil\sqrt N\rceil$ and $q=b/N$. The original \texttt{JPAGE} and \texttt{CJPAGE} have less tight bounds than their respective modifications and are listed below the dashed line.

\begin{table}[htbp]
\centering
\caption{Iteration and per-client uplink bounds for $\varepsilon$ accuracy.}
\label{tab:complexity_comparison}
\renewcommand{\arraystretch}{1.7}
\resizebox{\linewidth}{!}{%
\begin{tabular}{@{}lcc@{}}
\toprule
Method & Iterations & Client-to-server bits \\
\midrule
\texttt{JEF21} & $\mathcal O\!\left(\frac{1}{p\varepsilon}\left[A+\frac{D}{\alpha_1}\right]\right)$ & $\mathcal O\!\left(\frac{N}{\varepsilon}\left[\alpha_1A+D\right]\right)$ \\
\texttt{CJSAGA} & $\mathcal O\!\left(\frac{1}{p\varepsilon}\left[A+\frac{ND}{\alpha_2b}\right]\right)$ & $\mathcal O\!\left(\frac{1}{\varepsilon}\left[\alpha_2bA+ND\right]\right)$ \\
\texttt{JPAGE}$^\star$ & $\mathcal O\!\left(\frac{A}{p\varepsilon}\right)$ & $\mathcal O\!\left(\frac{\sqrt N}{\varepsilon}A\right)$ \\
\texttt{CJPAGE}$^\star$ & $\mathcal O\!\left(\frac{1}{p\varepsilon}\left[A+\frac{\sqrt N D}{\alpha_1+\alpha_2}\right]\right)$ & $\mathcal O\!\left(\frac{1}{\varepsilon}\left[\sqrt N(\alpha_1+\alpha_2)A+ND\right]\right)$ \\
\addlinespace[0.5ex]
\hdashline
\addlinespace[1.5ex]
\texttt{JPAGE} & $\mathcal O\!\left(\frac{1}{p\varepsilon}\left[pL+\frac{\lambda L_{joint}}{q}\right]\right)$ & $\mathcal O\!\left(\frac{qN+(1-q)b}{\varepsilon}\left[pL+\frac{\lambda L_{joint}}{q}\right]\right)$ \\
\texttt{CJPAGE} & $\mathcal O\!\left(\frac{1}{p\varepsilon}\left[pL+\frac{\lambda L_{joint}}{q}+\frac{D}{q\alpha_{\mathrm{eff}}}\right]\right)$ & $\mathcal O\!\left(\frac{\alpha_1qN+\alpha_2(1-q)b}{\varepsilon}\left[pL+\frac{\lambda L_{joint}}{q}+\frac{D}{q\alpha_{\mathrm{eff}}}\right]\right)$ \\
\bottomrule
\end{tabular}%
}
\end{table}

For a hyperparameter ($p$, $q$, $b$, $\alpha$) selection one need to know the cost of local oracle call and communicated bit of information. Then, minimization of total cost will yield the optimal hyperparameter choice. This accounting must also include the cost of processing local observations, which varies with client dataset sizes and computational capacities. In case when communication dominates, decrease $p$ until $pL\lesssim\lambda L_{joint}$ to balance the terms in $A$ and, when feasible, choose $\alpha_1\sim D/A$ for \texttt{JEF21}, $\alpha_2b\sim ND/A$ for \texttt{CJSAGA}, and $\alpha_1+\alpha_2\sim\sqrt N D/A$ for \texttt{CJPAGE}$^\star$. Finally, theoretical bounds do not fully capture the practical benefits of local steps and contractive compression~\citep{richtarik2021ef21,beznosikov2023biased,luo2025revisiting}. Together with unknown problem constants, this makes hyperparameter selection an empirical question.

\end{appendixpart}

\end{document}